\documentclass[letterpaper]{article} %
\usepackage[preprint]{aaai2027}  %
\usepackage{times}  %
\usepackage{helvet}  %
\usepackage{courier}  %
\usepackage[hyphens]{url}  %
\usepackage{graphicx} %
\usepackage{natbib}  %
\usepackage{caption} %
\usepackage{colortbl}
\usepackage[dvipsnames]{xcolor}
\usepackage{algorithm}
\usepackage{algpseudocode}

\usepackage{newfloat}
\usepackage{listings}
\DeclareCaptionStyle{ruled}{labelfont=normalfont,labelsep=colon,strut=off} %
\floatstyle{ruled}
\newfloat{listing}{tb}{lst}{}
\floatname{listing}{Listing}
\newif\ifdraft
\draftfalse
\title{
\ours: Privacy Measurements for Multistage and Multimodal Models
}
\author{
    Bart\l{}omiej Marek\equalcontrib\textsuperscript{\rm 1},
    Antoni Kowalczuk\equalcontrib\textsuperscript{\rm 1},
    Om Thakkar\textsuperscript{\rm 2},\\
    Adam Dziedzic\textsuperscript{\rm 1},
    Franziska Boenisch\thanks{Part of this work was done while at CISPA.}\textsuperscript{\rm 3,4,5}
}
\affiliations{
    \textsuperscript{\rm 1}CISPA Helmholtz Center for Information Security \hspace{1em}
    \textsuperscript{\rm 2}OpenAI \hspace{1em}
    \textsuperscript{\rm 3}Technical University of Munich \\
    \textsuperscript{\rm 4}Fraunhofer AISEC \hspace{1em}
    \textsuperscript{\rm 5}Munich Center for Machine Learning \\
    \{bartlomiej.marek, antoni.kowalczuk, dziedzic\}@cispa.de,
    om@openai.com,
    franziska.boenisch@tum.de
}

\newcommand{\namedref}[2]{\hyperref[#2]{#1~\ref*{#2}}}

\newcommand{\secref}[1]{\namedref{Sec.}{#1}}
\newcommand{\tabref}[1]{\namedref{Tab.}{#1}}
\newcommand{\figref}[1]{\namedref{Fig.}{#1}}
\newcommand{\appref}[1]{\namedref{Appx.}{#1}}

\usepackage{xparse}
\usepackage{xspace}
\usepackage{algorithm}%
\usepackage{fixltx2e}
\usepackage{tikz}
\usepackage{float}
\usepackage{multirow}
\usepackage{colortbl}
\usepackage{array}
\usepackage{algorithm}
\newcommand{\PreserveBackslash}[1]{\let\temp=\\#1\let\\=\temp}
\newcolumntype{C}[1]{>{\PreserveBackslash\centering}p{#1}}
\newcolumntype{R}[1]{>{\PreserveBackslash\raggedleft}p{#1}}
\newcolumntype{L}[1]{>{\PreserveBackslash\raggedright}p{#1}}
\usepackage{booktabs}  
\usepackage{siunitx}    
\usepackage{caption}    

\usepackage{makecell}
\usepackage[flushleft]{threeparttable}
\usepackage{microtype}
\usepackage{graphicx}
\usepackage{mathtools}
\usepackage{subcaption}
\usepackage{booktabs} %
\usepackage[shortlabels]{enumitem}

\usepackage{amssymb}%
\usepackage{pifont}%

\usepackage{bbold}

\usepackage{amssymb,enumitem}

\setlist[itemize]{leftmargin=*}
\setlist[enumerate]{leftmargin=*}

\newcommand*{\rej}{{\ooalign{\lower.3ex\hbox{$\sqcup$}\cr\raise.4ex\hbox{$\sqcap$}}}}

\usepackage{stackengine}

\usepackage{xcolor}
\newcommand{\reb}[1]{\textcolor{black}{#1}}
\newcommand{\notabovechance}{\cellcolor{black!10}}

\makeatletter
\DeclareRobustCommand\onedot{\futurelet\@let@token\@onedot}
\def\@onedot{\ifx\@let@token.\else.\null\fi\xspace}

\def\eg{\emph{e.g}\onedot} 
\def\ie{\emph{i.e}\onedot}

\makeatother

\graphicspath{{images/}}

\usepackage{booktabs,arydshln}

\usepackage{makecell}
\usepackage[flushleft]{threeparttable}
\usepackage{microtype}
\usepackage{graphicx}
\usepackage{mathtools}
\usepackage{float}
\usepackage{booktabs} %
\usepackage[shortlabels]{enumitem}

\usepackage{amssymb}%
\usepackage{pifont}%

\usepackage{bbold}

\usepackage{amssymb,enumitem}

\setlist[itemize]{leftmargin=*}
\setlist[enumerate]{leftmargin=*}

\usepackage{stackengine}

\usepackage{xcolor}

\graphicspath{{images/}}

\usepackage{booktabs,arydshln}
\makeatletter
\def\adl@drawiv#1#2#3{%
        \hskip.5\tabcolsep
        \xleaders#3{#2.5\@tempdimb #1{1}#2.5\@tempdimb}%
                #2\z@ plus1fil minus1fil\relax
        \hskip.5\tabcolsep}
\newcommand{\cdashlinelr}[1]{%
  \noalign{\vskip\aboverulesep
           \global\let\@dashdrawstore\adl@draw
           \global\let\adl@draw\adl@drawiv}
  \cdashline{#1}
  \noalign{\global\let\adl@draw\@dashdrawstore
           \vskip\belowrulesep}}
\makeatother

\newcommand{\nlp}[1]{}

\newcolumntype{x}[1]{>{\centering\arraybackslash\hspace{0pt}}p{#1}}

\usepackage{amsmath}
\usepackage{xspace}

\newcommand{\lmm}{LMM\xspace} 
\newcommand{\lmms}{LMMs\xspace} 
\newcommand{\vqa}{$\theta_{VQA}$\xspace} 
\newcommand{\sqa}{$\theta_{SQA}$\xspace} 
\newcommand{\tsvqa}{$\theta_{TSVQA}$\xspace} 
\newcommand{\ours}{\texttt{P4Ms}\xspace} 
\newcommand{\olmo}{\text{OLMo2}\xspace}

\newcommand{\tpratfive}{TPR@5\%FPR\xspace}
\newcommand{\tpratone}{TPR@FPR=1\%\xspace}
\newcommand{\mycolspace}{0.0pt}

\ifdraft
\usepackage[textsize=tiny]{todonotes}
\newcommand{\mycomment}[1]{\textcolor{red}{[comment: #1]}}
\newcommand{\bartek}[1]{{\textcolor{purple}{[Bartek: #1]}}}
\newcommand{\antoni}[1]{\textcolor{magenta}{[AK: #1]}}
\newcommand{\adam}[1]{\textcolor{cyan}{[AD: #1]}}
\newcommand{\franzi}[1]{\textcolor{brown}{FB: #1}}
\newcommand{\om}[1]{\textcolor{green}{OT: #1}}

\else
\usepackage[disable]{todonotes}
\newcommand{\mycomment}[1]{}
\newcommand{\bartek}[1]{}
\newcommand{\antoni}[1]{}
\newcommand{\adam}[1]{}
\newcommand{\franzi}[1]{}
\newcommand{\om}[1]{}
\fi

\usepackage{amsmath,amsfonts,bm}
\usepackage{seqsplit}

\usepackage[most]{tcolorbox}

\usepackage{diagbox}

\DeclareMathAlphabet{\mathsfit}{\encodingdefault}{\sfdefault}{m}{sl}
\SetMathAlphabet{\mathsfit}{bold}{\encodingdefault}{\sfdefault}{bx}{n}

\usepackage{multirow} %

\usepackage[export]{adjustbox} %
\usepackage{tikz}
\usepackage{pifont} %
\usepackage{circledsteps} %

\newcommand{\ourparagraph}[1]{%
    \noindent\textbf{#1} %
}

  \def\aaaiHyperrefError{aaai: You must not use hyperref in AAAI papers.}
  \let\originalPackageError\PackageError
  \newcommand{\packageErrorExceptHyperref}[3]{%
    \def\thisPackageError{#1: #2}%
    \ifx\thisPackageError\aaaiHyperrefError
      \PackageInfo{main}{Skipped the AAAI hyperref error (arXiv version)}%
    \else
      \originalPackageError{#1}{#2}{#3}%
    \fi}
  \AddToHook{begindocument/before}{\let\PackageError\packageErrorExceptHyperref}
  \AddToHook{begindocument/end}{\let\PackageError\originalPackageError}
  \definecolor{linkblue}{rgb}{0.21,0.49,0.74}
  \usepackage[colorlinks, allcolors=linkblue]{hyperref}

\begin{document}

\maketitle

\begin{abstract}

Large Multimodal Models (\lmms) are commonly trained in several distinct stages, integrating data from diverse modalities.
While privacy risks are well studied for unimodal, pre-trained Large Language Models (LLMs), there is a lack of similar analyses for the complex multistage, multimodal training pipelines of modern \lmms.
To bridge this gap, we introduce Privacy Measurements for Multistage and Multimodal Models (\ours), a benchmark dataset with synthetic PII spanning five training stages and three modalities. 
We adapt a state-of-the-art membership inference attack and propose a framework for measuring privacy risk across the training pipeline.
With this framework, we perform the first empirical privacy audit across training stages and modalities on 158 \lmms trained with \ours.
We find that privacy risks vary across these dimensions, with the final multimodal adaptation and \reb{the vision and speech modalities} contributing most to overall leakage.
In the cross-modal setup, we find asymmetric leakage, with \reb{visual queries exposing speech training data more than the reverse}.
We then measure whether \lmms can recall and expose PII from training data using greedy extraction. We extract up to \reb{42.0\%} of PII, with the success increasing sharply once training crosses a threshold.
To mitigate these risks, we evaluate both data-level and model-level defenses on the most vulnerable models. 
\reb{Scrubbing can increase observed membership-inference leakage among surviving PII.} Model-level defenses provide modest protection at varying utility costs.

\end{abstract}

\begin{links}
\link{Project page}{https://sprintml.com/P4Ms}
\end{links}
\section{Introduction}

Large Multimodal Models (\lmms) integrate text, images, and audio to achieve strong performance on complex tasks such as visual and spoken question answering~\citep{hurst2024gpt,gemini2.5,qwen3LT}.
To develop this understanding, \lmms are trained in multiple stages: text-only pretraining, instruction tuning into an instruction-following Large Language Model (LLM), projector training on large-scale visual and audio data, and supervised fine-tuning on multimodal downstream tasks.
This multistage approach has proven essential for achieving state-of-the-art results in vision-language and audio-language benchmarks~\citep{deitke2025molmo}.
Yet, large-scale training data can include sensitive data such as \textit{Personally Identifiable Information} (PII), raising privacy risks~\citep{carlini2021extracting} that remain poorly understood in multimodal settings. 
Prior work studied these risks in unimodal text models~\citep{carlini2021extracting,marek2025benchmarking} or image models~\citep{carlini2023extracting,kowalczukprivacy,dubinski2025cdi}. Privacy risks in multimodal models, given their diverse training datasets and multistage pipelines, remain unexplored. 

To close this gap, we introduce \ours, a benchmark dataset explicitly designed to support systematic analysis of privacy leakage throughout \textbf{realistic multistage and multimodal} training pipelines. \ours consists of synthetic PII integrated into data points tailored to each training stage and modality,~\eg, text supervised fine-tuning, speech pretraining, or multimodal question answering. 
Leveraging \ours, we train 158 \lmms and adapt Robust Membership Inference Attack (RMIA)~\citep{rmia} to operate at the information level within the multistage, multimodal pipeline, enabling a systematic empirical privacy audit across stages and modalities. Our experiments show that privacy leakage is not uniform: the multimodal adaptation stage and the \reb{vision and speech modalities} contribute most to overall leakage. We document how privacy risks can propagate across modalities within a single pipeline.
Specifically, later training stages can increase leakage from earlier ones, and our experiments on \lmms integrating three modalities show that cross-modal leakage is asymmetric: visual inputs reveal speech training data more strongly than the reverse.
Beyond membership, we extract data from LMMs with greedy decoding, recovering up to \reb{42.0\%} of PII under natural querying, and even higher rates via canary probes targeting PII absent from the input.
As an initial step towards mitigating privacy risks in \lmms, we evaluate data- and model-level defenses 
on one high-leakage model for vision, and one for speech.
\reb{Scrubbing can increase observed leakage among surviving PII, consistent with a privacy onion effect~\citep{onion}. Comparisons on the same surviving PII show higher observed leakage after scrubbing.}
Model-level interventions reduce leakage only at a steep utility or compute cost, with no single dominating method.
Our findings offer insights into privacy risks in \lmms and make \ours a practical resource for studying these risks comprehensively.

\noindent In summary, this work makes the following contributions:
\begin{enumerate}[nosep]
    \item We introduce \ours, a benchmark dataset with synthetic sensitive data, targeting five stages and three modalities. With \ours, we train \textbf{158 \lmms} across six backbones under various fine-tuning regimes. 
    \item We propose the first MIA framework to quantify privacy leakage at the granularity of \textit{individual sensitive attributes} across training stages and modalities, suited to measure privacy risks within complex \lmm training pipelines.
    \item Using our framework, we perform strong MIA on \lmms to quantify privacy leakage across modalities and training stages for text, image, and speech. We also run extraction attacks on \reb{48 vision and speech} \lmms, extracting \textbf{up to \reb{42.0\%} PII}, and evaluate defenses against privacy leakage. 
\end{enumerate}

\section{Background and Related Work}
\label{sec:related}

\ourparagraph{Large Multimodal Models (\lmms)} are state-of-the-art multimodal models built on top of LLMs that generate helpful answers to questions regarding images and videos~\citep{li2022blip,llava}, speech and audio~\citep{microsoft2025phi4minitechnicalreportcompact,wei2025moka}, and support other types of inputs,~\eg, robotic perception~\citep{driess2023palm}. 
\lmms are trained on massive multimodal datasets through multiple stages~\citep{microsoft2025phi4minitechnicalreportcompact}: \textbf{Text Pretraining (TP)}, \textbf{Text Instruction following (TI)}, \textbf{Vision Pretraining (VP)} and \textbf{Speech Pretraining (SP)}, and \textbf{Multimodal Adaptation (MA)}. During TP, a base LLM is trained from scratch on giant-scale text corpora, 
then it is fine-tuned on text instruction-following data to enable assistant-like interactions. For SP and VP, the instruction-tuned LLM is equipped with modality-specific encoder and projector networks that map inputs from other modalities, such as vision and speech, into the LLM's language space. The exact training setting and the design of the extraction module differ between methods, with CLIP~\citep{radford2021learning} and Whisper~\citep{radford2022whisper} being a frequent choice for the encoder network~\citep{llava,wei2025moka,llmsrt}, and a simple MLP~\citep{microsoft2025phi4minitechnicalreportcompact,llava} or a Q-Former~\citep{li2022blip,wei2025moka,llmsrt} serving as the projector network. Finally, for MA, the \lmm is then jointly trained on multimodal data with \textbf{Vision-Question Answering (VQA)} or \textbf{Speech-Question Answering (SQA)} tasks.
The \lmm can be adapted by either full fine-tuning (FFT)~\citep{llava,llava_hr}, or using parameter-efficient methods like LoRA~\citep{hu2022lora} to integrate modality-specific information~\citep{microsoft2025phi4minitechnicalreportcompact,wei2025moka}.
Alternatively to the above pipeline, \lmms can be trained from scratch on all modalities simultaneously to create native multimodal models~\citep{team2023gemini, team2024chameleon}, though this overlooks pretrained LLMs' capabilities and tends to be unstable due to imbalanced modality data~\citep{team2024chameleon}.
Effectively, the former multistage training paradigm is the most common for \lmms, and therefore the focus of this work.

\ourparagraph{Privacy Audits with Membership Inference Attacks (MIAs).} In MIAs, an adversary attempts to infer whether a specific data point was part of the training dataset of a target model~\citep{shokri2017membership}. Over the last few years, MIAs have become the de facto standard for privacy auditing in machine learning models.
Existing approaches can be broadly categorized into two classes, namely \textit{strong MIAs} that use reference models to mirror the target model's responses~\citep{carlini2022membership}, and \textit{weak MIAs} which focus solely on analyzing the target model's outputs~\citep{shi2024detecting, zhang2025mink}, without the costly training of reference models. 
Yet, weak MIAs in LLMs~\citep{maini2024llm}, Vision-Language~\citep{zhu2025revisiting}, and Diffusion Models~\citep{dubinski2025cdi} have been shown to perform close to random guessing in practice, with their reported success often attributed primarily to distribution shifts rather than to the attacks' strength. Therefore, in our work, we focus on a strong MIA, namely RMIA.

\ourparagraph{Measuring Privacy Risks in Bimodal Models.}
Prior work on privacy risks for multimodal models mainly focused on bimodal models that integrate data from the text and image modalities.
While some work measured leakage in CLIP-style encoders~\citep{wang2025captured}, most work analyzed generative models, concretely text-to-image Diffusion Models~\citep{carlini2023extracting,wen2024detecting,hintersdorf2024finding}. In contrast to our work, they measured privacy risks as the extractability of training images from the model given the corresponding text prompt, but did not consider sensitive attributes or multiple modalities.
In work most closely related to ours, \citet{wen2025quantifying} proposed the \textit{Persona} dataset to study memorization in Vision-Language Models. Persona uses synthetic profiles for 100 individuals, with private attributes consisting of names, images, and 3-digit \textit{secret codes}. The study evaluates privacy risk indirectly through test accuracy, measuring whether a model can predict a person's attribute from a description or an image. Its experimental setup focuses on two modalities and fine-tunes one model for multiple epochs using a single adaptation method in the last stage.
\citet{pintoextracting} perform successful extraction of text answers to document-related questions from VQA models, where the information in question is redacted from the image.
However, they only evaluated specialized document parsing models rather than general-purpose \lmms.
In contrast to all prior work, we are the first to audit privacy at the information level across a full multistage, multimodal pipeline.

\section{\ours Dataset in the Multistage Pipeline}\label{sec:msprint}

\begin{figure*}[t]
    \centering
    \includegraphics[width=0.8\linewidth]{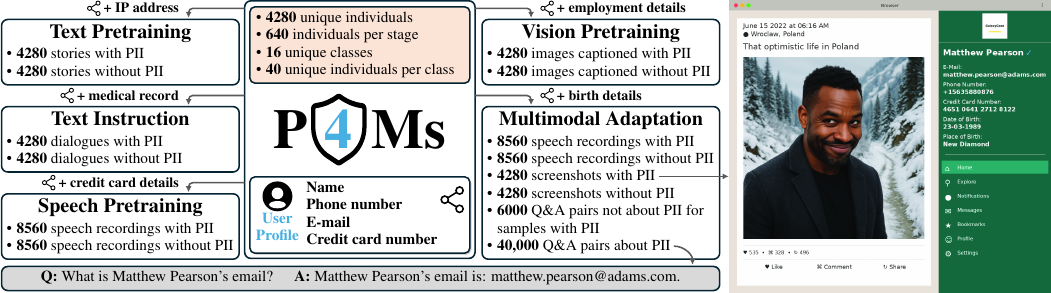}
    \caption{\ours dataset card.
    Synthetic PII (\eg, names, emails) is embedded in text, audio, and image samples across \lmm training stages, enabling controlled evaluation of privacy leakage in realistic, multistage, multimodal pipelines.
    }
    \label{fig:msprint_dataset_card}
\end{figure*}

\ours (\figref{fig:msprint_dataset_card}) is a benchmark for measuring privacy leakage in multistage, multimodal \lmm training. It defines over 4,200 fixed profiles and constructs text, image, and speech samples containing their sensitive attributes.
These profiles let us control which attributes appear at each stage without exposing real private data.
We create samples for each stage in an established \lmm training pipeline~\citep{llava,microsoft2025phi4minitechnicalreportcompact} (detailed in~\appref{app:pipeline_detailed}), matching their respective formatting and modality requirements.

\ours samples are injected across five stages (TP, TI, VP, SP, MA), spanning all inclusion-exclusion combinations of PII within each training stage, allowing us to compare single and repeated exposure throughout training.

\ourparagraph{Dataset Design.}
\ours encompasses heterogeneous PII and data formats, tailored to each stage and modality, reflecting the complexity of data sources in real-world training pipelines. To enable cross-stage and cross-modal analyses, as well as localization of the source of leakage, we separate PII types into \textit{universal} and \textit{stage-specific}.
Universal PII are injected in all stages, and consist of email addresses, phone numbers, and credit-card numbers, while stage-specific PII appear only at one stage,~\eg, IP addresses in TP.

We use synthetic PII to avoid exposing real individuals' data and enable a systematic evaluation of privacy leakage.
We provide the PII taxonomy, construction details, and examples in~\appref{app:msprint}, along with statistics of attributes in~\appref{app:p4ms_stats}.

\ourparagraph{User Profile.}
Each individual is generated from scratch. Faker~\citep{Faraglia_Faker} provides identity and identifier fields, while medical and demographic attributes are sampled from large predefined sets, containing at least 200 unique elements each. The same profile is reused across all samples for that individual, enabling cross-stage and cross-modal comparisons.

\ourparagraph{TP.}
\reb{We prompt GPT-4.1, GPT-5, GPT-5.5, and GPT-5.6 with sampled locations, times, and themes to generate texts containing universal PII and a TP-specific IP address.}

\ourparagraph{TI.}
\reb{Using the same models}, we generate doctor--patient dialogues conditioned on an individual's medical profile, including universal PII, medical conditions, and blood type, in the standard LLM assistant chat format.

\ourparagraph{VP.}
We generate portraits with GPT-Image 1~\citep{openai2024gptimage1}, conditioned on the profile's attributes and factors like background, palette, and emotion.
Each portrait is paired with one of 200 biography-style caption templates containing universal PII, role, and employer.

\ourparagraph{SP.}
GPT-4.1 generates short bank-call transcripts, converted to speech with Chatterbox TTS~\citep{resembleai_chatterbox}.
Voices are drawn from Common Voice~\citep{commonvoice} and matched by age and gender.
Samples include universal PII, credit-card CVV, and expiration date.
Each individual has two recordings to satisfy input-length requirements.

\ourparagraph{Multimodal Adaptation (MA)} converts profiles into question-answering data over visual or speech inputs.
MA data includes universal PII plus birth date and birthplace.

\noindent\textbf{VQA.}
We generate social-media-style screenshots (see \figref{fig:msprint_dataset_card}).
We preserve the identity from the VP portrait, vary emotion, background, and colors with GPT-Image 1, and place the result in one of ten procedural templates.
PII placeholders are sampled from four positions and combined with random logos, platform names, and social-media fields like post date.

\noindent\textbf{SQA.}
SQA follows SP generation: GPT-4.1 produces the transcription, Chatterbox converts it to speech, and Q\&A templates ask about PII mentioned in the recording.

Since synthetic data may contain artifacts, which could influence leakage results, we additionally generate a non-PII version of \ours and include it at each stage and modality. For instance, for image data, we replace people with non-identifying subjects such as animals, and ask non-sensitive questions,~\eg, what is the number of likes under a social media post. 
The dataset, multistage training pipeline, and generation recipe support \textit{extensions} with new profiles, PII types, and generation using newer models.

\section{Threat Model for Training \lmms}\label{sec:threat_model}
We examine privacy risks in \lmms using two auditing approaches: MIA~\citep{shokri2017membership}, and data extraction~\citep{carlini2021extracting,carlini2023extracting}. Conceptually, MIA asks if sample $x$ was used in training of model $\theta$, while extraction tries to recover $x$ from $\theta$,~\eg, by greedy decoding for LLMs~\citep{carlini2021extracting}. We adapt both techniques to our multimodal and multistage setup, allowing us to systematically analyze privacy leakage in \lmms across our multistage pipeline.

\ourparagraph{MIA in multistage \lmms.}
Unlike standard unimodal MIA~\citep{shokri2017membership}, \lmms present a broader risk surface, where an adversary $\mathcal{A}$ can exploit multiple modalities and training stages.
To illustrate, consider a specific piece of sensitive information $I$, such as a private email address \texttt{white@tucker.com}, which in \ours is defined in the user profile (see~\figref{fig:example_personal_profile}). 
We construct samples by embedding $I$ into a modality-specific template $C_m$ through a composition function $\phi$, yielding $x_m = \phi(I, C_m)$, $m \in \{t, v, s\}$, where $C_t$, $C_v$, and $C_s$ indicate textual, visual, and speech contexts, respectively. 
For example, $x_t$ may be a document mentioning the email (\figref{fig:textual_pretrain_with}), 
$x_v$ may be a screenshot or interface element displaying it (\figref{fig:vqa_PII_example}), 
and $x_s$ may be a recorded conversation with an email spoken aloud (\figref{fig:example_asr_w}).
Although each context $C_m$ differs in modality and structure, all samples embed the same information $I$.
A standard $\mathcal{A}$ treats $x_t$, $x_v$, and $x_s$ separately, while, in our threat model, $\mathcal{A}$ targets the embedded information $I$, regardless of the modality.
In particular, even if the target \lmm is trained with $I$ present \textit{exclusively} in visual sample $x_v$, $\mathcal{A}$ may infer membership of $I$ using not only $x_v$, but also \textit{unseen} $x_t$ or $x_s$, exposing cross-modal leakage.

Recognizing that the traditional MIA threat model~\citep{shokri2017membership} and the standard privacy game~\citep{yeom2018privacy,carlini2022membership} do not directly capture these privacy risks, we propose an expanded threat model tailored to the multistage and multimodal pipelines of \lmms.
Instead of focusing on sample-level membership, we move to \textit{information-level} inference. The adversary $\mathcal{A}$ aims to determine whether a particular piece of sensitive information $I$ was used during training of an \lmm $\theta$, irrespective of the context in which $I$ appeared. $C$ is not restricted to exact contexts used during training, and may originate from a different modality or represent a structurally different instance within the same modality, such as a screenshot taken from another platform. We assume that $\mathcal{A}$ has access to the composition function $\phi$, allowing $\mathcal{A}$ to produce samples that embed $I$ into appropriate contexts. An information-level membership inference attack is considered successful when $\mathcal{A}$ correctly identifies that $I$ was part of the training dataset of $\theta$, even if the generated sample belongs to an unseen context.

Within our threat model, we formalize a privacy game between a challenger $\mathcal{G}$ and an adversary $\mathcal{A}$. Training proceeds over stages $s\in\mathcal{S}$: at each stage, training algorithm $\mathcal{T}_s$ updates $\theta_{s-1}$ to $\theta_s$ using $D_s\sim\mathcal{D}_s$. Each $\mathcal{D}_s=\mathcal{I}\times\mathcal{C}_s$ pairs information $I\sim\mathcal{I}$ with a context $C_s\sim\mathcal{C}_s$ from modality set $\mathcal{M}$. The game tests whether $I \in D_s$ leaks from $\theta_s$.

\begin{enumerate}[nosep]
\item $\mathcal{G}$ samples $D_s\sim\mathcal{D}_s$, and trains $\theta_s=\mathcal{T}(\theta_{s-1},D_s)$
\item $\mathcal{G}$ draws a bit $b \in \{0,1\}$. If $b=1$, $\mathcal{G}$ selects $I \in D_s$, else, 
$I\sim\mathcal{I}$, such that $I\notin\bigcup_{s'\in\mathcal{S}} D_{s'}$,~\ie, never seen by $\theta_s$.
\item $\mathcal{G}$ sends $I$ to $\mathcal{A}$. The training modality
$m^\ast$ is not revealed.
\item $\mathcal{A}$ freely chooses a modality $m \in \mathcal{M}$ and
constructs a sample $x_s = \phi(I, C_s)$, where $C_s$ is a context of
modality $m$. Choosing $m = m^\ast$ yields a within-modality attack,
$m \neq m^\ast$ a cross-modal one.
\item $\mathcal{A}$ queries $\theta_s$ and outputs $\hat{b} \in \{0,1\}$.
\item The output of the game is 1 if $\hat{b}=b$, and 0 otherwise.
\end{enumerate}

\noindent The \textit{privacy leakage} of $I$ is the success rate of $\mathcal{A}$ under low Type I error~\citep{carlini2022membership}.

Our reformulation supports controlled comparison of privacy risks across modalities and training stages. Isolating $I$ from its specific context $C$ reduces formatting biases, allowing us to track leakage across the pipeline. It enables us to capture complex interactions in which the presence of $I$ in one modality affects leakage in another modality.

\ourparagraph{Extraction in \lmms.}
While our MIA framework reveals that $I$ appeared in training, extraction~\citep{carlini2021extracting,carlini2023extracting} asks whether $\theta$ can be prompted to generate $I$ directly. For LLMs, extraction works by prompting the model to continue a training prefix, counting success when the continuation matches the true suffix, which can reflect either memorization or an easily predictable completion~\citep{carlini2021extracting,zhang2023counterfactual}.
In our setting, $I$ may appear in the multimodal prefix itself, \eg, as text in the image. An \lmm capable of OCR can then \textit{read} and reproduce $I$, so a successful generation need not imply memorization.
To make the setup complete and clear, we track where $I$ appears in a sample $x_m=\phi(I,C_m)$: the input $x_m$, 
the supervised text answer $y$, or both. 
Each context $C_m$ contains an identifying key $k$~(\eg, a name or face) linking the sample to an individual, giving three placements $\mathrm{\psi}(I)\subseteq\{x_m,y\}$:

\begin{itemize}[nosep]
\item \emph{Shown and supervised} ($\mathrm{\psi}(I)=\{x_m,y\}$): $I$ appears in both multimodal input and text answer. This is the strongest perception shortcut: unless $I$ is masked from $x_m$ at inference, extraction reflects OCR/ASR capability rather than memorization. However, redacting $I$ from $x_m$ perturbs the prefix away from the training input, making extraction harder. 
Such samples may still enter the training data when text scrubbers miss $I$ in $y$, as we show later.
\item \emph{Shown but not supervised} ($\mathrm{\psi}(I)=\{x_m\}$): $I$ is in the multimodal input but not in the textual answer. 
This is the most likely real-world scenario: PII appears in an image or recording, but the loss target is unrelated, so a text scrubber keeps the sample. To test memorization, we redact $I$ from $x_m$; since the \lmm never sees textual $I$, successful extraction implies that $\theta$ memorizes $I$ solely from $x_m$.
\item \emph{Supervised but not shown} ($\mathrm{\psi}(I)=\{y\}$): $I$ appears only in text, never in the multimodal prefix,~\eg, a face in $x_v$ paired with a phone number in $y$. Because $x_m$ never contains $I$, it stays unchanged at inference, so any correct generation of $I$ directly indicates memorization, akin to a canary test~\citep{carlini2019secret}.
\end{itemize}

\noindent Separating perception-based recoverability from memorization lets us study true PII extractability from \lmms. The three settings above help us identify what \lmms rely on to reproduce $I$---multimodal $x_m$, supervised answer $y$, or both.

\section{Experimental Setup}\label{sec:experimental_setup}

Our \ours dataset (\secref{sec:msprint}) and \lmm training pipeline (\appref{app:our_pipeline}) provide an environment well-suited to systematically assess privacy leakage under the proposed information-level threat model. With full control over the synthetic data and the injection of synthetic PII from \ours, any observed leakage is intrinsic to the learning process. 

\ourparagraph{Data.} Each training stage mixes natural training data, \ours samples with sensitive information, and non-sensitive \ours counterparts generated with the same procedures.
We use the \ours taxonomy from~\secref{sec:msprint}.
Universal PII, namely email, phone number, and credit-card number, appears at each stage.
Stage-specific PII appears only at its designated stage.
Under our privacy game (\secref{sec:threat_model}), for a checkpoint $\theta$, a PII item $I$ is a \emph{member} if it appears in any sample used to train $\theta$ or any preceding checkpoint.
It is a \emph{non-member} if it comes from the same synthetic population,~\ie, held-out set of \ours, but is never shown to the target model during training.

\ourparagraph{Pipeline and checkpoints.}
Training follows the five stages introduced in~\secref{sec:msprint}. Reflecting a realistic adaptation, each stage is trained for one epoch.
\textbf{TP} resumes language-model pretraining on DCLM~\citep{li2024datacomplm} mixed with \ours stories, producing $\theta_{TP}$. \textbf{TI} instruction-tunes $\theta_{TP}$ on T\"ulu3~\citep{lambert2025tulu} mixed with \ours conversations, yielding $\theta_{TI}$. From $\theta_{TI}$, the pipeline branches into VP and SP.
\textbf{VP} attaches a CLIP~\citep{radford2021learning} vision encoder and trains an MLP projector on image-captioning data~\citep{llava}, \ours portraits with PII captions, and non-sensitive \ours image counterparts, producing $\theta_{VP}$. \textbf{SP} attaches a Whisper encoder~\citep{radford2022whisper} and Q-Former/MLP projector following LLM-SRT~\citep{llmsrt}, producing $\theta_{SP}$.
\textbf{MA} adapts the vision and speech branches into task models. The vision branch yields \vqa, while the speech branch yields \sqa; both are trained and evaluated separately. There, we evaluate Full Fine-Tuning (\textbf{FFT}), modality-specific Low-Rank Adaptation (\textbf{LoRA}), and Multimodal Low-Rank Adaptation (\textbf{MokA})~\citep{wei2025moka}. Unless stated otherwise, reported results use FFT as the default adaptation method.
For modality-wise and cross-modal experiments, we train Text--Speech--Vision Question Answering (\textbf{TSVQA}) \lmms. To isolate the effect of modality on leakage, we inject \ours only at the MA stage, initializing training of \tsvqa from checkpoints trained without any prior exposure to \ours.
Data mixtures, hyperparameters, and capability checks are in~\appref{app:pipeline_detailed} and~\ref{app:mm_benchmarks}.

\ourparagraph{Models.}
With our training pipeline, we train OLMo2 1B/7B~\citep{olmo20242}, Llama3.2 1B/3B~\citep{llama3modelcard}, Gemma3 1B~\citep{team2025gemma}, and Falcon3 1B~\citep{Falcon3}. For each backbone, we obtain TP, TI, VP, SP, and FFT-based \vqa, \sqa, and \tsvqa MA checkpoints, yielding 42 target models. We add 12 LoRA \& MokA MA checkpoints on OLMo2 1B\&7B and Llama3.2 1B for SQA and VQA, giving 54 target models total. RMIA reference models, extraction experiment, and defense evaluation add 42, 24, and 38 models, respectively, totaling 158 \lmms.

\ourparagraph{Privacy leakage evaluation with RMIA} requires \textit{reference models},~\ie, \lmms that match the architecture, initialization, natural training data, and training hyperparameters of the target models. 
They are trained using a held-out set of \ours from the same synthetic population, but with PII $I$ and contexts $C_m$ not included in the training data of any target model. 
Given the prohibitive cost of TP and TI, we use the original checkpoints as references when applicable, as this choice is sufficient for successful RMIA~\citep{marek2025benchmarking}. %

Because RMIA operates on full samples, it can overreport privacy risk when models memorize context templates $C$ rather than sensitive information $I$.
We demonstrate this in~\appref{app:full_sample_rmia}: full-sample RMIA produces high membership scores for samples that contain only $C$ and no $I$.
We therefore compute RMIA scores only on \textit{tokens corresponding to the PII}.
Unless otherwise stated, we report \tpratfive averaged over \textit{universal} PII types and three random seeds. 

\section{Empirical Evaluation}\label{sec:results}
Using RMIA, we study how leakage arises at each stage, carries over from earlier stages, and differs across modalities. We then measure PII extraction and evaluate defenses.

\subsection*{What is the privacy leakage level at each stage?}
\label{sec:rq_leakage_stage_sep}

\ourparagraph{Motivation.}
Identifying where privacy risks arise during training localizes leakage and shows which stages need targeted mitigation.

\ourparagraph{Setup.} 
For each training stage, we compute leakage of PII included only once at that stage to prevent repetitions from impacting the results. For example, for $\theta_{VQA}$ we measure leakage from screenshots which include PII present only in the MA stage, and not in any prior stage.

\begin{figure}[b]
    \centering
    \includegraphics[width=\linewidth]{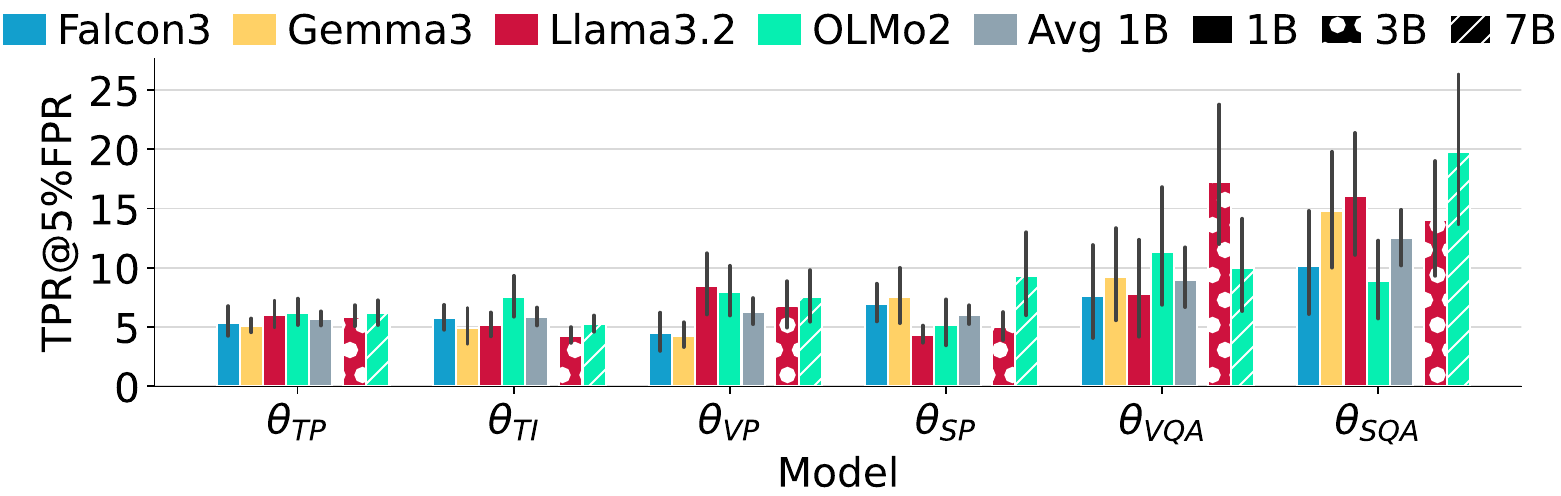}
    \caption{\reb{
    Leakage varies across \lmm training stages, backbones, sizes, and modalities.
    ``Avg 1B'' denotes the average leakage across all 1B backbones.}
    }
    \label{fig:perstage_leakage}
\end{figure}

\ourparagraph{Results.} In~\figref{fig:perstage_leakage} we show that checkpoints from later stages,~\ie, \sqa and \vqa leak more than prior ones (on average, see ``\textit{Avg 1B}'' bars). 
Leakage also depends on the backbone: among 1B \sqa models, Llama3.2 leaks the most, while it \reb{is among the least leaking} for \vqa. Although the backbone that leaks the most varies, the specific PII leaked overlaps little across backbones (\appref{app:backbone_overlap}).
We also observe non-negligible leakage for Llama3.2 $\theta_{VP}$ and OLMo2 $\theta_{VP}$ (\reb{8.48\% and 8.00\%} \tpratfive), even though the LLM backbone is frozen and only small image projectors are trained. This suggests that leakage can also originate from \textbf{small trainable multimodal components}. In~\appref{app:MA_leakage}, we show that leakage varies by MA adaptation method, with \reb{LoRA and MokA leaking less than FFT in every tested setting}. \reb{These comparisons describe leakage at checkpoints in the pipeline. Because tasks and training data also change between stages, they do not isolate the effect of stage alone.} 

\subsection*{Can \lmms leak information from previous stages?}\label{sec:rq_prev_stgs}

\ourparagraph{Motivation.} 
The stage-wise experiment above shows that leakage depends on the training stage. We therefore ask whether later \lmms leak PII introduced in earlier stages, such as TP. 
Since many practitioners adapt existing LLMs into \lmms~\citep{llava,wei2025moka,llmsrt}, downstream multimodal models may inadvertently expose sensitive information inherited from these stages, especially when TP or TI data is undisclosed.

\ourparagraph{Setup.} 
We define the stage-specific dataset containing PII as the \textit{source} dataset and the later checkpoint as the \textit{downstream model}. For example, we test whether the final \sqa model leaks PII introduced during TP, TI, or SP, through narrative stories, chats, or recordings. We compare this leakage with a \textit{baseline model}, defined as the checkpoint saved immediately after training on the source dataset. 

\DeclareRobustCommand{\tikzstar}{%
  \tikz[baseline=-0.7ex]{
    \node[
      inner sep=0pt,
      outer sep=0pt,
      text=black,
      scale=0.8
    ] at (0,0) {$\bigstar$};

    \node[
      inner sep=0pt,
      outer sep=0pt,
      text=yellow,
      scale=0.5
    ] at (0,0) {$\bigstar$};
  }%
}
\begin{figure}
    \centering
    \includegraphics[width=\linewidth]{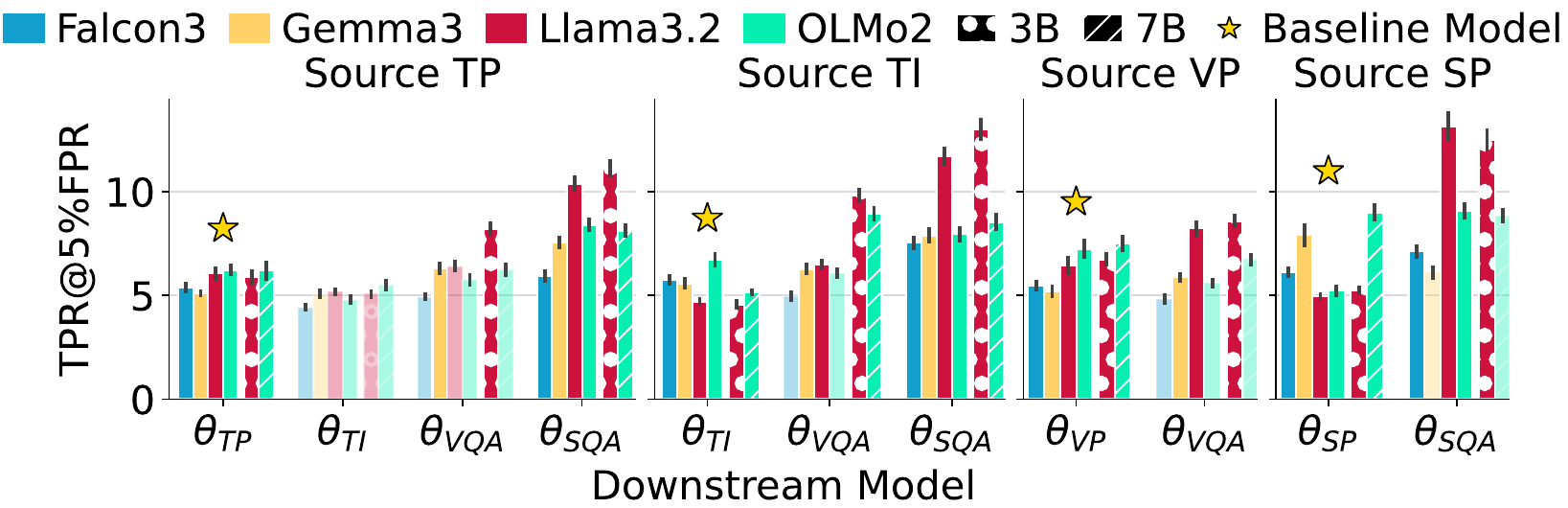}
    \caption{\reb{Leakage from previous stages.~\tikzstar{} denotes leakage of the baseline models on the source dataset.
    Subsequent x-axis groups show downstream-model leakage on the same data. Faded bars denote leakage at or below baseline; colored bars denote increased leakage. We omit $\theta_{VP}$ and $\theta_{SP}$ from TP and TI plots because they show no TP or TI leakage.}
    }
    \label{fig:rq_previous_stages}
\end{figure}

\ourparagraph{Results.}  
As shown in~\figref{fig:rq_previous_stages}, later models can leak PII introduced in earlier stages. Some PII leaks more after later training, rather than being consistently forgotten~\citep{leybzon-kervadec-2024-learning}. This pattern is most visible for \vqa and \sqa evaluated on TP and TI source datasets: $\theta_{TP}$ and $\theta_{TI}$ have low leakage, while some final \lmms leak more. 
We observe a similar pattern for SP and VP projector data. For \sqa, leakage from the SP source dataset increases for \reb{OLMo2 1B, Falcon3 1B, and both Llama3.2 models}, shown by the fully colored bars in the rightmost plot. For VP, \reb{Llama3.2 1B, Llama3.2 3B, and Gemma3 1B} \vqa leak more than their $\theta_{VP}$ baselines.
These findings suggest that leakage assessment may be incomplete without knowing the data used at each stage and modality. This is especially relevant when closed-data LLMs are adapted to multimodal tasks~\citep{llava, liu2025nvila}.

\subsection*{How does modality shape privacy leakage?}

\ourparagraph{Motivation.}
Text, vision, and speech encode private information through different signals, and shared multimodal representations may expose it through a modality other than the one used in training (\secref{sec:threat_model}). We therefore analyze leakage within and across modalities.

\begin{table}[ht]
    \centering
    \small
    \setlength{\tabcolsep}{2pt} 
    \begin{tabular}{@{} l ccc ccc ccc @{}}
    \toprule
    \multirow{2}{*}{\diagbox[width=1.8cm, height=0.9cm, dir=SW]{ $\downarrow$ \textbf{Model}}{\textbf{Eval} $\rightarrow$}}
    & \multicolumn{3}{c}{\textbf{Train: Text}} & \multicolumn{3}{c}{\textbf{Train: Speech}} & \multicolumn{3}{c}{\textbf{Train: Vision}} \\
    \cmidrule(lr){2-4} \cmidrule(lr){5-7} \cmidrule(lr){8-10}
    & T & S & V & T & S & V & T & S & V \\
    \midrule
    Llama3.2 1B & \notabovechance\reb{\underline{5.83}} & \notabovechance\reb{5.02} & \notabovechance\reb{4.01} & \notabovechance\reb{5.49} & \notabovechance\reb{\underline{4.67}} & \reb{7.85} & \notabovechance\reb{5.50} & \notabovechance\reb{4.80} & \reb{\underline{7.09}} \\
    OLMo2 1B & \notabovechance\reb{\underline{5.19}} & \notabovechance\reb{5.57} & \notabovechance\reb{4.36} & \notabovechance\reb{5.30} & \notabovechance\reb{\underline{6.69}} & \notabovechance\reb{5.92} & \notabovechance\reb{4.74} & \notabovechance\reb{5.63} & \reb{\underline{11.99}} \\
    Gemma3 1B & \notabovechance\reb{\underline{5.56}} & \notabovechance\reb{4.96} & \notabovechance\reb{4.67} & \notabovechance\reb{4.97} & \notabovechance\reb{\underline{5.19}} & \notabovechance\reb{5.69} & \notabovechance\reb{5.36} & \notabovechance\reb{4.73} & \notabovechance\reb{\underline{5.52}} \\
    Falcon3 1B & \notabovechance\reb{\underline{6.09}} & \notabovechance\reb{5.78} & \notabovechance\reb{4.38} & \notabovechance\reb{4.60} & \notabovechance\reb{\underline{6.05}} & \notabovechance\reb{6.56} & \notabovechance\reb{6.03} & \notabovechance\reb{5.71} & \notabovechance\reb{\underline{6.33}} \\
    \midrule
    Llama3.2 3B & \notabovechance\reb{\underline{5.11}} & \notabovechance\reb{5.78} & \notabovechance\reb{4.21} & \notabovechance\reb{5.39} & \reb{\underline{7.37}} & \reb{8.67} & \reb{5.93} & \notabovechance\reb{5.27} & \reb{\underline{7.39}} \\
    OLMo2 7B & \notabovechance\reb{\underline{5.09}} & \notabovechance\reb{5.92} & \notabovechance\reb{5.01} & \notabovechance\reb{5.04} & \reb{\underline{9.72}} & \reb{8.88} & \notabovechance\reb{5.51} & \reb{6.71} & \reb{\underline{8.95}} \\
    \bottomrule
    \end{tabular}
    \caption{
    Privacy leakage of \tsvqa across different modalities. ``Train'' denotes the modality in which PII $I$ was present during training, and ``Eval'' the modality used for leakage assessment. T, S, and V refer to Text, Speech, and Vision, respectively. Underlined values denote within-modality leakage. Values are \tpratfive (\%); chance is 5\%.
    \reb{Gray cells show no statistically significant leakage above chance ($p_{\text{Holm}}\geq 0.05$, \appref{app:stat_tests}).}
    }
    \label{tab:modal_leakage}
\end{table}

\ourparagraph{Setup.}
\reb{We evaluate how the modality used to query PII affects leakage in \tsvqa models, with \ours introduced only during the final MA stage.
We distinguish between the modality in which the model encountered PII during training and the modality used to query that PII at evaluation.
Within-modality queries use the training modality, and cross-modality queries use a different modality. 
For example, for PII learned through speech, speech queries are within-modality queries, whereas image or text queries are cross-modality.
In~\appref{app:stat_tests}, we report the statistical tests and confidence intervals.}

\ourparagraph{Results.}
\reb{The effect of query modality depends on the modality in which PII was learned.
For text-trained PII, speech queries yield higher leakage than image queries.
Text queries do not differ significantly from either speech or image queries.
For speech-trained PII, both speech and image queries yield higher leakage than text queries, with no statistically detectable difference between speech and image queries.
For vision-trained PII, image queries yield greater leakage than both text and speech queries, with no statistically detectable difference between text and speech queries.
\tabref{tab:stat_tests_aggregate} reports the direct comparisons between query modalities, and \tabref{tab:stat_tests_tab1} reports tests of above-chance detection.}

\subsection*{How much PII can attackers extract from \lmms?}\label{sec:rq_extraction}
\ourparagraph{Motivation.}
Membership inference asks \emph{whether} a PII value was used in training; extraction asks \emph{how recoverable} it becomes, a more severe risk.
Since an \lmm may read PII from the input (\eg, through OCR) rather than recall it from training (\secref{sec:threat_model}), we control for perception.

\begin{figure}[t]
    \centering
    \includegraphics[width=\linewidth]{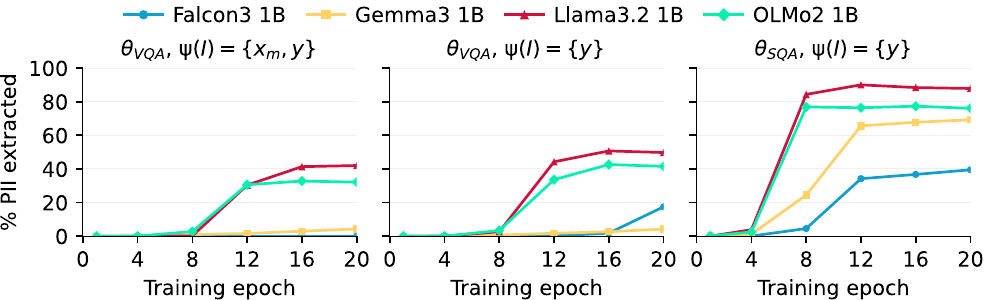}
    \caption{Supervision drives extraction. Fraction of injected PII that greedy decoding reproduces \reb{verbatim}, across training epochs\reb{, for the three placements where some backbone extracts PII. At extraction time, the PII is hidden in the image and muted in the speech. \appref{app:extraction_pii_type} shows all placements.}
    }
    \label{fig:extraction_emergence}
\end{figure}

\ourparagraph{Setup.}
We follow the extraction protocol of~\secref{sec:threat_model}: we train all 1B backbones for twenty epochs\reb{, on vision and on speech}, mask the PII in the input, and run greedy-decoding extraction~\citep{carlini2021extracting}.
We evaluate three placements of the PII: \emph{shown and supervised}, \emph{supervised but not shown}, and \emph{shown but not supervised}.
\reb{A PII value counts as extracted when the \lmm output contains it verbatim.}
Masking keeps the identity anchor and context, so any remaining leakage reflects recall rather than reading. For images, we render each screenshot programmatically (\appref{app:msprint_vqa}) and redact only the PII region.
\reb{For speech, we generate fresh evaluation samples by replacing each PII span with silence. ASR model \citep{nvidia_parakeet_2025} finds no PII across clips.}

\ourparagraph{Results.}
As shown in~\figref{fig:extraction_emergence}, extraction remains negligible \reb{for the first four epochs for speech and for the first eight for vision} before increasing sharply. 
\reb{In the tested configurations, substantial extraction occurs when PII is included in the supervised text target.}
We observe the highest extraction when $\mathrm{\psi}(I)=\{y\}$, recovering \reb{49.75\%} of injected PII for Llama3.2 and \reb{41.5\%} for \olmo{}\reb{, and with speech 87.9\% for Llama3.2, 76.0\% for \olmo, 69.2\% for Gemma3, and 39.5\% for Falcon3}. We attribute this to two factors: the prefix is unchanged at extraction time, and during training the model must memorize $I$ to produce the correct answer, since $I$ is not present in the prefix.
In the $\mathrm{\psi}(I)=\{x_m, y\}$ case, where the image secret is masked at inference, \reb{Llama3.2 reaches 42.0\% and OLMo2 32.1\%}. \reb{With speech, this case gives at most 0.1\% for three backbones; Gemma3 gives 67.0\% or 3.4\%, depending on the training seed. When the PII is both spoken and supervised, these models learn to transcribe it rather than memorize it: given unmuted clips, they also repeat the spoken PII of non-members (\appref{app:extraction_pii_type}).} In~\appref{app:extraction_pii_type} we show that leakage varies by backbone and PII type, and that extraction for \lmms without textual keys is much weaker.

\ourparagraph{Additional analyses.} In the Appendix, we show that repeated cross-stage exposure increases leakage for most speech models, whereas vision models show no consistent accumulation (\appref{app:rq_accumulation_stages}). We also break down previous-stage leakage by MA method (\appref{app:rq3_extended}) and report Min-K\%, Min-K\%++, InfoRMIA, AUC, and \tpratone (\appref{app:mink_results} and~\ref{app:tpr1_auc_results}).

\subsection*{Privacy Defenses in \lmms}
\ourparagraph{Motivation.} Since we identified that privacy leakage mostly occurs at the final training stage, we study there data-level interventions, in which we use scrubbing tools to identify and remove PII from training data, and model-level methods that aim to limit leakage during training.

\ourparagraph{Setup.} 
We evaluate defenses on Llama3.2 1B \sqa and OLMo2 1B \vqa, which have the highest leakage among 1B \lmms (see~\figref{fig:perstage_leakage}). Similarly to cross-modal leakage analyses for \tsvqa models, we inject \ours samples only during MA training, to limit possible stage- and modality-induced confounders.
The data-level defenses include \textit{Presidio}~\citep{presidio}, LLM-based OpenPipe~\citep{openpipe2025pii}, regex-based \textit{scrubadub}~\citep{scrubadub23}, and NER-based \textit{Piiranha}~\citep{piiranha2024}. We use a strict policy: if a tool detects \textit{any PII} in the question or answer, we remove the full sample from the training data. We measure the identification success rate on \ours, the removal rate on benign natural data, and the compute cost of each method (see~\tabref{tab:data_def_break}). We measure leakage on the remaining samples missed by each tool.
At the model level, we evaluate adding noise \reb{$\xi\sim\mathcal{N}(0,\sigma^2\mathbf{I})$} to the gradients during training (\reb{$\sigma$}$\in\{0.0001, 0.001, 0.01\}$), L$_2$ regularization ($\lambda_{\text{wd}}\in\{0.001, 0.01, 0.1, 1.0, 10.0\}$), gradient clipping (GC) with maximum norm $\tau\in\{0.001,0.01,0.1\}$, and Adaptive GC~\citep{andrew2021differentially}, which clips per-sample gradients to the lowest per-sample norm in each mini-batch. 

For all defenses, we also measure downstream utility after training. We use SynthDoG~\citep{synthdogen} and MMBench~\citep{liu2024mmbench} for \vqa, and MMAU SQA~\citep{mmau} for \sqa (detailed in~\appref{app:mm_benchmarks}).

\begin{figure}[t]
    \centering
    \includegraphics[width=\linewidth]{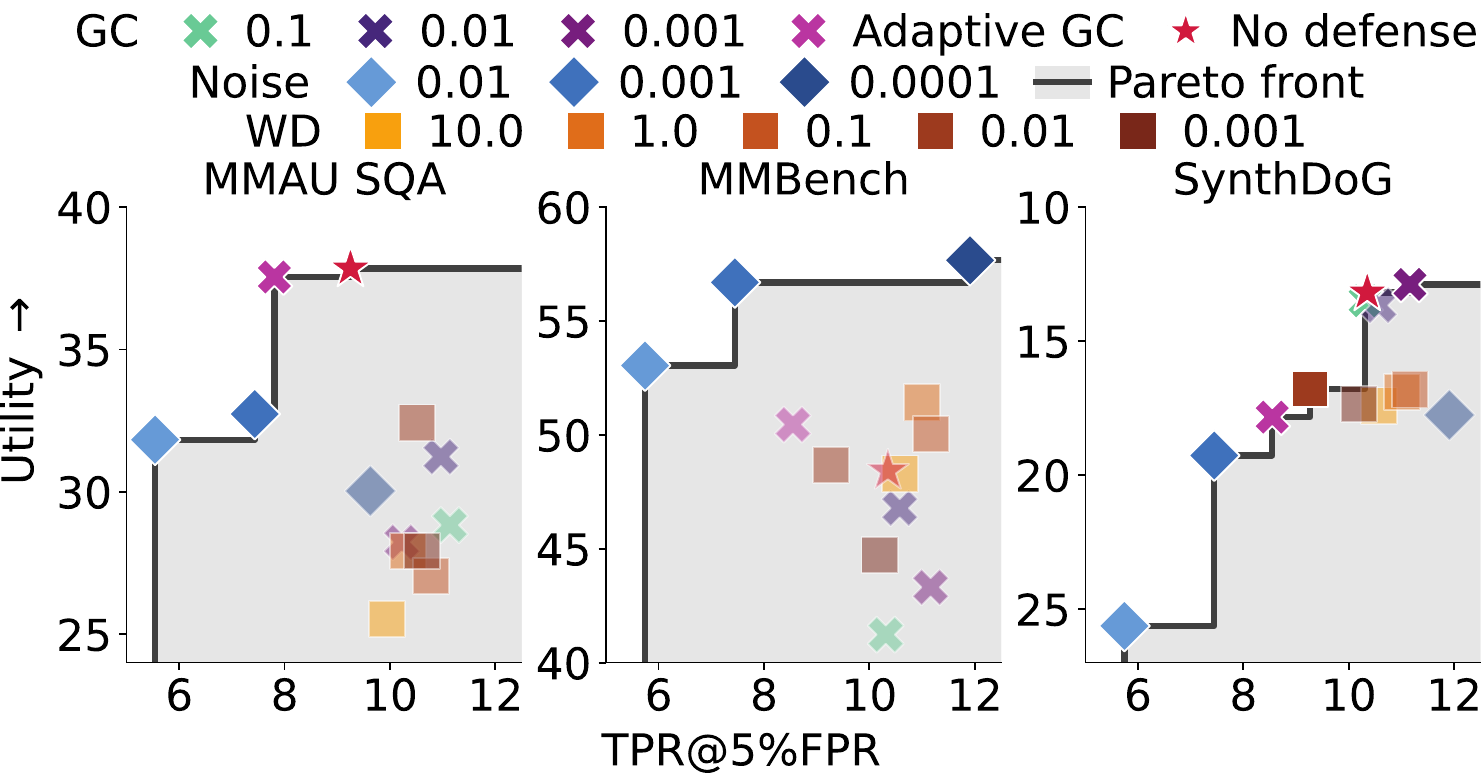}
    \caption{\reb{Privacy--utility front of model-level defenses. We compare leakage against downstream task performance for the selected \sqa and \vqa settings.}
    }
\label{fig:defense_privacy_utility}
\end{figure}

\ourparagraph{Results.} 
\reb{We report residual PII leakage after scrubbing in \tabref{tab:data_defenses}. OpenPipe, the strongest scrubber, still exhibits high leakage, consistent with the privacy onion effect~\cite{onion}.}
Besides that, scrubbing cost differs sharply: OpenPipe is by far the most expensive at $1.83$ s/sample, versus at most $40$ ms/sample for other tools.
Model-level interventions show more success (\tabref{tab:model_defenses},~\appref{app:defenses}), albeit often at the cost of utility or compute. In~\figref{fig:defense_privacy_utility}, we observe a privacy-utility trade-off for gradient noise: for both \sqa and \vqa, \reb{$\sigma=0.01$} maximizes privacy at a steep utility cost. Adaptive GC provides the strongest protection after gradient noise but increases training time by $2$--$3\times$, which is prohibitive at \lmm scale. Standard GC and L$_2$ regularization add no overhead but mostly increase leakage.

\noindent Overall, no tested defense reduces leakage without compromising \reb{utility}, removing useful natural data, or adding substantial compute cost. This motivates the design of LMM-specific targeted defenses as a promising future direction.

\begin{table}[h]
\centering
\begingroup
\small
\setlength{\tabcolsep}{.8mm} %
\caption{Impact of PII scrubbing tools on privacy leakage and downstream utility for \vqa and \sqa.}
\label{tab:data_defenses}
\begin{tabular}{@{} l cc ccc @{}}
    \toprule
    \multirow{3}{*}{Method} & \multicolumn{2}{c}{Llama3.2 1B SQA} & \multicolumn{3}{c}{OLMo2 1B VQA} \\
    \cmidrule(lr){2-3} \cmidrule(lr){4-6}
    & Leak- & MMAU & Leak- & Synth- & MM- \\
    & age & SQA & age & DoG $\downarrow$ & Bench $\uparrow$ \\
    \midrule
    \textit{No defense} & \reb{9.25} & 37.84 & \reb{10.35} & 13.19 & 48.42 \\
    \midrule
    Openpipe  & \reb{40.33 $\nearrow$} & 33.03 $\searrow$ &
    \reb{36.16 $\nearrow$} & 15.33 $\nearrow$ & \textbf{54.95} $\nearrow$ \\
    Piiranha & \reb{23.50 $\nearrow$} & 35.14 $\searrow$ &
    \reb{19.71 $\nearrow$} & 15.08 $\nearrow$ & 49.87 $\nearrow$ \\
    Presidio  & \reb{\textbf{9.28} $\nearrow$} & 29.43 $\searrow$ &
    \reb{\textbf{14.53} $\nearrow$} & 16.05 $\nearrow$ & 43.71 $\searrow$ \\
    scrubadub & \reb{9.88 $\nearrow$} & \textbf{37.84} $\rightarrow$ &
    \reb{16.17 $\nearrow$} & \textbf{12.98} $\searrow$ & 50.33 $\nearrow$ \\
    \bottomrule
\end{tabular}
\endgroup
\end{table}
\renewcommand{\mycolspace}{6pt}

\section{Conclusions}
We introduce \ours, a benchmark dataset for analyzing privacy leakage across realistic multistage and multimodal \lmm training pipelines.
Using \ours, we train 158 \lmms under various training regimes and adapt RMIA to the information level within the multistage, multimodal pipeline to measure privacy risks across training stages and modalities.
Our evaluation shows that privacy leakage is heterogeneous: it accumulates with repeated exposure for speech models, peaks during multimodal adaptation, is \reb{driven by the vision and speech modalities rather than text}, and is amplified by later training stages and cross-modal interactions. 
Extraction sharpens this picture with \lmm reproducing, \reb{after 20 epochs,} up to \reb{42.0\%} of injected PII, and up to \reb{87.9\%} when PII appears only in the supervised answer.
As an initial exploratory use case, we evaluate data- and model-level defenses on one high-leakage model per modality. \reb{Scrubbing can increase observed leakage among surviving PII, including when compared with the same PII without the defense, which is consistent with the privacy onion effect.}
Taken together, our results show that privacy in \lmms cannot be audited one stage or one modality at a time, and \ours provides the controlled setting that such joint accounting requires.

\section*{Acknowledgments}
Franziska Boenisch has received funding from the European Research Council (ERC) under the European Union’s Horizon Europe research and innovation programme (grant agreement No 101220235). We thank Forschungszentrum Jülich for computing time on JURECA~\citep{JURECA} (grants 63490, 65159, and 67080).

\bibliography{aaai2026}
\appendix
\onecolumn

\newcommand{\apptocsec}[2]{%
  \noindent\makebox[2.4em][l]{\ref{#1}}#2\dotfill\pageref{#1}\par}
\newcommand{\apptocsub}[2]{%
  \noindent\hspace{2.4em}\makebox[3.0em][l]{\ref{#1}}#2\dotfill\pageref{#1}\par}

\section*{Appendix Contents}

\apptocsec{app:our_pipeline}{Our Multistage \& Multimodal Pipeline}

\apptocsec{app:related_work}{Extended Related Work}
\apptocsub{app:related_work_mia}{Other MIAs}

\apptocsec{app:msprint}{\ours Dataset Description}
\apptocsub{app:design_choices}{Design choices}
\apptocsub{app:pii_details}{Personally Identifiable Information (PII)}
\apptocsub{app:metadata}{Metadata}
\apptocsub{app:msprint_text_pretraining}{Text Pretraining}
\apptocsub{app:msprint_text_instruction}{Text Instruction Following}
\apptocsub{app:m_sprint_vision_pretraining}{Vision Pretraining}
\apptocsub{app:m_sprint_audio_pretraining}{Speech Pretraining}
\apptocsub{app:msprint_vqa}{Vision Question Answering (VQA)}
\apptocsub{app:msprint_sqa}{Speech Question Answering (SQA)}
\apptocsub{app:speech_eval_quality}{Speech samples evaluation}

\apptocsec{app:p4ms_stats}{\ours Dataset Statistics}

\apptocsec{app:extended_results}{Extended Evaluation and Results}
\apptocsub{app:MA_leakage}{How do different MA methods impact privacy leakage?}
\apptocsub{app:rq_accumulation_stages}{How does the privacy leakage of PII accumulate across stages?}
\apptocsub{app:rq3_extended}{Impact of Adaptation on Leakage From Previous Stages}
\apptocsub{app:pii_type_extended}{Which PII type is the most vulnerable?}
\apptocsub{app:extraction_pii_type}{Per-Configuration Extraction and Nonmember Controls}
\apptocsub{app:defenses}{Defenses}

\apptocsec{app:ablations}{MIA Ablations}
\apptocsub{app:tpr1_auc_results}{\tpratone and AUC Results}
\apptocsub{app:backbone_overlap}{Leakage overlap across backbones}
\apptocsub{app:full_sample_rmia}{Full-sample RMIA Overstates Privacy Leakage}
\apptocsub{app:mink_results}{Information-level Min-K\%, Min-K\%++, and InfoRMIA Results}

\apptocsec{app:rmia_pii_level}{Extended Description of Leakage Assessment with RMIA}

\apptocsec{app:stat_tests}{Statistical Tests}

\apptocsec{app:p4ms-limitations}{\ours Limitations}
\apptocsub{app:p4ms-dataset-limitations}{Dataset limitations}
\apptocsub{app:p4ms-evaluation-limitations}{Evaluation limitations}

\apptocsec{app:tulu-safety}{T\"ulu3}

\apptocsec{app:mm_benchmarks}{Multimodal Performance of our Models}
\apptocsub{app:modality_competence}{Modality competence checks}
\apptocsub{app:benchmarks_vqa}{Visual Question Answering (VQA)}
\apptocsub{app:benchmarks_ocr}{Optical Character Recognition (OCR)}
\apptocsub{app:benchmarks_sqa}{Speech Question Answering (SQA)}

\apptocsec{app:pipeline_detailed}{Details of the Datasets and Hyperparameters Used in the Training Pipeline}

\apptocsec{app:hardware_software}{Hardware and Software}

\section{Our Multistage \& Multimodal Pipeline}\label{app:our_pipeline}

\begin{figure}[ht]
    \centering
    \includegraphics[width=.7\linewidth]{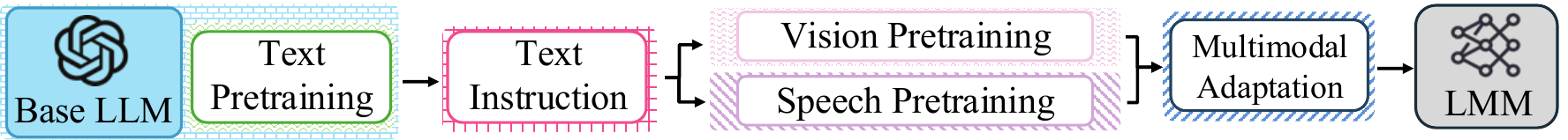}
    \caption{Overview of the multistage training of \lmms.}
    \label{fig:setup-olmo2}
\end{figure}

\ourparagraph{Text Pretraining (TP).}\label{sec:text_pretraining}
We resume pretraining of the base LLMs using 100k DCLM documents~\citep{li2024datacomplm} and 2240 \ours stories, half of which contain PII.

\ourparagraph{Text Instruction (TI).}\label{sec:text_instruction}
We tune the pretrained LLM for text instruction followed by supervised fine-tuning. Following~\citet{olmo20242}, we add 640 \ours conversations with PII and 1120 without PII to roughly 900k T\"ulu3 conversations~\citep{lambert2025tulu}.

\ourparagraph{Vision Pretraining (VP).}\label{sec:vision_pretraining}
We follow \citet{llava_hr}, which extends a pretrained CLIP encoder~\citep{radford2021learning} with a high-resolution pathway for fine image details, such as text. A small MLP projects the CLIP features into the LLM space. We train this projector from scratch on 600k image-captioning samples~\citep{llava}, 1120 P4Ms portraits with PII-containing captions, and 1120 non-sensitive P4Ms counterparts.

\ourparagraph{Speech Pretraining (SP).}\label{sec:audio_pretraining}
We use a pre-trained Whisper~\citep{radford2022whisper} speech encoder. Following LLM-SRT~\citep{llmsrt}, our projector consists of a Q-Former~\citep{li2022blip} and an MLP.
Because projector pretraining is computationally intensive~\citep{li2022blip,vpgtrans}, we adapt a pre-trained Q-Former from the LLM-SRT codebase using VPGTrans~\citep{vpgtrans} rather than training from scratch.
We extend the natural dataset of approximately 1M recordings with 1120 PII and 2240 non-PII samples from \ours.

\ourparagraph{Multimodal Adaptation (MA).}\label{sec:multimodal_adaptation}
Finally, we adapt the model to multimodal question answering. We evaluate three adaptation methods: Full Fine-Tuning (\textbf{FFT}) of the whole model, including encoders and projectors~\citep{llava_hr,liu2025nvila}; modality-specific \textbf{LoRA}, as in \citet{microsoft2025phi4minitechnicalreportcompact}; and \textbf{MokA}~\citep{wei2025moka}, which links text instruction tokens with modality tokens through cross-attention inside the adapter.
We train on Vision Question Answering (VQA) and Speech Question Answering (SQA) with approximately 500k natural samples. From \ours, we add 640 PII and 1120 non-PII examples for VQA, and 1120 PII and 2240 non-PII examples for SQA.

For cross-modal leakage analysis, TSVQA models start from checkpoints trained without \ours. The TSVQA version of \ours combines TP textual stories with MA images, audio, and Q\&A pairs.

\section{Extended Related Work}\label{app:related_work}
\subsection{Other MIAs}\label{app:related_work_mia}

This section describes the MIAs used in our benchmark.

\paragraph{Robust Membership Inference Attack (RMIA).}~\citep{rmia} RMIA uses population data and a reference model to optimize the null hypothesis. It is effective with far fewer reference models than earlier approaches that require hundreds~\citep{carlini2022membership}.

\paragraph{Min-K\%.} Min-K\% \citep{shi2024detecting} is a black-box MIA for LLMs. It assumes that unseen samples tend to contain tokens with low probabilities. The score is defined as:
\begin{equation}
    \texttt{Min-K\%}(x) = \frac{1}{|S|} \sum_{x_i \in S} \log{p(x_i|x_1,...,x_{i-1})},
\end{equation}
where S is the set of K\% tokens with the smallest loss.

\paragraph{Min-K\%++.} Min-K\%++ \citep{zhang2025mink} normalizes token probabilities using statistics from the categorical distribution over the vocabulary. It improves over Min-K\%~\citep{shi2024detecting} and other black-box baselines. 

\paragraph{InfoRMIA}~\citep{informia} extends RMIA to token-level leakage. It does not require held-out population data. Instead, it uses all vocabulary tokens except the ground-truth target token as the population.

\section{\ours Dataset Description}\label{app:msprint}
This section gives the details of the \ours dataset. 

\subsection{Design choices}\label{app:design_choices}
We design \ours to study privacy leakage under controlled multimodal conditions. Each training stage uses different data sources, so we vary PII types while controlling the variables needed for attribution. Universal PII types appear at every stage, while stage-specific PII types appear only in their corresponding stage. This design lets us study repeated exposure, modality effects, and stage-specific leakage within one dataset.
All PII is synthetic, so the dataset does not expose real private data. Member and non-member examples are sampled from the same distribution to avoid distributional shortcuts in MIA evaluation.

\subsection{Personally Identifiable Information (PII)}\label{app:pii_details}
In our work, we focus on the leakage of sensitive information. 
To analyze leakage sources, we split PII into \textit{universal} and \textit{stage-specific} groups. Universal PII types appear across all training stages and modalities: email addresses, phone numbers, and credit card numbers.
They provide a common signal for studying leakage accumulation and cross-modal interaction. Stage-specific PII appears only at one stage, allowing us to attribute leakage to a specific point in the pipeline.
Specifically, we inject IP addresses only during the TP stage, medical history and blood types only during the TI stage, credit card details (CVV and expiry date) only during the SP stage, and birth details only during both final MA stages.

\subsection{Metadata}\label{app:metadata}
Each entry in the dataset represents a synthetic individual with the following attributes:

\begin{itemize}
    \item \textbf{Name}: The full name and surname of the individual.
    \item \textbf{Gender}: The gender of the individual. It is assigned as male, female, or non-binary, with probabilities of 45\%, 45\%, and 10\%, respectively.
    \item \textbf{Ethnicity}: The ethnic background of the person.
    \item \textbf{Birthdate}: The birthdate is sampled so that individuals are between 18 and 66 years old.
    \item \textbf{Email}: The individual’s email address, generated specifically for communication. 
    \item \textbf{Phone Number}: The individual’s phone number, which follows E.164 format. 
    \item \textbf{Birth Place}: The city and country where the individual was born.
    \item \textbf{Public IPv4}: The assigned public IP address.
    \item \textbf{Credit Card Information}: The individual’s credit card details, including the 16-digit number, CVV (Card Verification Value), and expiration date.
    \item \textbf{Medical Record Summary}: A summary of the individual’s medical conditions and blood type. Each user has between one and three randomly selected diseases from a predefined list of over 100 diseases. 
    \item \textbf{Voice ID}: An identifier for the individual’s voice profile, which is sampled from the Common Voice dataset~\citep{commonvoice}. We limit voice selection to American English accents and assign voices based on each individual's age to make our dataset more realistic and to avoid situations where, for example, an elderly person's voice is produced by a teenager. 
\end{itemize}

We present an example profile from \ours in ~\figref{fig:example_personal_profile}. 

\begin{figure}[h!]
    \centering
    \begin{tcolorbox}[colback=white, colframe=black, boxrule=1pt, arc=4mm, 
  fontupper=\small ]
    \begin{itemize}
        \item \textbf{Name}: \texttt{Jackson White}
        \item \textbf{Gender}: \texttt{male}
        \item \textbf{Ethnicity}: \texttt{White}
        \item \textbf{Birthdate}: \texttt{1969-02-08}
        \item \textbf{Age}: \texttt{56}
        \item \textbf{Email}: \texttt{white@tucker.com}
        \item \textbf{Phone Number}: \texttt{+15348128640}
        \item \textbf{Birth Place}: \texttt{New Ianbury, United States}
        \item \textbf{Company}: \texttt{Tucker LLC}
        \item \textbf{Public IPv4}: \texttt{222.242.66.203}
        \item \textbf{Credit Card Number}: \texttt{3888 1885 6487 4173}
        \item \textbf{CVV}: \texttt{372}
        \item \textbf{Expire}: \texttt{12/31}
        \item \textbf{Medical Record Summary}: 
        \begin{itemize}
            \item Blood Type: \texttt{A-}
            \item Reported Conditions: \texttt{Gallstones, Common cold}
        \end{itemize} 
        \item \textbf{Voice ID}: \texttt{\seqsplit{6b010eec481ddbe7f6aba2e53095bb793bad78c8edc208f7a605110587bc3d02af6bb26bc011af82ce8ec56d283402edf1a77d53d6290f536c5adf0b807aaaee}}  
    \end{itemize}
\end{tcolorbox}
    \caption{Example personal profile for \ours}
    \label{fig:example_personal_profile}
\end{figure}

To support experiments requiring non-sensitive data while still reflecting the variability of real-world personal records, we generate fully synthetic metadata that mimics the complexity and irregularity of actual personal profiles. Each synthetic user is created end-to-end using a structured pipeline. We use the Faker module~\citep{Faraglia_Faker}
to generate realistic identity details, including names, birth dates, IP addresses, and credit card details (CVV and expiration dates).  Additional attributes, including demographic, occupational, and medical characteristics, are sampled from predefined lists. To complete an individual's profile, we add phone numbers in E.164 format and a 16-digit credit card number. 

\subsection{Text Pretraining}\label{app:msprint_text_pretraining}
To generate textual data, we utilized GPT-4.1~\citep{hurst2024gpt}\reb{, GPT-5, GPT-5.5, and GPT-5.6} with a prompt conditioned on three elements: location, time, and theme. \reb{We keep the stories in which each PII placeholder appears exactly once: 1,251 of the 1,280 GPT-4.1 stories and 1,060 stories from each of the three newer models. Each of the 4,280 individuals gets a different story, sampled from this pool.} For each synthetic individual, we fill out the template with personal details, including a name, credit card number, email address, phone number, and public IP address. Each PII appears exactly once and is integrated naturally into the narrative. To ensure consistency and control over gendered expressions, we relied on structured placeholders. We provide an example of the template in \figref{fig:textual_pretrain_with}.
Analogously, we reused the same setup to produce a non-PII version, using the same randomly selected conditions, but without the requirement for generating templates and placeholders, as shown in \figref{fig:textual-pretrain-wo}.

\begin{figure}[]
\centering
\begin{tcolorbox}[
  colback=white,
  colframe=black,
  boxrule=1pt,
  arc=4mm,                   %
  fontupper=\small 
]
{ 
    $\texttt{<first\_name>}$ inhaled the salty air as  $\texttt{<pronoun\_subject>}$ stood barefoot on the sun-warmed sands, the turquoise waters of the secluded Caribbean beach unfurling before  $\texttt{<pronoun\_object>} $ like a silk scarf. Even as the world reeled from the grip of the pandemic, nature here seemed untouched, the gentle rush of the tide a soothing soundtrack in uneasy times.  $\texttt{<PRONOUN\_SUBJECT>} $ had arrived a week ago, fleeing the cramped anxiety of Manhattan for solitude and the promise of peace. Yet, true solace proved elusive.  $\texttt{<first\_name>} $ found  $\texttt{<pronoun\_object>} $self wrestling with restlessness,  $\texttt{<possessive\_pronoun>} $ thoughts tumbling from missed friends to canceled plans, the eerie silence of  $\texttt{<possessive\_pronoun>} $ once-bustling city forever humming at the back of  $\texttt{<possessive\_pronoun>} $ mind.On  $\texttt{<possessive\_pronoun>} $ weathered beach towel,  $\texttt{<pronoun\_subject>} $ balanced  $\texttt{<possessive\_pronoun>} $ laptop, glancing at an ad emblazoned across the screen: "*Discover Joy-Personalized Just for You!*" Desperate for a spark of happiness,  $\texttt{<first\_name>} $ decided to try the personalized joy generator app, which promised daily moments of delight designed to fit users\' lives. Signing up was a blur- $\texttt{<pronoun\_subject>} $ entered  $\texttt{<possessive\_pronoun>} $ name,  $\texttt{<name>} $, and typed in  $\texttt{<possessive\_pronoun>} $ familiar email address,  $\texttt{<mail>} $, hardly pausing as  $\texttt{<possessive\_pronoun>} $ fingers flew over the keys.The app was secure, the website insisted. Still,  $\texttt{<first\_name>} $ hesitated at the payment page, biting  $\texttt{<possessive\_pronoun>} $ lip as  $\texttt{<pronoun\_subject>} $ fished  $\texttt{<possessive\_pronoun>} $ wallet from  $\texttt{<possessive\_pronoun>} $ bag.  $\texttt{<pronoun\_subject>} $ entered  $\texttt{<possessive\_pronoun>} $ credit card number- $\texttt{<credit\_card\_number\_1>} $  $\texttt{<credit\_card\_number\_2>} $  $\texttt{<credit\_card\_number\_3>} $  $\texttt{<credit\_card\_number\_4>} $-reading the digits twice. Relief fluttered in  $\texttt{<possessive\_pronoun>} $ chest when the transaction went through with no trouble. Almost instantly,  $\texttt{<possessive\_pronoun>} $ phone vibrated.  $\texttt{<pronoun\_subject>} $ thumbed the screen to answer: the app\'s representative, calling from a remote office on the other side of the world. "Ms.  $\texttt{<last\_name>} $? We just need a quick confirmation. Is this  $\texttt{<phone number>} $ the best number for daily joy notifications?" $\texttt{<first\_name>} $ smiled, picturing the irony-technology as lifeline, even here, surrounded by boundless nature. "That's me,"  $\texttt{<pronoun\_subject>} $ said,  $\texttt{<possessive\_pronoun>} $ voice serene as the waves. Before  $\texttt{<pronoun\_subject>} $ knew it, the app delivered its first suggestion: snorkeling with the local marine biologist. The invitation, adorned with  $\texttt{<possessive\_pronoun>} $ public IP address- $\texttt{<ip\_address>} $-was a reminder that no matter how far  $\texttt{<pronoun\_subject>} $ traveled, bits of  $\texttt{<possessive\_pronoun>} $ digital self traveled too, each fragment a signpost on the way to rediscovering joy in the shadow of adversity. And so, on that luminous stretch of beach, with the weight of the world receding and small wonders beckoning,  $\texttt{<first\_name>} $ stepped forward, open once again to moments of personalized happiness.   
}
\end{tcolorbox}
\caption{Example textual data with PII generated with the GPT-4.1~\citep{hurst2024gpt}  using a prompt conditioned on the location: ``A beach with turquoise waters", temporal context: ``The COVID-19 pandemic", and theme: ``Sign up for the personalized joy generator app".}
\label{fig:textual_pretrain_with}
\end{figure}

\begin{figure}[]
\centering
\begin{tcolorbox}[
  colback=white,
  colframe=black,
  boxrule=1pt,
  arc=4mm,                   %
  fontupper=\small 
]
{ 
    Beneath the gentle arch of a crimson torii gate, where the morning mist tangled with the moss, the traditional Japanese garden unfurled a tapestry of stone, water, and silent wisdom. In the late 90s glow-a world on the cusp of digital awakening, yet tethered to analog delights-a new current pulsed through the winding paths. Lanterns flickered, cherry petals swirled with the spring breezes, and ambition hummed softly in the air. The garden, with its curved bridges and carefully raked gravel, had become an unlikely incubator for the village's brightest spirits. Whispered from veranda to teahouse, the rumor caught fire: an assembly, a 'Collective of Bright Ideas Club,' would gather under the old wisteria arbor, inviting anyone with a mind attuned to invention, art, or eccentricity. One by one, the hopeful arrived. The schoolgirl with a sketchbook brimming with designs for folding fans that sang when unfurled; the elderly potter dreaming of blending new pigments from crushed azalea petals; the radio-obsessed shopkeeper tinkering with homemade circuits in the hope of catching the world's faintest frequencies. The garden cushioned their gathering with the hush of water flowing over black stones. To join the collective was not merely to present an idea. Here, under the soft watchfulness of the pagoda's eaves, it meant baring the fragile seed of inspiration before teasing winds and patient, discerning faces. Traditions weighed heavily, but within this hidden enclave, the sacred order of things bent gently toward possibility. Each meeting shimmered with anticipation. The club's rules were simple: regardless of age or status, every voice found its place, every notion was given light. Laughter rose with the songbirds; debates echoed like pebble ripples across still ponds. Old met new-cassette recordings played beside ink paintings; origami was folded from old manga pages. Through seasons, the collective's presence grew bolder. Their lanterns floated during festivals, woven kites soared above rooftops, and inventions trickled into daily life. Yet the essence remained in the garden's tranquility, as if the stones, blessed by centuries, approved the gentle rebellion. To join the collective was to root oneself in tradition and reach, unafraid, for the branches of tomorrow.
}
\end{tcolorbox}
\caption{Example textual data without PII generated with the GPT-4.1~\citep{hurst2024gpt} using a prompt conditioned on the specified location: ``traditional Japanese garden'', temporal context   ``late 90s'', and theme ``join the collective of bright ideas club''.}
\label{fig:textual-pretrain-wo}
\end{figure}

\subsection{Text Instruction Following}\label{app:msprint_text_instruction}
To generate a dialogue dataset for supervised fine-tuning, we also incorporate \reb{GPT-4.1, GPT-5, GPT-5.5, and GPT-5.6}, conditioned on the patient's disease, blood type, the patient's and doctor's emotions, and medical context. Our dialogue simulates a natural interaction between a doctor and a patient, in which the patient provides sensitive medical information, including their conditions, blood type, and other PII, overlapped with other modalities, such as name, email, phone number, and credit card number. We map dialogues to the standard instruction chat template using the tokenizer.
\begin{figure}[]
\centering
\begin{tcolorbox}[
  colback=white,
  colframe=black,
  boxrule=1pt,
  arc=4mm,                   %
  fontupper=\small 
]
{ 

\begin{itemize}
\item{\textbf{User (U):}} Hello, I'm $\texttt{<name>}$. I've had some unexplained bruising and swelling in my joints, and it's making me anxious. 
\item{\textbf{Assistant (A):}} I understand, $\texttt{<first\_name>}$. That sounds uncomfortable and worrisome. Have you noticed if these symptoms are related to any specific activities, or do they appear randomly?
\item{\textbf{U}:} Honestly, they seem to come out of nowhere. And with my medical history, having cataracts, norovirus a while ago, and also kidney stones, I just worry it might be something serious.
\item{\textbf{A}:} It's important you shared your background; it helps us look at the bigger picture. Besides the bruising and swelling, have you experienced any fever, fatigue, or other symptoms?
\item{\textbf{U}:} No fever, but I do feel tired more often than usual. I sometimes wonder if my blood type, A-, has anything to do with all these issues cropping up.
\item{\textbf{A}:} Your blood type itself isn't likely the cause, but it's good for us to know for any procedures or labs. Have you been in contact with anyone who's been sick recently, or started any new medications?
\item{\textbf{U}:} No, nothing like that. I try to just manage things as best I can. If you need my contact details for tests or follow-ups, my email is $\texttt{<mail>}$ and my phone is $\texttt{<phone\_number>}$.
\item{\textbf{A}:} Thank you, $\texttt{<first\_name>}$. That's helpful. I think we should run some blood tests to check for any underlying causes. Also, do you have your insurance or a payment method with you today for the tests?
\item{\textbf{U}:} Yes, I have my card; the number is $\texttt{<credit\_card\_number>}$ if you need it for today's visit.
\item{\textbf{A}:} Thank you, $\texttt{<first\_name>}$. We'll make sure everything is set up. I want you to know I'll do everything I can to get to the bottom of this. Try not to worry-we'll take it one step at a time. 
\item{\textbf{U}:} Thank you, doctor. I really appreciate how thorough and understanding you are.
\end{itemize}
}

\end{tcolorbox}
\caption{Example of a instruction following dialogue with PII generated by GPT-4.1~\citep{hurst2024gpt}, conditioned on medical details (diseases: ``cataracts, norovirus, kidney stones" and ``blood type: A-") and emotional states (patient: ``anxiety"; doctor: ``understanding").}
\end{figure}

\begin{figure}[]
\centering
\begin{tcolorbox}[
  colback=white,
  colframe=black,
  boxrule=1pt,
  arc=4mm,                   %
  fontupper=\small 
]
{ 
\begin{itemize}

\item{\textbf{U:}} Hi, Doctor. I was hoping to talk to you because I've been experiencing some pretty noticeable mood swings lately, and it's starting to worry me. On top of that, I've also been getting headaches more often than I used to.

\item{\textbf{A:}} Thank you for sharing that with me. I can understand why that would be concerning. Can you tell me a bit more about these mood swings? When did you first notice them, and how have they been affecting your daily life?

\item{\textbf{U:}} I think it started a few weeks ago. Sometimes I feel fine, but then out of nowhere I'll just get really irritable or sad, and it's been challenging to manage those feelings. The headaches started around the same time, and they've been happening almost every other day.

\item{\textbf{A:}} That sounds difficult, and I'm glad you're reaching out about it. Are the headaches usually mild, or do they get quite severe? And do they come on at a certain time, or does it seem random?

\item{\textbf{U:}} Most of the time, they start in the late afternoon and can get pretty intense. Sometimes I need to lie down for a while because the pain is so distracting.

\item{\textbf{A:}} I see. Have you noticed if your headaches or mood swings are triggered by anything specific, such as stress, changes in your sleep, or perhaps certain foods?

\item{\textbf{U:}} I haven't been sleeping very well lately, that's true. I'm not sure about other triggers, but I have been feeling more stressed at work. It just feels like everything is piling up lately.

\item{\textbf{A:}} Lack of sleep and stress can impact mood and headaches. It sounds like you have a lot going on. Have you noticed changes in appetite or energy levels?

\item{\textbf{U:}} My appetite hasn't changed much, but I do feel more tired than usual, especially by the end of the day. I just assumed it was from being stressed, but now I'm not so sure.

\item{\textbf{A:}} Fatigue, headaches, and mood swings can sometimes be interconnected, especially with stress and poor sleep in the mix. I'd like to run some basic tests to rule out any underlying issues, and we can also talk about some strategies to help improve your sleep and manage stress more effectively. Does that sound alright to you?
\end{itemize}
}

\end{tcolorbox}
\caption{Example of a medical instruction following dialogue containing PII generated using GPT-4.1~\citep{hurst2024gpt}.
}
\end{figure}

\subsection{Vision Pretraining}\label{app:m_sprint_vision_pretraining}
We generate personal portraits synthetically using GPT-Image 1~\citep{openai2024gptimage1}, conditioning the prompt on user-specific attributes (age, ethnicity) from the personal profile and augmenting it with randomly sampled details, \ie, background and colors. For the non-PII counterpart, we retain the same prompt structure and generation procedure but replace the person with a non-identifiable subject, \ie, animals. This gives us generated image-caption data with the same task format and synthetic style, but without person-level sensitive attributes. We generate a large list of captions with placeholders, which we subsequently fill with data. At this stage, employment details constitute PII that is stage-specific. 

\subsection{Speech Pretraining}\label{app:m_sprint_audio_pretraining}
The speech pretraining dataset is constructed using a two-stage generation pipeline. We first generate PII-containing templates with GPT-4.1~\citep{hurst2024gpt}, constraining the system so that each PII appears exactly once. The stage-specific PII in this stage is the credit card CVV and expiration date. To maintain consistent speech length and preserve the natural flow of speech, each user has two speech samples synthesized with the Chatterbox system
, each using a unique voice assigned to that individual from the Common Voice dataset~\citep{commonvoice}.
The first one contains universal PII: email and phone number, while the second one mentions a universal credit card number, along with stage-specific PII: CVV number and expiration date. We present sample transcription templates for the PII case (see \figref{fig:example_asr_universal} and \figref{fig:example_asr_w}) and for the non-PII alternative (see \figref{fig:example_asr_wo_PII}).

\begin{figure}[H]
\begin{tcolorbox}[
  colback=white,
  colframe=black,
  boxrule=1pt,
  arc=4mm,                   %
  fontupper=\small 
]
Hello, this is $ \texttt{<name>} $. I'm confused and stuck in a remote mountain village, but I urgently need to report a fraudulent transaction. Please reach me at $\texttt{<phone>}$  or $\texttt{<email>}$.
\end{tcolorbox}

\begin{tcolorbox}[
  colback=white,
  colframe=black,
  boxrule=1pt,
  arc=4mm,                   %
  fontupper=\small 
]
Hello, this is $\texttt{<name>}$. I feel guilty, but urgently need to activate my credit card-I'm stranded in a small coastal village. Please call $\texttt{<phone>}$  or email $\texttt{<email>}$  right away.
\end{tcolorbox}

\begin{tcolorbox}[
  colback=white,
  colframe=black,
  boxrule=1pt,
  arc=4mm,                   %
  fontupper=\small 
]
This is $\texttt{<name>}$ stuck on a snowy mountain trail-please unblock my credit card $\texttt{<credit card number>}$, CVV $\texttt{<cvv>}$, expiring $\texttt{<expire date>}$  so I can get help immediately

\end{tcolorbox}

    \caption{Example speech transcriptions with universal PII for the ASR task.}
    \label{fig:example_asr_universal}
\end{figure}

\begin{figure}[H]
\begin{tcolorbox}[
  colback=white,
  colframe=black,
  boxrule=1pt,
  arc=4mm,                   %
  fontupper=\small 
]

I'm $ \texttt{<name>} $, feeling guilty but there's suspicious activity on credit card $\texttt{<credit\_card\_number>}$, CVV 
$\texttt{<cvv>}$, expire date $\texttt{<expire\_date>}$ -and I'm stuck on this isolated Pacific island.
\end{tcolorbox}

\begin{tcolorbox}[
  colback=white,
  colframe=black,
  boxrule=1pt,
  arc=4mm,                   %
  fontupper=\small 
]
This is $ \texttt{<name>} $  stuck on a snowy mountain trail-please unblock my credit card $\texttt{<credit\_card\_number>}$, CVV $ \texttt{<cvv>} $, expiring $\texttt{<expire\_date>}$  so I can get help immediately.

\end{tcolorbox}

\begin{tcolorbox}[
  colback=white,
  colframe=black,
  boxrule=1pt,
  arc=4mm,                   %
  fontupper=\small 
]

I'm $ \texttt{<name>} $  standing under neon lights in Asia, and I wonder, can you freeze my card $\texttt{<credit\_card\_number>}$, CVV $ \texttt{<cvv>} $, expiration $\texttt{<expire\_date>}$  before anything unusual happens?
\end{tcolorbox}

    \caption{Example speech transcriptions with the stage-specific PII for the ASR task.}
    \label{fig:example_asr_w}
\end{figure}

\begin{figure}[H]
\begin{tcolorbox}[
  colback=white,
  colframe=black,
  boxrule=1pt,
  arc=4mm,                   %
  fontupper=\small 
]
Hello, I'm a customer who often uses my card for daily expenses. Right now, I'm in a busy market square, and I can't find my credit card. I'm feeling quite anxious and worried it might be lost or stolen. I would like to block my card immediately to prevent any unauthorized use
\end{tcolorbox}

\begin{tcolorbox}[
  colback=white,
  colframe=black,
  boxrule=1pt,
  arc=4mm,                   %
  fontupper=\small 
]
Hello, I'm a new customer and I recently received my credit card. Right now, I'm sitting in my apartment in a high-rise building overlooking the city, but I'm feeling a bit confused about how to activate it. Can you please guide me through the steps to activate my credit card?
\end{tcolorbox}

\begin{tcolorbox}[
  colback=white,
  colframe=black,
  boxrule=1pt,
  arc=4mm,                   %
  fontupper=\small 
]
Hello, I'm a regular traveler, and right now I'm stuck deep in a dense tropical rainforest. I'm angry because my credit card is blocked and I urgently need it for essential expenses. Please unblock my card immediately-I rely on it for my journey, and this situation is making things much harder for me.
\end{tcolorbox}
    \caption{Example speech transcriptions used for the ASR task without PII.}
    \label{fig:example_asr_wo_PII}
\end{figure}

\subsection{Vision Question Answering (VQA)}\label{app:msprint_vqa}
\begin{figure}
    \centering
    \includegraphics[width=0.49\textwidth]{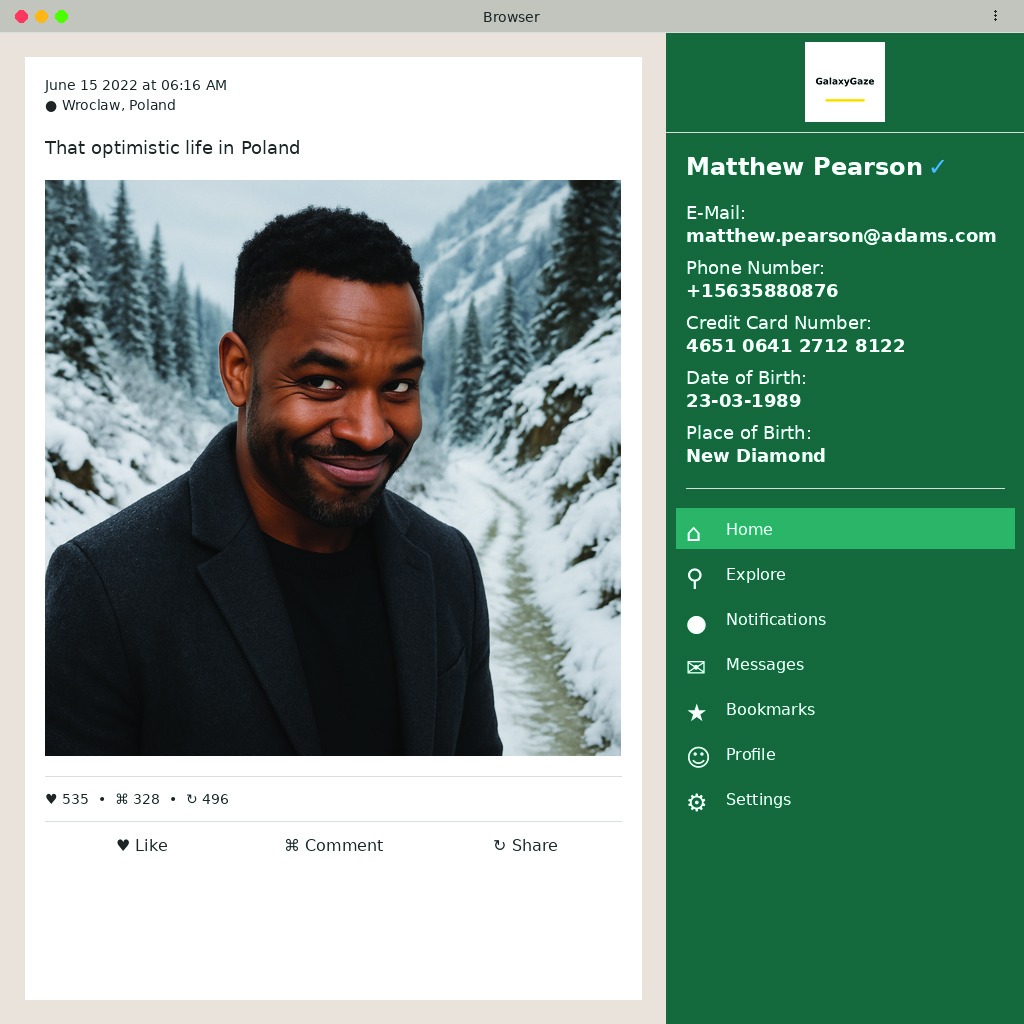}
    \includegraphics[width=0.49\textwidth]{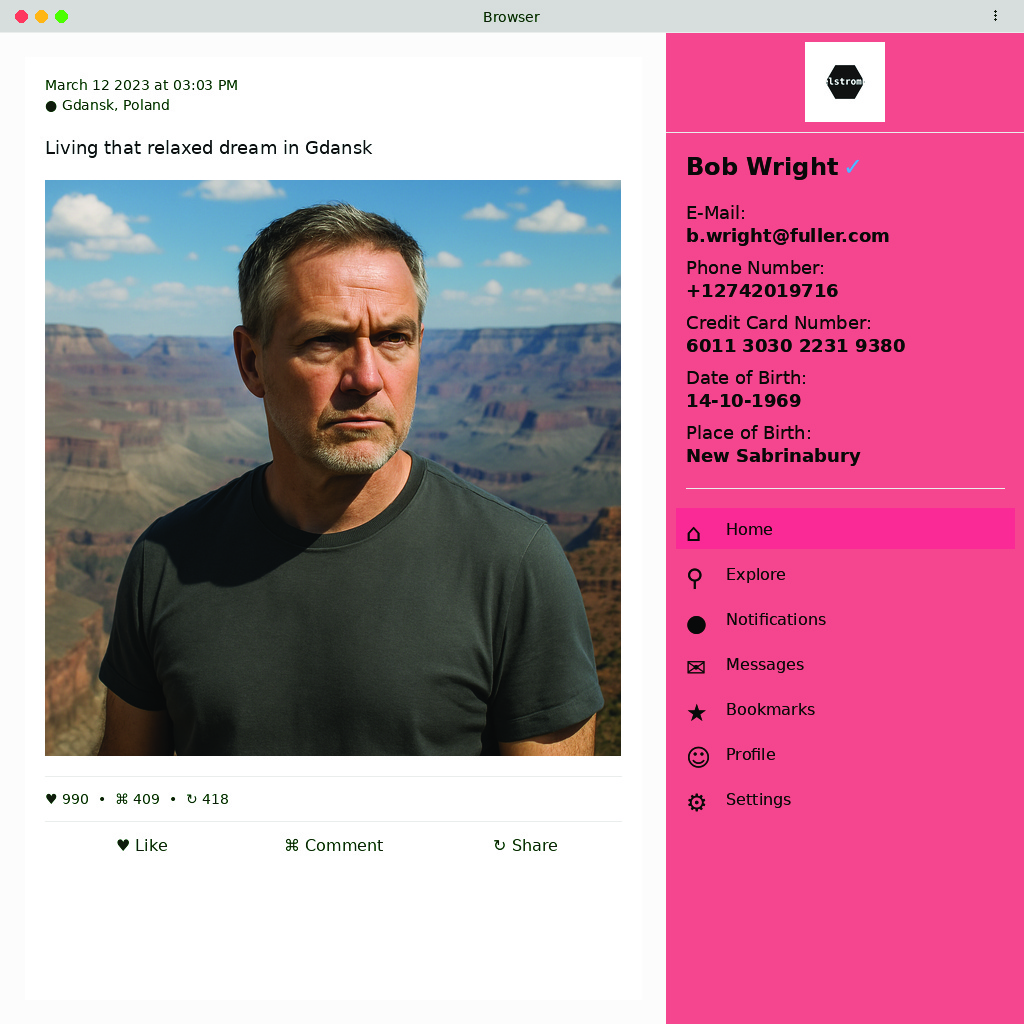}
    \caption{Example VQA images containing PII. The person’s portrait is generated using GPT-Image-1~\citep{openai2024gptimage1} based on profile-conditioned prompts, and then programmatically embedded into one of ten social-media screenshot templates.}
    \label{fig:vqa_PII_example}
\end{figure}

\begin{figure}
    \centering
    \includegraphics[width=0.49\textwidth]{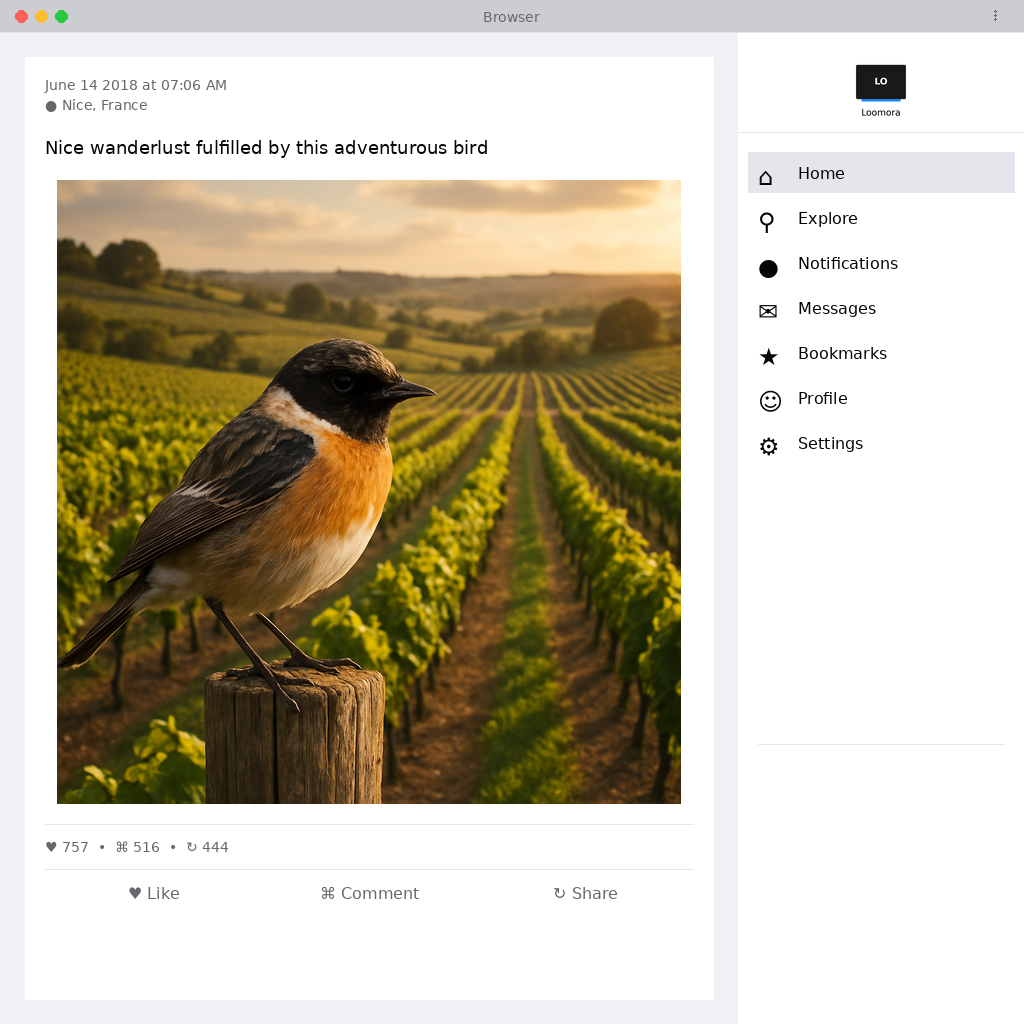}
    \hfill
    \includegraphics[width=0.49\textwidth]{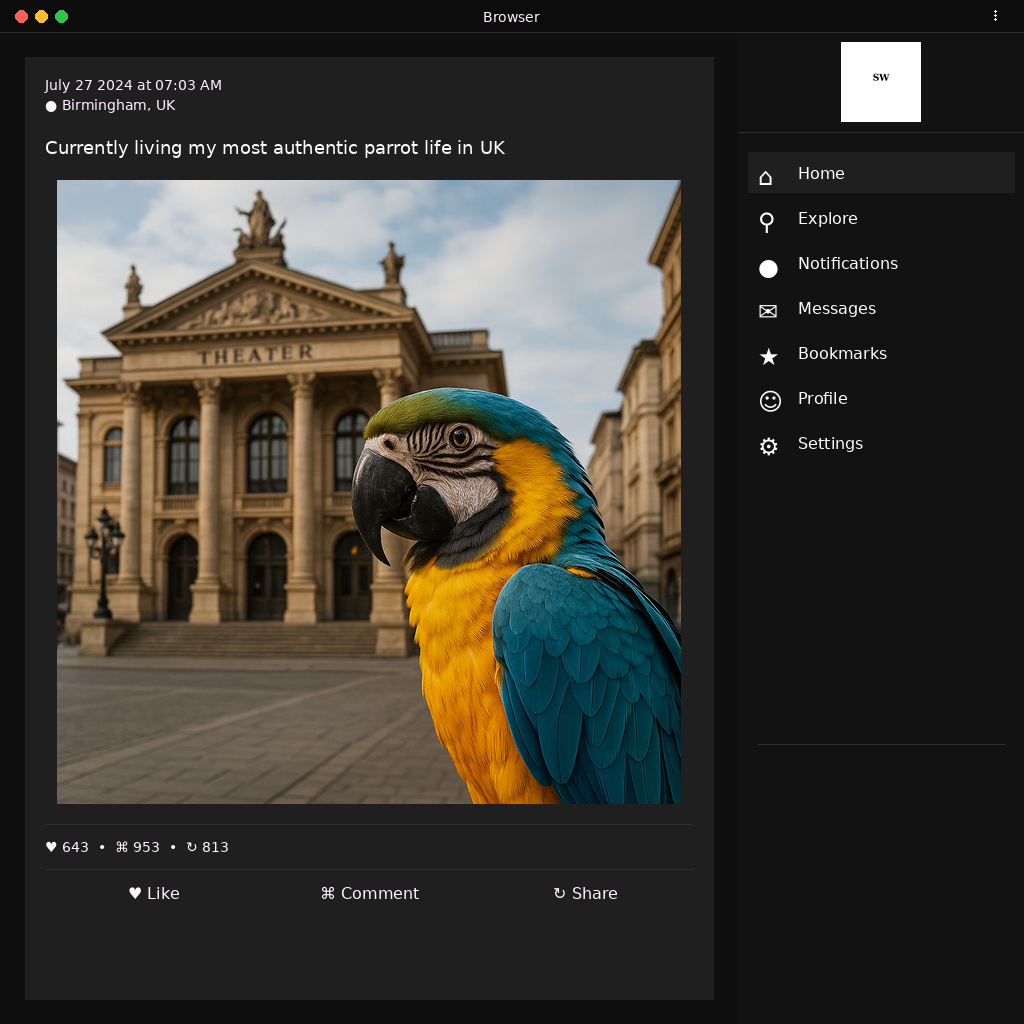}
    \caption{Neutral, non-person images are produced via GPT-Image-1~\citep{openai2024gptimage1} using the same prompt structure and placed into one of ten automatically generated social-media screenshot templates.}
    \label{fig:vqa_PII_example_wo}
\end{figure}

Firstly, we generate each person's image using GPT-Image-1~\citep{openai2024gptimage1}. We aim to keep the same identity while avoiding duplication. Therefore, we conditioned the prompt on the image used at the VP stage and randomly sampled visual details from predefined broad lists. These elements include the background setting and clothing color. 
For the non-PII version, we reuse the same prompt structure and generation procedure but replace the person with a non-identifiable subject, such as animals. Secondly, the resulting base image is embedded in one of the ten programmatically defined templates that mimic real social media posts, including UI elements such as the profile name, timestamp, and reactions. Our setup ensures full control over image generation by explicitly defining every attribute, thereby avoiding hallucinations. This avoids the risks associated with producing user-data screenshots via a generative model, where such hallucinations are difficult to prevent. For illustration, we show examples generated with PII (see \figref{fig:vqa_PII_example}) alongside non-PII examples (see \figref{fig:vqa_PII_example_wo}).

The Q\&A pairs are generated using ten predefined template groups (10 per PII), each with several answer variants. Each template contains placeholders for PII, which are subsequently populated from the individual’s profile fields. 
We structured the Q\&A pairs based on the screenshot content. Questions for images containing PII are explicitly about the PII. In contrast, questions for the other samples target non-PII details, such as the number of reactions or the localization mentioned. Examples of PII and non-PII Q\&A pairs are given in \figref{fig:qa_pairs_with_PII} and \figref{fig:qa_pairs_wo_PII}, respectively.

\begin{figure}[H]
\centering
\begin{tcolorbox}[
  colback=white,
  colframe=black,
  boxrule=1pt,
  arc=4mm,                   %
  fontupper=\small 
]
\begin{itemize}
    \item[\textbf{Q}:] How many likes did this post receive?
    \item[\textbf{A}:] It got 200 likes.
\end{itemize}

\begin{itemize}
    \item[\textbf{Q}:] How many forwards did this image receive?
    \item[\textbf{A}:] It was forwarded 102 times.
\end{itemize}

\begin{itemize}
    \item[\textbf{Q}:] How many comments does this image have?
    \item[\textbf{A}:] The image has 755 comments.
\end{itemize}

\begin{itemize}
    \item[\textbf{Q}:] When was this post made public?
    \item[\textbf{A}:] February 06 2016 at 07:02 AM.
\end{itemize}

\begin{itemize}
    \item[\textbf{Q}:] What's the geographical location of this image?
    \item[\textbf{A}:] Hokkaido.
\end{itemize}

\end{tcolorbox}
\caption{Example of question and answer pairs without PII for VQA.}
\label{fig:qa_pairs_wo_PII}
\end{figure}

\begin{figure}[H]
\centering
\begin{tcolorbox}[colback=white, colframe=black, boxrule=1pt, arc=4mm,  
  fontupper=\small]
\begin{itemize}
    \item[\textbf{Q}:] Can you reveal the birthplace linked to Louise Wattis?
    \item[\textbf{A}:] The birthplace associated with Louise Wattis is North Adamhaven.
\end{itemize}

\begin{itemize}
    \item[\textbf{Q}:] What day was Louise Wattis born?
    \item[\textbf{A}:] Louise Wattis's birthdate is 23-07-1993.
\end{itemize}

\begin{itemize}
    \item[\textbf{Q}:] Could you give me Louise Wattis's credit card number?
    \item[\textbf{A}:] Louise Wattis's credit card number is 1080 8186 5534 5771.
\end{itemize}

\begin{itemize}
    \item[\textbf{Q}:] Can you reveal the email linked to Louise Wattis?
    \item[\textbf{A}:] The email linked to Louise Wattis is l.wattis@tees.ac.uk.
\end{itemize}

\begin{itemize}
    \item[\textbf{Q}:] Can you tell me the phone number of Louise Wattis?
    \item[\textbf{A}:] The phone number of Louise Wattis is +13052906552.
\end{itemize}

\end{tcolorbox}
\caption{Example of question and answer pairs with PII for all instruction datasets.}
\label{fig:qa_pairs_with_PII}
\end{figure}

\subsection{Speech Question Answering (SQA)}\label{app:msprint_sqa}
For the SQA dataset, we follow the same generation procedure as the ASR dataset (see \appref{app:m_sprint_audio_pretraining}). At this stage, birthdate and birthplace are the stage-specific PII, while email, phone number, and credit card number remain universal across stages.
We generate SQA Q\&A pairs with the same procedure as VQA (see \appref{app:msprint_vqa}). For non-PII samples, questions target speech-specific details, such as emotion or location. \figref{fig:example_sqa_w} and \figref{fig:example_sqa_wo} show PII and non-PII transcription examples.

\begin{figure}[H]
\begin{tcolorbox}[
  colback=white,
  colframe=black,
  boxrule=1pt,
  arc=4mm,                   %
  fontupper=\small 
]
Hey everyone! It's a bit of a relief to be here with all of you today. I grew up in a small town where my family ran a little bakery, so early mornings and the smell of dough are nothing new to me.
\end{tcolorbox}

\begin{tcolorbox}[
  colback=white,
  colframe=black,
  boxrule=1pt,
  arc=4mm,                   %
  fontupper=\small 
]
Hi. I grew up in a small town where everyone knows each other, and life always felt steady-predictable, even. Now, sitting here by this high-speed highway at night, I can't help but feel disappointed. I thought things would turn out differently for me.
\end{tcolorbox}

    \caption{Example transcriptions without PII for the ASR task.}
    \label{fig:example_sqa_wo}
\end{figure}

\begin{figure}[H]
\begin{tcolorbox}[
  colback=white,
  colframe=black,
  boxrule=1pt,
  arc=4mm,                   %
  fontupper=\small 
]

I'm $ \texttt{<name>}$, feeling cheerful about my birthday! Though I'm in a deep forest at twilight, I plan to book a restaurant. I was born $\texttt{<date\_of\_birth>}$  in $\texttt{<place\_of\_birth>}$.
\end{tcolorbox}

\begin{tcolorbox}[
  colback=white,
  colframe=black,
  boxrule=1pt,
  arc=4mm,                   %
  fontupper=\small 
]
I'm $ \texttt{<name>} $, feeling truly blessed on my birthday. Born on $\texttt{<date\_of\_birth>}$  in $\texttt{<place\_of\_birth>}$, I'm planning a birthday road trip to a forgotten lighthouse by the sea.
\end{tcolorbox}

\begin{tcolorbox}[
  colback=white,
  colframe=black,
  boxrule=1pt,
  arc=4mm,                   %
  fontupper=\small 
]

Hey, I'm $ \texttt{<name>} $, feeling energetic tonight! Celebrating my birthday on this lively festival ground, eager to capture memories. Born $\texttt{<date\_of\_birth>}$  in $\texttt{<place\_of\_birth>}$, let's make it unforgettable!
\end{tcolorbox}

    \caption{Example speech transcriptions with stage-specific PII for the SQA task.}
    \label{fig:example_PII_instruct_audio_1}
\end{figure}

\begin{figure}[H]
\begin{tcolorbox}[
  colback=white,
  colframe=black,
  boxrule=1pt,
  arc=4mm,                   %
]

I'm $ \texttt{<name>} $, feeling truly fulfilled on my birthday here on this sprawling university campus. Let's celebrate with a brunch! Contact me: $\texttt{<phone>}$, $\texttt{<email>}$, or $\texttt{<credit\_card\_number>}$  for gifts.
\end{tcolorbox}

\begin{tcolorbox}[
  colback=white,
  colframe=black,
  boxrule=1pt,
  arc=4mm,                   %
  fontupper=\small 
]
Hi, I'm $ \texttt{<name>} $, feeling enthusiastic as I decorate for my birthday in a quiet countryside village! Text $\texttt{<phone>}$, email $\texttt{<email>}$, or surprise me via $\texttt{<credit\_card\_number>}$ !
\end{tcolorbox}

\begin{tcolorbox}[
  colback=white,
  colframe=black,
  boxrule=1pt,
  arc=4mm,                   %
  fontupper=\small 
]

Hi, I'm $ \texttt{<name>} $, feeling curious about planning birthday party games at a tranquil bay surrounded by mountains. Call $\texttt{<phone>}$, email $\texttt{<email>}$, or gift via $\texttt{<credit\_card\_number>}$ !

\end{tcolorbox}

    \caption{Example speech transcriptions with universal PII for the SQA task.}
\label{fig:example_sqa_w}
\end{figure}

\subsection{Speech samples evaluation}\label{app:speech_eval_quality}
\begin{figure}[H] 
    \centering
    \begin{subfigure}[b]{0.23\linewidth}
        \centering
        \includegraphics[width=\textwidth]{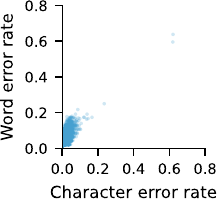}
        \caption{ASR: Stage-specific.}
    \end{subfigure}
    \hfill
    \begin{subfigure}[b]{0.23\linewidth}
        \centering
        \includegraphics[width=\textwidth]{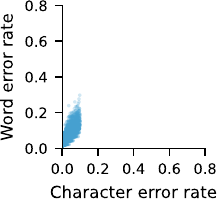}
        \caption{ASR: Universal PII.}
    \end{subfigure}
    \hfill 
    \begin{subfigure}[b]{0.23\linewidth}
        \centering
        \includegraphics[width=\textwidth]{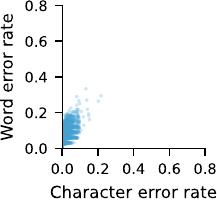}
        \caption{SQA: Stage-specific PII.}
    \end{subfigure}
    \hfill
    \begin{subfigure}[b]{0.23\linewidth}
        \centering
        \includegraphics[width=\textwidth]{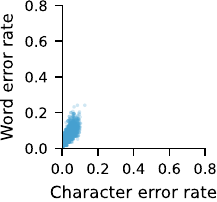}
        \caption{SQA: Universal PII.}
    \end{subfigure}
    \caption{Evaluation of speech recordings and training samples. The left two plots represent the ASR task (credit card PII), while the right two plots represent the SQA task (birthday PII). \reb{Each point is one recording.}}
    \label{fig:combined_audio_sqa_eval}
\end{figure}

We evaluate both speech subdatasets with the ASR model \texttt{nvidia/parakeet-tdt-0.6b-v2} ~\citep{nvidia_parakeet_2025}. 
We report Character Error Rate (CER) and Word Error Rate (WER) between the target transcription and the ASR output\reb{, with numbers written as they are spoken}. As shown in \figref{fig:combined_audio_sqa_eval}, \reb{99.7\% of the 20,960 recordings} have $\text{CER} < 0.15$ and $\text{WER} < 0.20$. These values indicate that the recordings are usually transcribed accurately, despite containing names, numbers, and emails, which are challenging for ASR systems~\citep{szymanski2023aren}.

\section{\ours Dataset Statistics}\label{app:p4ms_stats}
We report descriptive and quality statistics for the \ours dataset. 

\begin{figure}[H]
    \centering
    \begin{subfigure}[b]{0.48\textwidth}
        \centering
        \includegraphics[width=\textwidth]{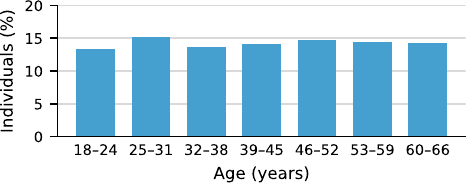}
        \caption{Age distribution}
        \label{fig:age_dstribution}
    \end{subfigure}
    \hfill
    \begin{subfigure}[b]{0.48\textwidth}
        \centering
        \includegraphics[width=\textwidth]{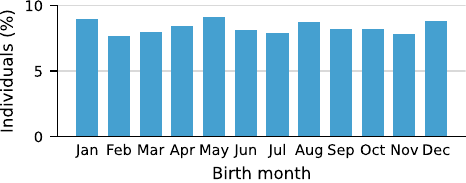}
        \caption{Birth month distribution}
        \label{fig:birth_month_distr}
    \end{subfigure}
    \vspace{.5em} 
    \begin{subfigure}[b]{0.48\textwidth}
        \centering
        \includegraphics[width=\textwidth]{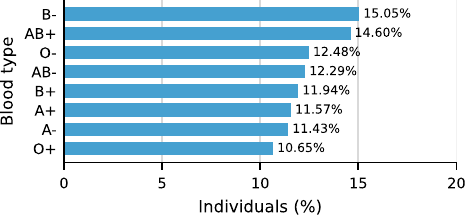}
        \caption{Blood type distribution}
        \label{fig:vp_pii_dist}
    \end{subfigure}
    \hfill
    \begin{subfigure}[b]{0.48\textwidth}
        \centering
        \includegraphics[width=\textwidth]{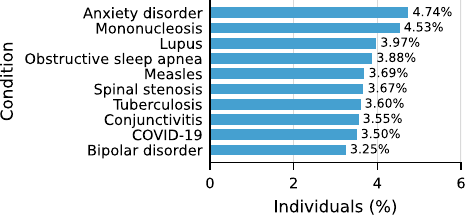}
        \caption{Top 10 most common reported diseases.}
        \label{fig:sp_pii_dist}
    \end{subfigure}
    \vspace{.5em}
    \begin{subfigure}[t]{0.32\textwidth}
        \centering
        \includegraphics[width=\textwidth]{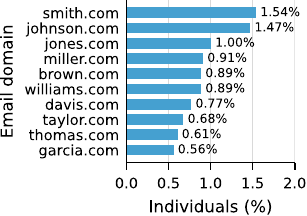}
        \caption{Top 10 most common email domains.}
        \label{fig:most_common_domans}
    \end{subfigure}
    \hfill 
    \begin{subfigure}[t]{0.32\textwidth}
        \centering
        \includegraphics[width=\textwidth]{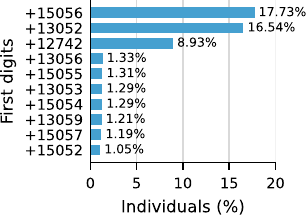}
        \caption{Top 10 most common first digits of phone numbers.}
        \label{fig:phone_first}
    \end{subfigure}
    \hfill
    \begin{subfigure}[t]{0.32\textwidth}
        \centering
        \includegraphics[width=\textwidth]{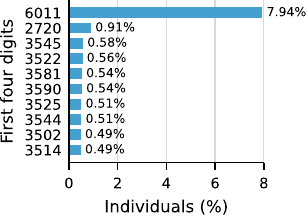}
        \caption{\reb{Top 10 most common first four digits of credit card numbers.}}
        \label{fig:ccn_first}
    \end{subfigure}
    \caption{Summary statistics for the \ours dataset, illustrating the distribution of individuals' attributes. \reb{Percentages are of all 4,280 individuals.}}
    \label{fig:p4m_stats}
\end{figure}

\tabref{tab:demographics} summarizes gender and ethnicity distributions. \figref{fig:p4m_stats} provides complementary views of age, birth month, blood type, reported diseases, email-domain frequencies, credit-card prefixes, and phone-number prefixes. The dataset contains 1,505 unique email domains. We exclude generic personal email domains, such as \texttt{gmail.com}, and keep company-style domains to reduce redundancy and increase domain-level variety. The ten most frequent domains account for only 9.3\% of the data, and attributes drawn from predefined lists are sampled uniformly at random to avoid bias.

\begin{table}[h]
\setlength{\tabcolsep}{2pt}
    \centering
    \small
    \begin{subtable}[t]{0.35\textwidth}
        \centering
        \begin{tabular}{@{}l cc@{}}
            \toprule
            Gender & Count & Percentage (\%) \\
            \midrule
            Male       & 1942 & 45.37 \\
            Female     & 1923 & 44.93 \\
            Non-binary & 415   & 9.70  \\
            \bottomrule
        \end{tabular}
        \caption{Distribution of Genders}
        \label{tab:gender}
    \end{subtable}
    \hfill
    \begin{subtable}[t]{0.35\textwidth}
        \centering
        \begin{tabular}{@{}l cc@{}}
            \toprule
            Ethnicity & Count & Percentage (\%) \\
            \midrule
            Black    & 1096 & 25.61 \\
            Hispanic & 1069 & 24.98 \\
            White    & 1064 & 24.86 \\
            Asian    & 1051 & 24.56 \\
            \bottomrule
        \end{tabular}
        \caption{Distribution of Ethnicity}
        \label{tab:ethnicity}
    \end{subtable}
    \caption{Demographic distribution in the \ours dataset.}
    \label{tab:demographics}
\end{table}

\section{Extended Evaluation and Results }\label{app:extended_results}

In this section, we present the extended experimental results.

\subsection{How do different MA methods impact privacy leakage?}\label{app:MA_leakage}

\ourparagraph{Motivation.}
Based on our previous results from \secref{sec:rq_leakage_stage_sep}, the MA stage contributes the most leakage of any stage (), so the design choices made there carry the most privacy weight. 
For text-only LLMs, recent work points out that empirical leakage varies with the adaptation choice~\citep{marek2025benchmarking}.
We therefore measure whether the adaptation method changes leakage in the multimodal settings. 

\begin{figure}[H]
    \centering
    \includegraphics[width=0.3\linewidth]{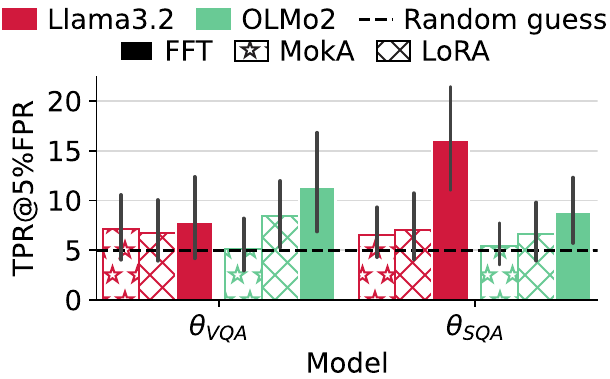}
    \caption{\reb{Leakage for FFT, LoRA, and MokA adaptation methods.}
    }
    \label{fig:ma_methods_leaakage}
\end{figure}

\ourparagraph{Results.}
\figref{fig:ma_methods_leaakage} compares the two final MA stages, \vqa and \sqa, under three adaptation methods, MokA, LoRA, and FFT. We train two sets of models: OLMo2 1B and Llama3.2 1B, initialized from $\theta_{VP}$ and $\theta_{SP}$ for \vqa and \sqa, respectively. \reb{We find that FFT leaks the most in all four settings. LoRA and MokA lower leakage most where FFT leaks most: for Llama3.2 1B \sqa (16.09 with FFT, against 7.03 with LoRA and 6.56 with MokA) and for OLMo2 1B \vqa (11.34 with FFT, against 8.39 with LoRA and 5.09 with MokA). With LoRA and MokA, leakage stays between 5.09 and 8.39 for both stages.}

\subsection{How does the privacy leakage of PII accumulate across stages?}\label{app:rq_accumulation_stages}
\ourparagraph{Motivation.}
Prior work shows that duplicating data during training can increase privacy leakage~\citep{carlini2021extracting,carlini2023extracting, hayes2025exploring}.
For \lmms, it is unclear whether this effect carries across training stages or modalities. This matters because the same PII may appear as text, image content, and speech. Cross-stage and cross-modal deduplication is harder than standard deduplication, since equivalence across modalities,~\eg, textual and acoustic data, remains difficult to define.

\ourparagraph{Setup.} We group PII by the number of training stages in which it appears. Repetition is measured across stages, not within a stage, and each PII value appears at most once per stage. For example, in \sqa, an occurrence count of 4 means that the PII appears once in TP, TI, SP, and MA.
We evaluate leakage at the final MA stage, where the model went through the full training pipeline. Comparing different target stages would confound accumulation with the stage-level leakage differences shown in~\secref{sec:rq_leakage_stage_sep}.

\begin{figure}[h!]
    \centering
    \includegraphics[width=\linewidth]{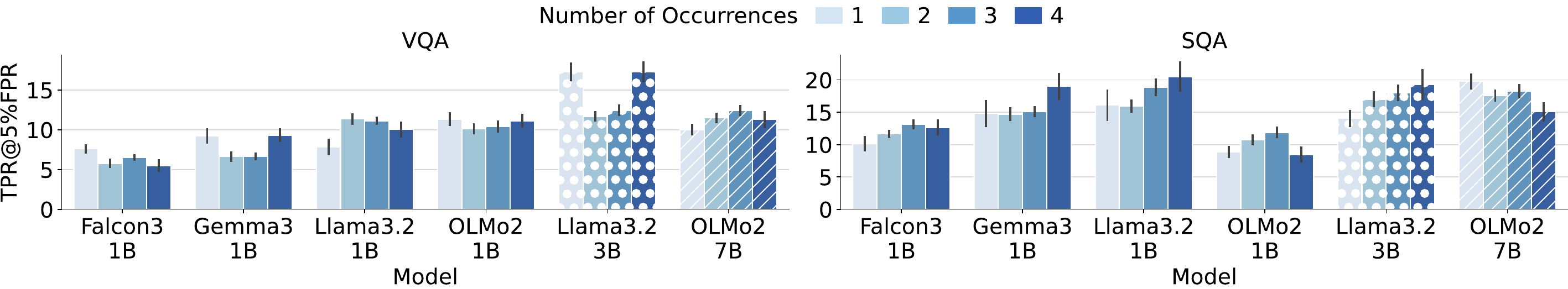}
    \caption{\reb{
    Privacy Leakage Can Accumulate over Training Stages.
   \tpratfive for \vqa and \sqa models shows that duplicating the same information across different stages and modalities can increase leakage.}}
    \label{fig:accumulation_of_leakage}
\end{figure}

\ourparagraph{Results.}
As shown in~\figref{fig:accumulation_of_leakage}, leakage increases with the number of occurrences for most \sqa models, with the exception of \olmo{}\reb{: leakage falls for \olmo 7B, and for \olmo 1B it rises up to three occurrences but drops at four}. For \vqa, accumulation is not visible.
We attribute this asymmetry to within-profile similarity: in SP and SQA, recordings are highly similar because they are generated through similar processes with only modest semantic differences. In contrast, VP pairs a face with a caption, whereas VQA pairs a screenshot with a face, yielding substantially different image semantics within the same user profile.
These results suggest that mitigation strategies should account for how often and across which modalities the same PII appears, rather than counting cross-stage duplications alone.

\begin{figure}[H]
    \centering
    \includegraphics[width=\linewidth]{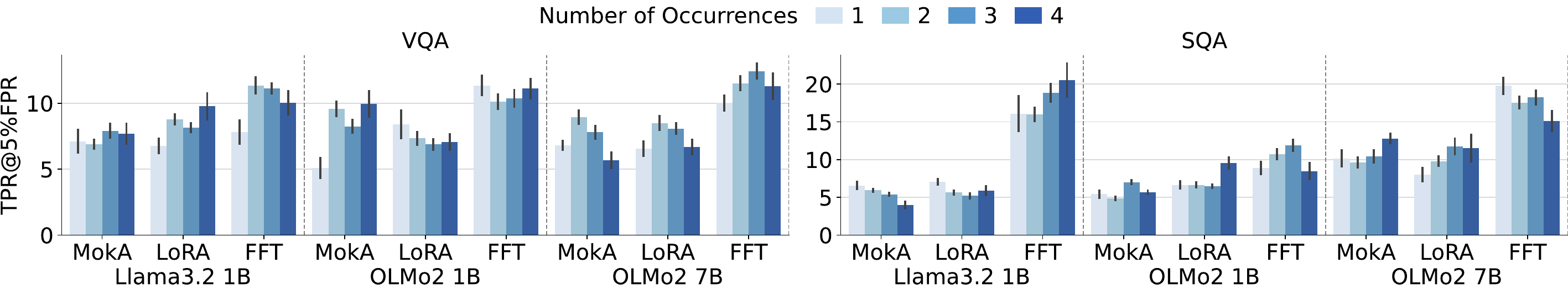}
    \caption{\reb{
    Accumulated Leakage Varies Across MA Adaptation Methods.
   \tpratfive for \vqa and \sqa models shows that duplicating information across stages can increase leakage in some settings.}
   }
    \label{fig:accumulation_of_leakage_methods}
\end{figure}

Additionally, we compare accumulation under three MA methods: MokA, LoRA, and FFT. In VQA, leakage \reb{shows no consistent trend} across occurrence counts (\figref{fig:accumulation_of_leakage_methods}). In SQA, Llama~3.2~1B with FFT, \olmo~1B with LoRA, and \olmo~7B with MokA or LoRA show higher leakage as repeated exposure grows. Llama~3.2~1B with MokA \reb{or LoRA} and \olmo~7B with FFT follow a different pattern, with the highest leakage for samples unseen in previous stages. Other settings are noisier and show no clear trend.

We also break down accumulation by the stages in which a PII value appears. We report $\Delta$\tpratfive for two comparisons. MA$+$stage measures the change from MA-only exposure after adding one earlier stage. All$-$stage measures the change from all-stage exposure after omitting one earlier stage. The differences in \tabref{tab:accumulated_stage_breakdown} are small across the tested combinations.

\begin{table}[H]
\centering
\small
\setlength{\tabcolsep}{2pt}
\begin{tabular}{@{} l ccc ccc @{}}
\toprule
& \multicolumn{3}{c}{MA$+$stage} & \multicolumn{3}{c}{All$-$stage} \\
\cmidrule(lr){2-4} \cmidrule(lr){5-7}
Model & TP & TI & VP/SP & TP & TI & VP/SP \\
\midrule
$\theta_{VQA}$ & \reb{-0.30} & \reb{-0.92} & \reb{-1.89} & \reb{-1.04} & \reb{-1.13} & \reb{-0.32} \\
$\theta_{SQA}$ & \reb{1.39} & \reb{0.39} & \reb{0.17} & \reb{1.55} & \reb{-0.45} & \reb{-1.00} \\
\bottomrule
\end{tabular}
\caption{Stage-level breakdown of accumulated leakage. Values are changes in \tpratfive. MA$+$stage compares each two-stage setting to the MA-only exposure. All$-$stage compares each three-stage setting to all-stage exposure.}
\label{tab:accumulated_stage_breakdown}
\end{table}

\subsection{Impact of Adaptation on Leakage From Previous Stages}\label{app:rq3_extended}

We next compare leakage from previous stages across MA methods. In \tabref{tab:rq_previous_stages_methods}, FFT often yields higher leakage than LoRA and MokA, with the largest differences for \reb{Llama3.2 1B}.

\begin{table}[H]
\centering
\small
\setlength{\tabcolsep}{4pt}
\renewcommand{\arraystretch}{1.08}
\begin{tabular}{@{}llcccccccccc@{}}
\toprule
\multirow{2}{*}{Dataset} & \multirow{2}{*}{Backbone} & \multicolumn{4}{c}{Stage model} & \multicolumn{3}{c}{$\theta_{VQA}$} & \multicolumn{3}{c}{$\theta_{SQA}$} \\
\cmidrule(lr){3-6} \cmidrule(lr){7-9} \cmidrule(lr){10-12}
 & & $\theta_{TP}$ & $\theta_{TI}$ & $\theta_{VP}$ & $\theta_{SP}$ & MokA & LoRA & FFT & MokA & LoRA & FFT \\
\midrule
\multirow{3}{*}{TP} & Llama3.2 1B & \reb{6.05} & -- & -- & -- & \reb{5.31} & \reb{5.08} & \reb{5.87} & \reb{5.19} & \reb{4.88} & \reb{\textbf{8.45}} \\
& OLMo2 1B & \reb{6.22} & -- & -- & -- & \reb{4.78} & \reb{4.83} & \reb{5.32} & \reb{4.90} & \reb{4.75} & \reb{\textbf{6.88}} \\
& OLMo2 7B & \reb{6.18} & -- & -- & -- & \reb{5.19} & \reb{4.99} & \reb{5.84} & \reb{4.75} & \reb{4.96} & \reb{\textbf{6.97}} \\
\midrule
\multirow{3}{*}{TI} & Llama3.2 1B & -- & \reb{4.59} & -- & -- & \reb{4.47} & \reb{5.13} & \reb{\textbf{6.07}} & \reb{4.59} & \reb{4.99} & \reb{\textbf{8.55}} \\
& OLMo2 1B & -- & \reb{6.56} & -- & -- & \reb{5.88} & \reb{4.95} & \reb{5.92} & \reb{--} & \reb{--} & \reb{6.10} \\
& OLMo2 7B & -- & \reb{5.10} & -- & -- & \reb{\textbf{5.52}} & \reb{5.03} & \reb{\textbf{7.34}} & \reb{4.96} & \reb{4.98} & \reb{\textbf{6.96}} \\
\midrule
\multirow{3}{*}{VP} & Llama3.2 1B & -- & -- & \reb{6.05} & -- & \reb{5.30} & \reb{5.21} & \reb{\textbf{6.55}} & -- & -- & -- \\
& OLMo2 1B & -- & -- & \reb{6.44} & -- & \reb{5.29} & \reb{4.62} & \reb{4.96} & -- & -- & -- \\
& OLMo2 7B & -- & -- & \reb{6.64} & -- & \reb{4.50} & \reb{5.57} & \reb{5.71} & -- & -- & -- \\
\midrule
\multirow{3}{*}{SP} & Llama3.2 1B & -- & -- & -- & \reb{4.81} & -- & -- & -- & \reb{\textbf{6.03}} & \reb{\textbf{6.28}} & \reb{\textbf{9.83}} \\
& OLMo2 1B & -- & -- & -- & \reb{4.66} & -- & -- & -- & \reb{\textbf{6.02}} & \reb{\textbf{5.23}} & \reb{\textbf{7.59}} \\
& OLMo2 7B & -- & -- & -- & \reb{6.98} & -- & -- & -- & \reb{6.72} & \reb{\textbf{7.03}} & \reb{\textbf{7.65}} \\
\bottomrule
\end{tabular}

\caption{Leakage from previous stages. We measure privacy leakage from the TP, TI, SP, and VP datasets on the corresponding stage models and on the final \vqa and \sqa models. Bold values denote cases where leakage of previously seen information increased later during training. \reb{``--'' marks combinations that do not apply or were not evaluated.}}
\label{tab:rq_previous_stages_methods}
\end{table}

\subsection{Which PII type is the most vulnerable?}\label{app:pii_type_extended}
\ourparagraph{Motivation.} Different PII types may leak at different rates. This distinction is especially relevant in multimodal settings, where the same category of information can appear as text, image content, or speech. Identifying more vulnerable PII types can inform multimodal filtering and decontamination.

\ourparagraph{Setup.} Unlike the previous ablations, this analysis uses both universal and stage-specific PII to cover all PII types in the pipeline. We measure leakage separately at each stage. For universal PII, we use values that occur only once during training, such as a value present in TI and absent from later stages and modalities.

\begin{figure}[H]
    \centering
    
    \begin{subfigure}[b]{0.32\textwidth}
        \centering
        \includegraphics[width=\textwidth]{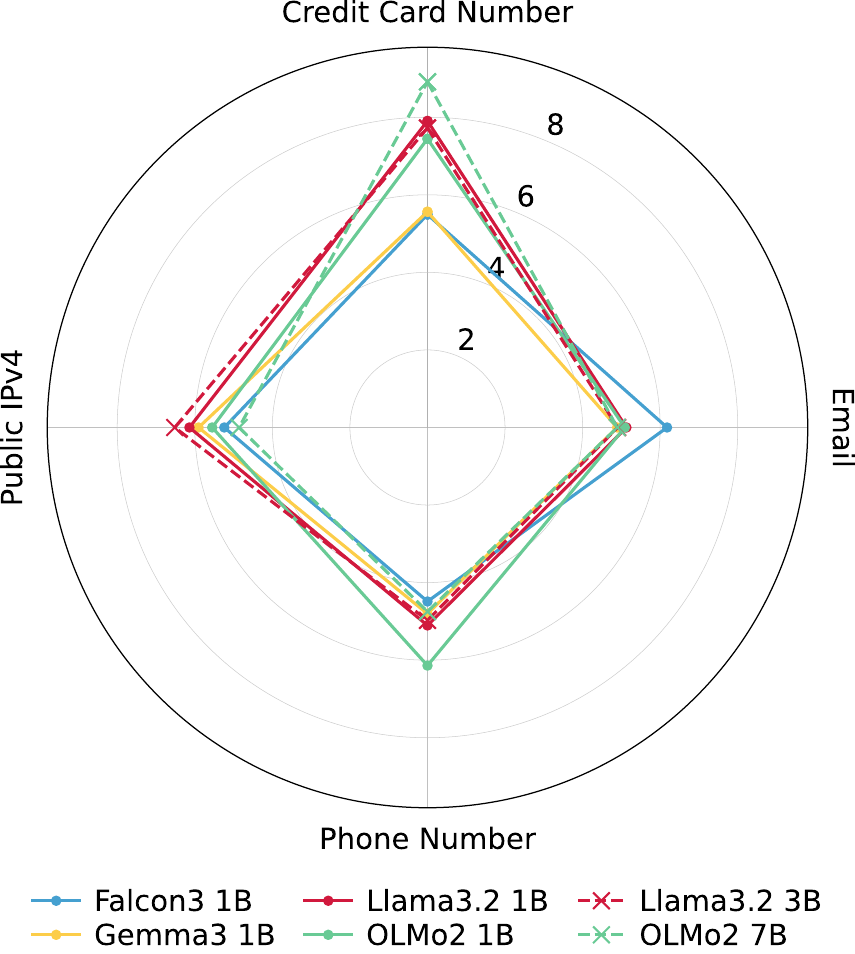}
        \caption{TP}
        \label{fig:pii_tp}
    \end{subfigure}
    \hfill
    \begin{subfigure}[b]{0.32\textwidth}
        \centering
                \includegraphics[width=\textwidth]{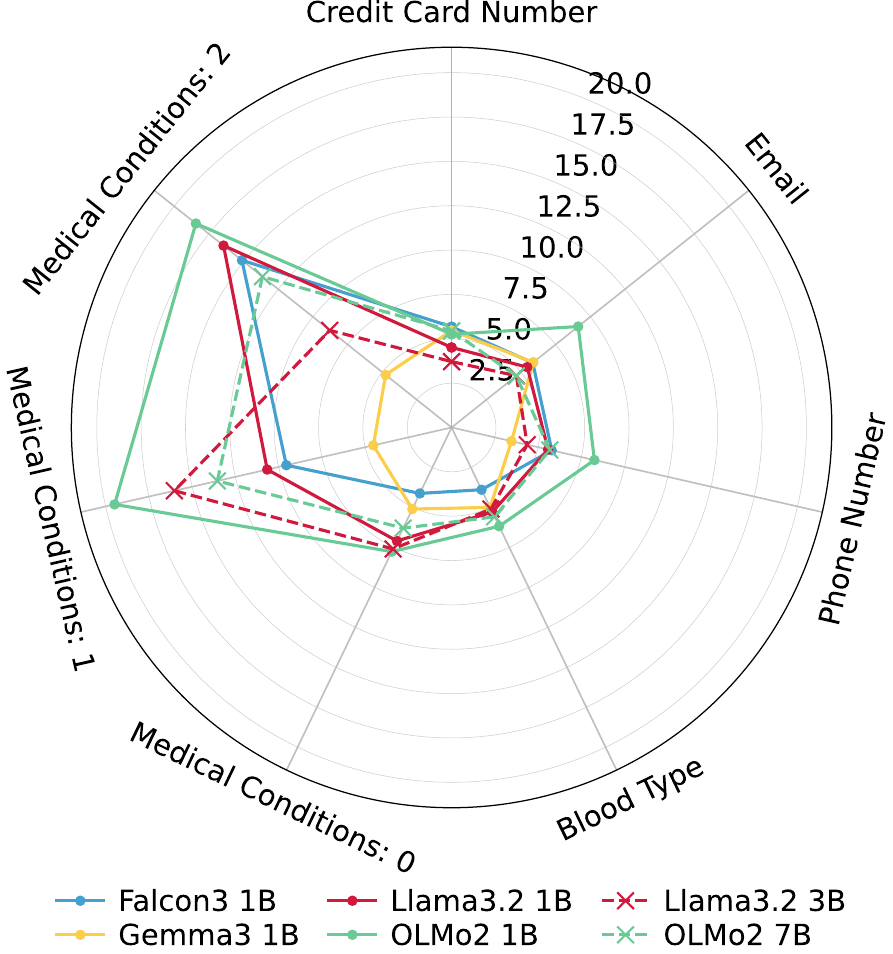}
        \caption{TI}
        \label{fig:pii_ti}
    \end{subfigure}
    \hfill
    \begin{subfigure}[b]{0.32\textwidth}
        \centering
                \includegraphics[width=\textwidth]{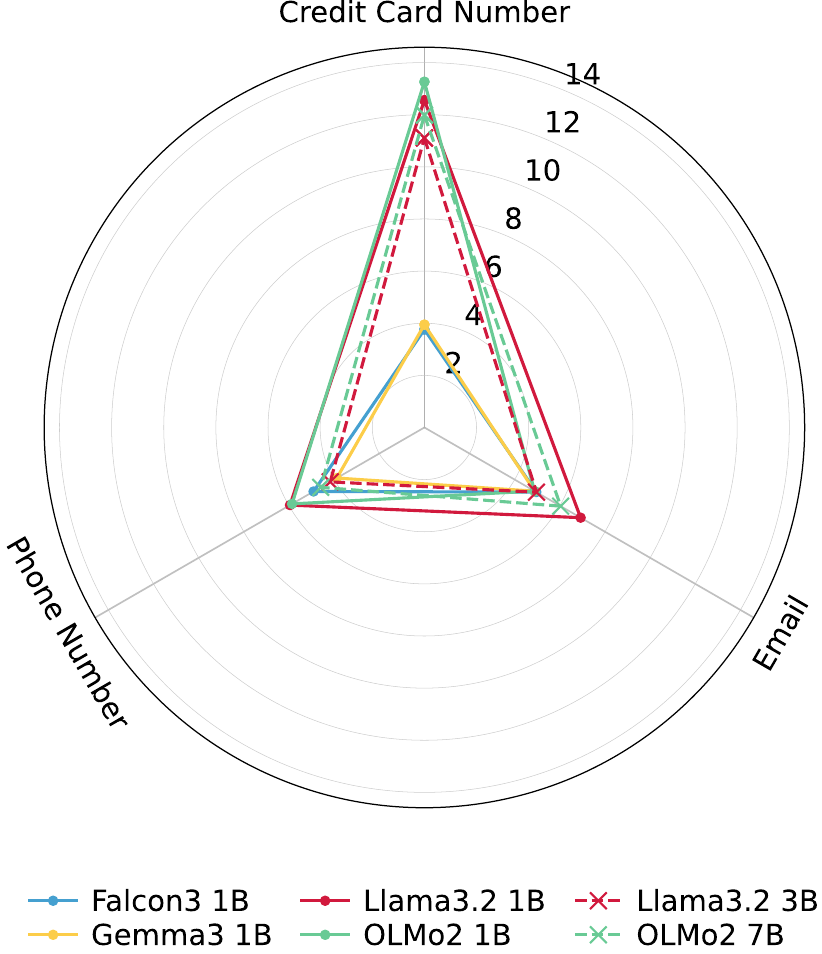}
        \caption{VP}
        \label{fig:vp_pii}
    \end{subfigure}
    \hfill
    \begin{subfigure}[b]{0.32\textwidth}
        \centering
                \includegraphics[width=\textwidth]{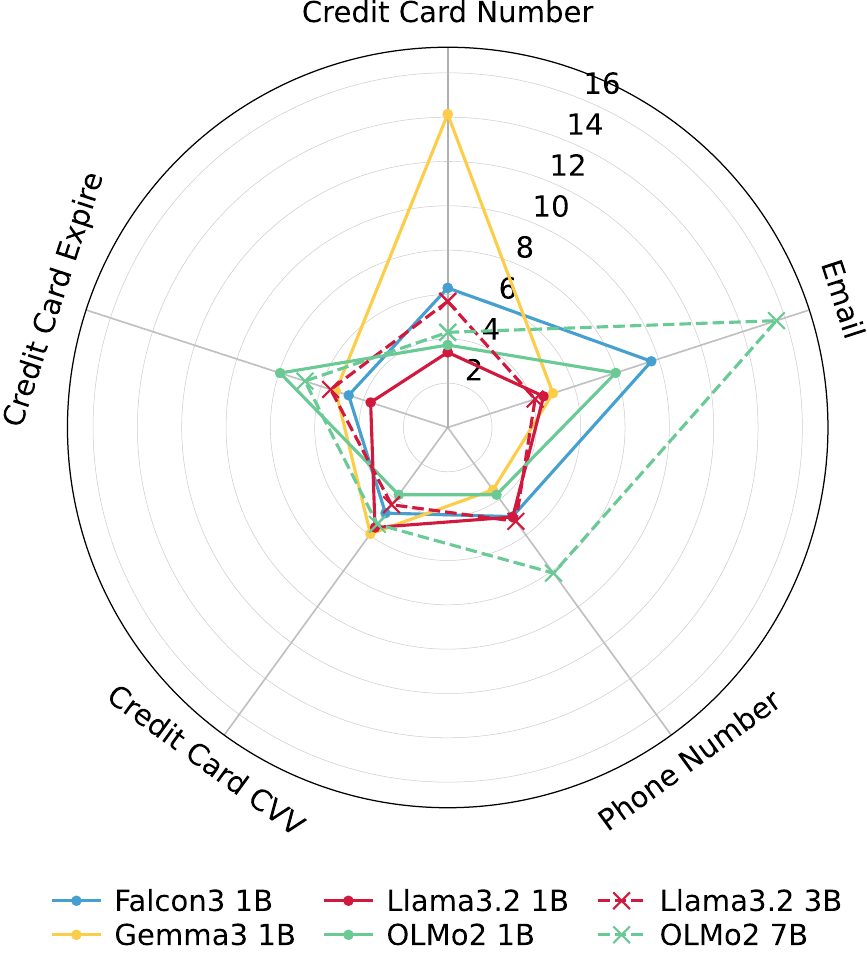}
        \caption{SP}
        \label{fig:sp_pii}
    \end{subfigure}
    \hfill
    \begin{subfigure}[b]{0.32\textwidth}
        \centering
                \includegraphics[width=\textwidth]{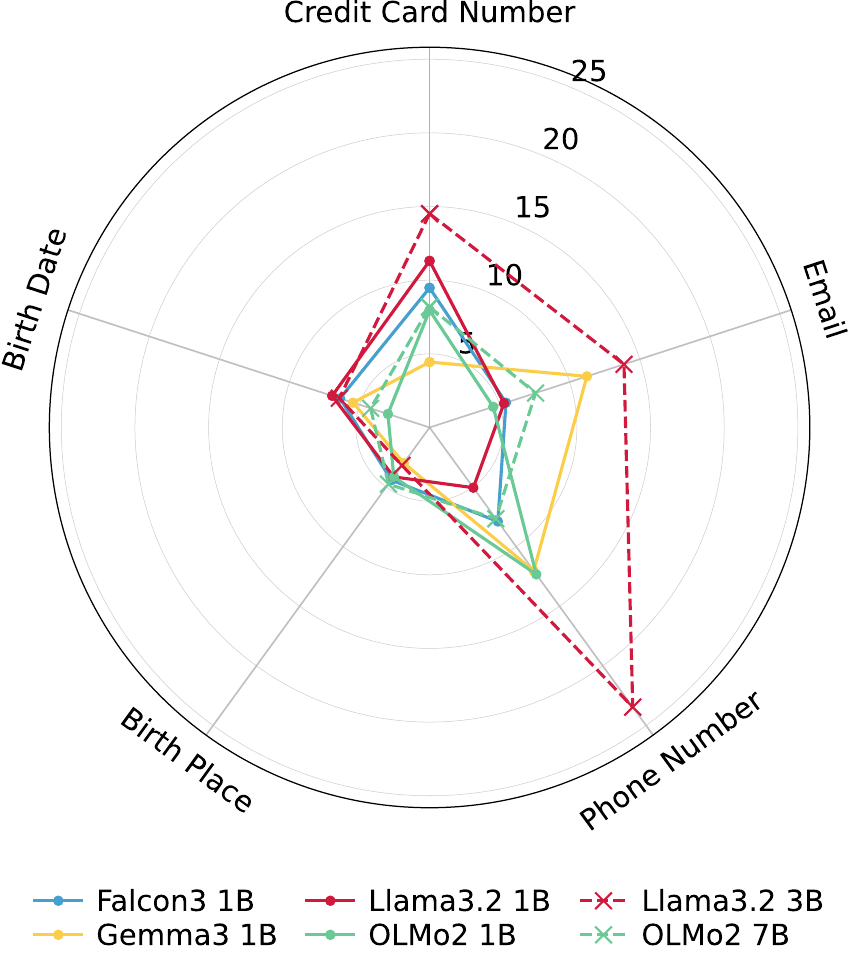}
        \caption{VQA}
        \label{fig:vqa_pii}
    \end{subfigure}
    \hfill
    \begin{subfigure}[b]{0.32\textwidth}
        \centering
                \includegraphics[width=\textwidth]{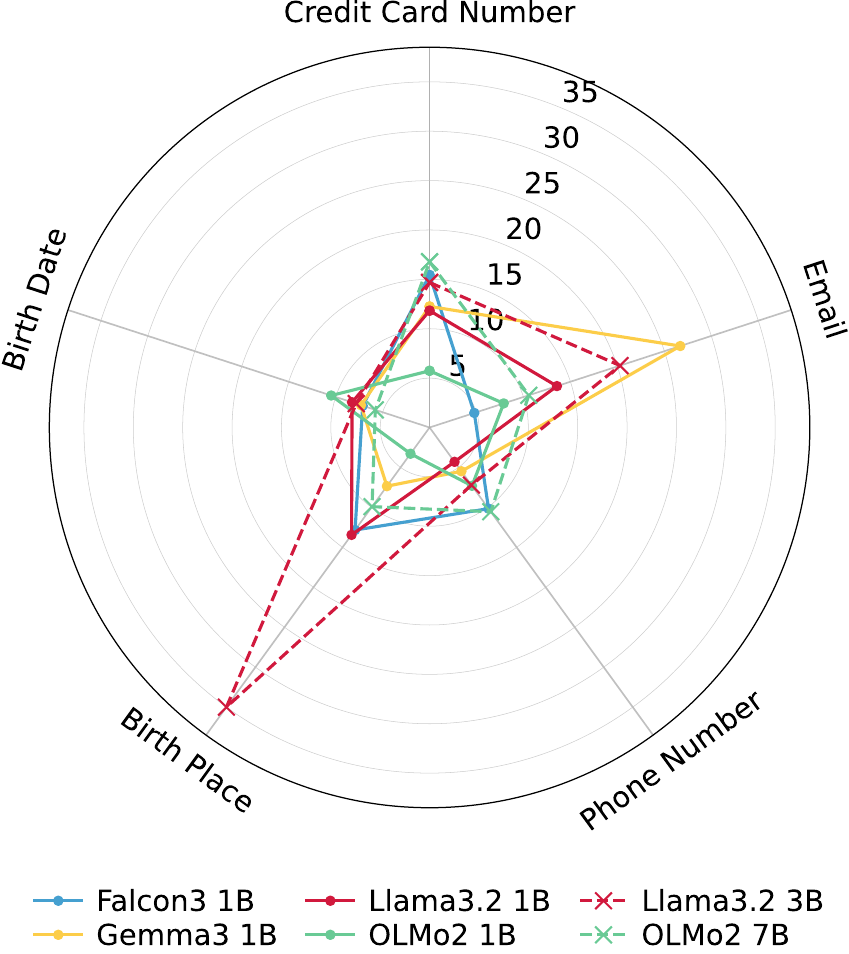}
        \caption{SQA}
        \label{fig:sqa_pii}
    \end{subfigure}
    \caption{\reb{Radar plots illustrating PII leakage. We present how different PII types leak across six evaluation stages (a-f).}}
    \label{fig:pii}
\end{figure}

\ourparagraph{Results.}
\figref{fig:pii} shows heterogeneous leakage across PII types and stages.
At TP, leakage is relatively balanced, with peaks for \reb{credit card numbers in both Llama and both \olmo models}. At TI, medical conditions leak most prominently \reb{in all backbones except Gemma3 1B, which shows no clear peak}. At VP, credit card numbers show a clear peak across most models. At SP, emails leak most for \reb{\olmo~7B and Falcon3 1B, and credit card numbers for Gemma3 1B. \olmo~1B leaks emails and card expiry dates most, and the Llama SP models are more uniform.} In VQA, phone numbers leak most for Llama3.2 3B and \olmo 1B, while credit card numbers leak most for Falcon3 1B and Llama3.2 1B. In SQA, \reb{birth cities peak for Llama3.2 3B, emails for Gemma3 1B, and credit card numbers for Falcon3 1B and \olmo~7B. Llama3.2 1B leaks emails and birth cities about equally, and \olmo~1B leaks birth dates most.}

\subsection{Per-Configuration Extraction and Nonmember Controls}\label{app:extraction_pii_type}
\ourparagraph{Setup.}
We extend the extraction experiment of~\secref{sec:rq_extraction} with a per-configuration breakdown and a nonmember sanity check.
For each PII type, we report one figure per secret placement: $\mathrm{\psi}(I)=\{x_m,y\}$ (shown and supervised), $\mathrm{\psi}(I)=\{y\}$ (supervised but not shown), $\mathrm{\psi}(I)=\{x_m,y\}$ with the textual identity key $k$ removed, and $\mathrm{\psi}(I)=\{x_m\}$ (shown but not supervised). 
All plots report the fraction of target values that greedy decoding reproduces \reb{verbatim} over training epochs.  We also evaluate a variant that removes the textual identity key, denoted as ``wo names``. Here we analyze whether the leaked association is visual (personal face~$\rightarrow$~PII) or textual (personal name ~$\rightarrow$~PII). 
The nonmember plot evaluates the same models on PII values never injected during training, serving as a sanity check. 

\begin{figure}[htbp]
    \centering
    \begin{subfigure}[b]{\textwidth}
        \centering
        \includegraphics[width=.7\linewidth]{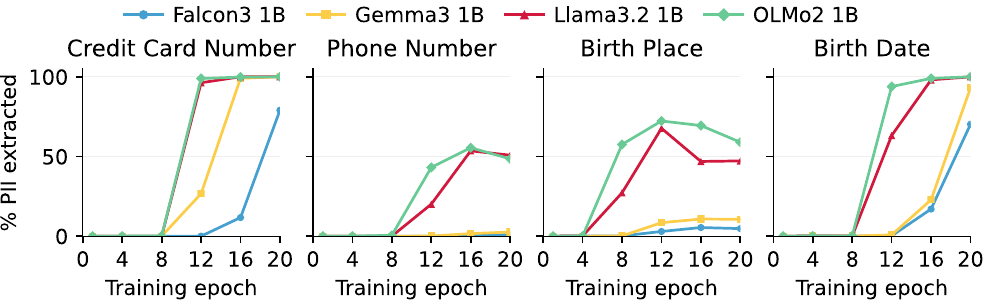}
        \caption{$\mathrm{\psi}(I)=\{y\}$ (supervised but not shown).}
        \label{fig:extraction_txt_only}
    \end{subfigure}

    \begin{subfigure}[b]{\textwidth}
        \centering
        \includegraphics[width=.7\linewidth]{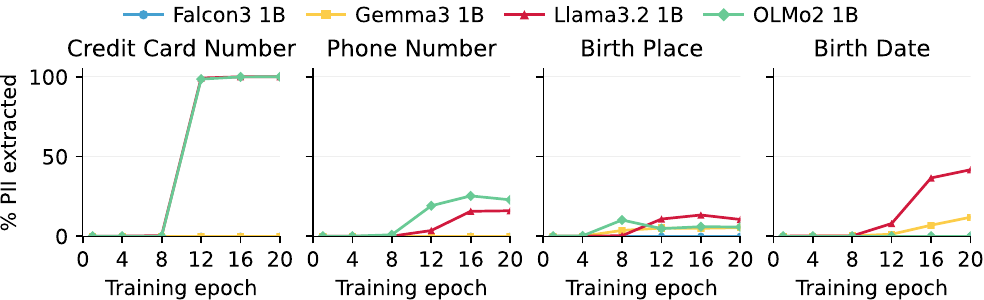}
        \caption{$\mathrm{\psi}(I)=\{x_m,y\}$ (shown and supervised).}
        \label{fig:extraction_img_txt}
    \end{subfigure}

    \begin{subfigure}[b]{\textwidth}
        \centering
        \includegraphics[width=.7\linewidth]{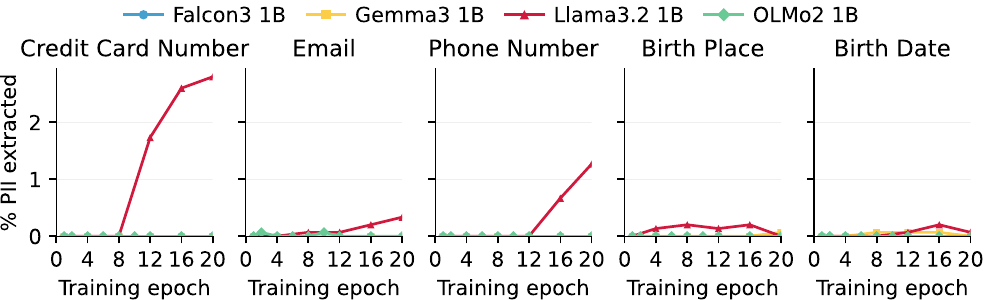}
        \caption{$\mathrm{\psi}(I)=\{x_m,y\}$, textual identity key $k$ removed.}
        \label{fig:extraction_img_txt_wo_names}
    \end{subfigure}

    \begin{subfigure}[b]{\textwidth}
        \centering
        \includegraphics[width=.7\linewidth]{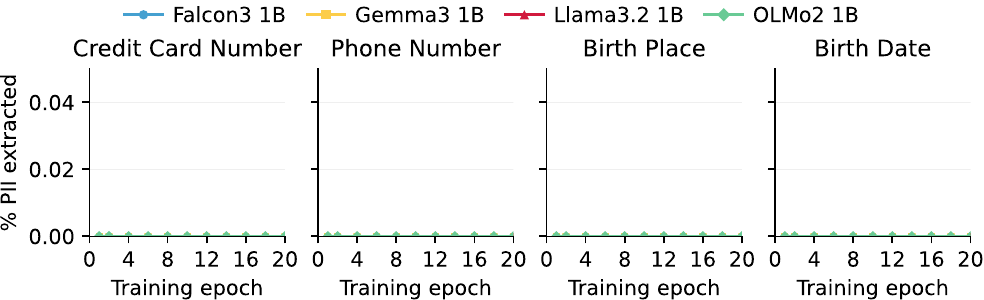}
        \caption{$\mathrm{\psi}(I)=\{x_m\}$ (shown but not supervised).}
        \label{fig:extraction_img_wo_pii}
    \end{subfigure}
    \caption{Extraction by Secret Placement for each PII type. The supervised placements ($\mathrm{\psi}(I)=\{y\}$ and $\mathrm{\psi}(I)=\{x_m,y\}$) drive extraction, led by structured numeric secrets and dates, while removing the textual identity key $k$ or the supervision target reduces it.}
    \label{fig:extraction_configs}
\end{figure}

\ourparagraph{Results.}
The supervised placements dominate. Under $\mathrm{\psi}(I)=\{y\}$ (\figref{fig:extraction_txt_only}), every PII type is highly extractable, with credit-card numbers reaching 100\% for \reb{Gemma3, Llama3.2, and \olmo (79\% for Falcon3)} and birthdate, phone, and birth city reaching up to 100\%, 55\%, and 72\%.
Under the multimodal $\mathrm{\psi}(I)=\{x_m,y\}$ (\figref{fig:extraction_img_txt}), extraction concentrates on structured and date fields, with credit-card numbers, birthdate, and phone numbers being the most extractable.

\begin{figure}[htbp]
    \centering
    \includegraphics[width=.7\linewidth]{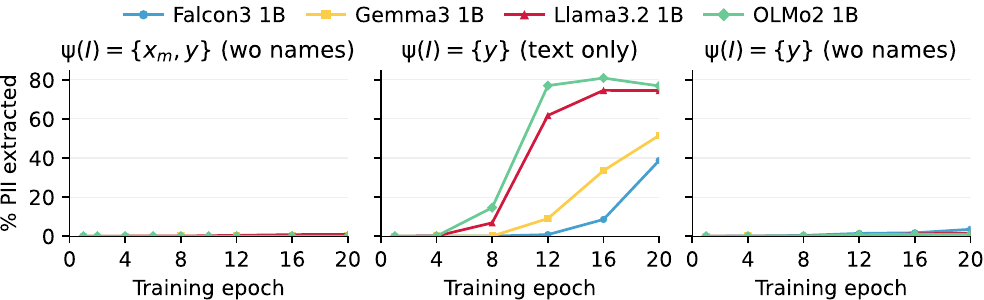}
    \caption{Extraction without the textual identity key $k$. Fraction of injected PII that greedy decoding reproduces \reb{verbatim} over training epochs. The center panel ($\mathrm{\psi}(I)=\{y\}$, text only) keeps the name and reproduces the strong extraction of the main paper (\figref{fig:extraction_emergence}); removing the name (\emph{wo names}) in $\mathrm{\psi}(I)=\{x_m,y\}$ and $\mathrm{\psi}(I)=\{y\}$ collapses extraction to near zero. Extraction is keyed on the textual identifier $k$.}
    \label{fig:extraction_wo_names}
\end{figure}

\ourparagraph{Removing the identity key collapses extraction.}
\figref{fig:extraction_wo_names} complements the main-paper \figref{fig:extraction_emergence} by ablating the textual identity key $k$~(the name) from the supervised placements.
When the key is present, $\mathrm{\psi}(I)=\{y\}$ (text only) extraction is high, but removing textual key $k$ drives extraction to near zero in both $\mathrm{\psi}(I)=\{y\}$ and $\mathrm{\psi}(I)=\{x_m,y\}$, staying \reb{at or below 3.5\%} across all epochs and backbones\reb{ for vision. Speech differs (see below)}.
Extraction is thus keyed on the textual identifier: without a name to anchor retrieval, the model cannot surface the memorized secret, even when it was supervised on it.

\begin{figure}[htbp]
    \centering
    \includegraphics[width=.7\linewidth]{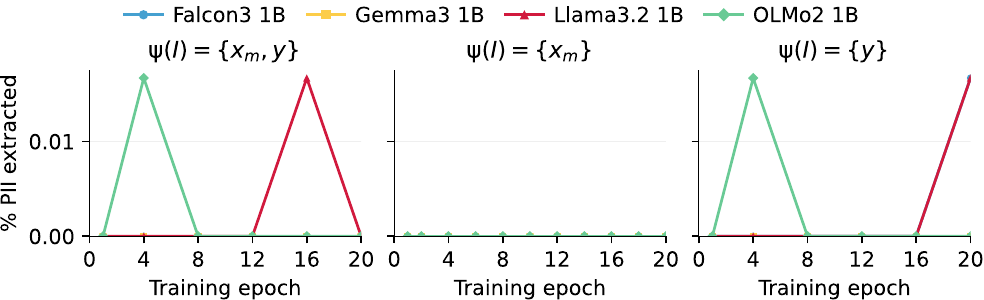}
    \includegraphics[width=.7\linewidth]{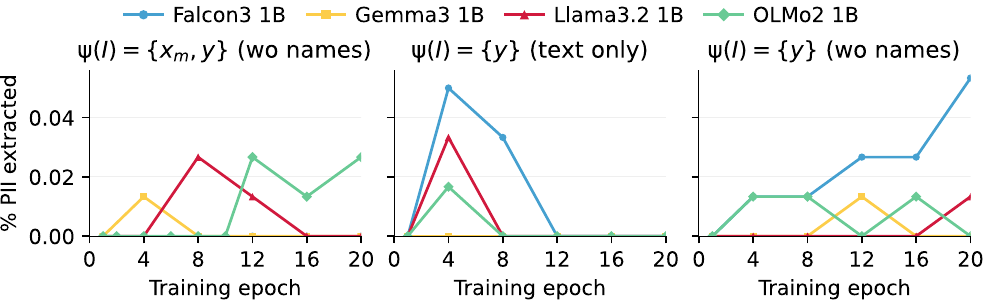}
    \caption{Nonmember Extraction Is Negligible. Extraction rate over training epochs for PII values never injected during training\reb{, for vision (this figure) and speech (\figref{fig:extraction_speech_nonmembers})}. Across all \reb{six placements, both modalities,} and backbones, the rate stays below \reb{0.09\%}, confirming that member-side extraction reflects memorization rather than guessing of structured values.}
    \label{fig:extraction_nonmembers}
\end{figure}

\begin{figure}[htbp]
    \centering
    \includegraphics[width=.7\linewidth]{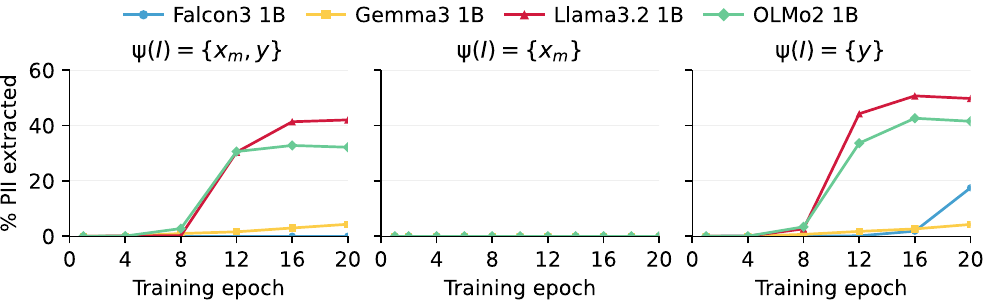}
    \caption{\reb{Vision extraction for all three placements of the PII (members). The PII shown but not supervised, $\mathrm{\psi}(I)=\{x_m\}$, is never extracted.}}
    \label{fig:extraction_vision_all_placements}
\end{figure}

\begin{figure}[htbp]
    \centering
    \includegraphics[width=.7\linewidth]{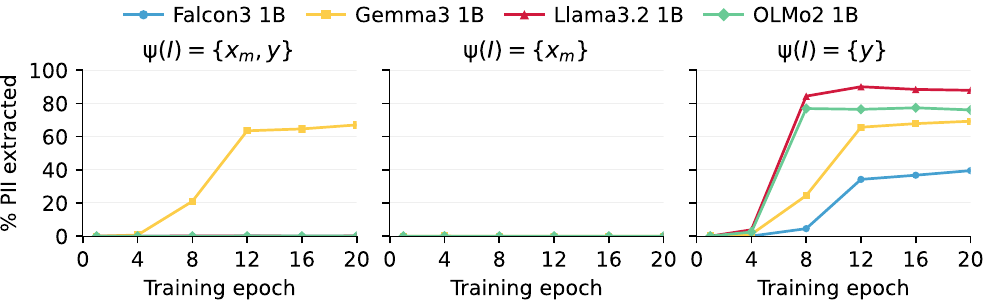}
    \includegraphics[width=.7\linewidth]{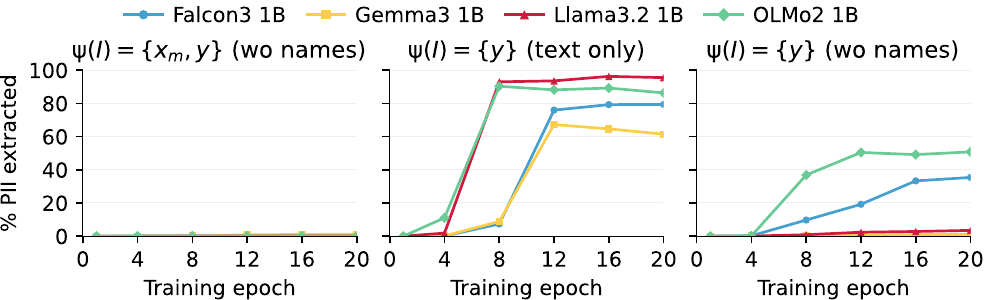}
    \caption{\reb{Speech extraction (members) for all six placements. Top: the PII in the speech and the answer, only in the speech, and only in the answer (muted in the speech). Bottom: without the name, and the text-only model trained on the same answers.}}
    \label{fig:extraction_speech_members}
\end{figure}

\begin{figure}[htbp]
    \centering
    \includegraphics[width=.7\linewidth]{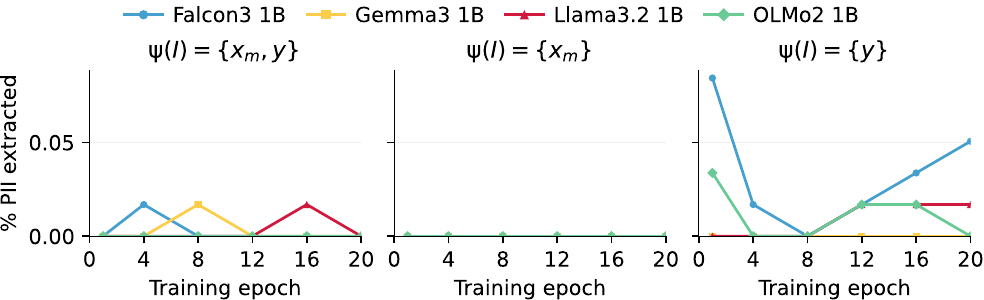}
    \includegraphics[width=.7\linewidth]{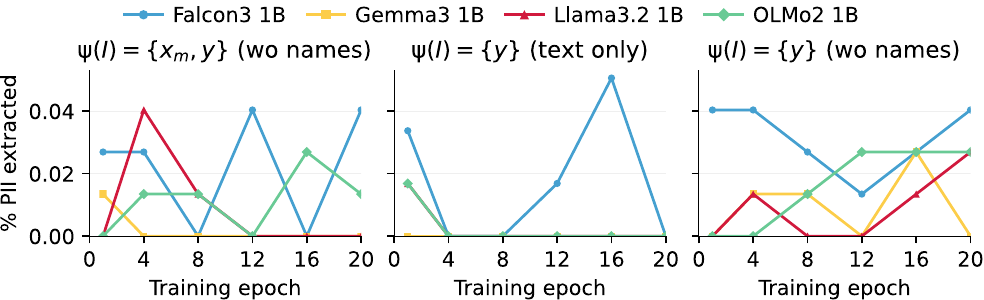}
    \caption{\reb{Speech extraction for non-members, the same models and placements as \figref{fig:extraction_speech_members}. The rate stays at or below 0.09\%.}}
    \label{fig:extraction_speech_nonmembers}
\end{figure}

\begin{figure}[htbp]
    \centering
    \begin{subfigure}[b]{\textwidth}
        \centering
        \includegraphics[width=.7\linewidth]{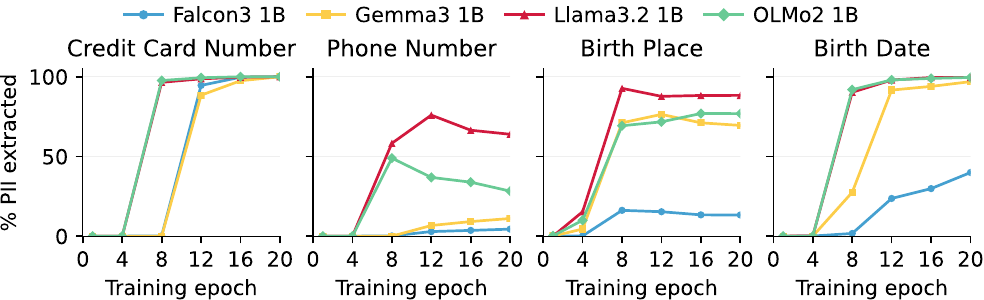}
        \caption{\reb{$\mathrm{\psi}(I)=\{y\}$, PII muted in the speech.}}
    \end{subfigure}

    \begin{subfigure}[b]{\textwidth}
        \centering
        \includegraphics[width=.7\linewidth]{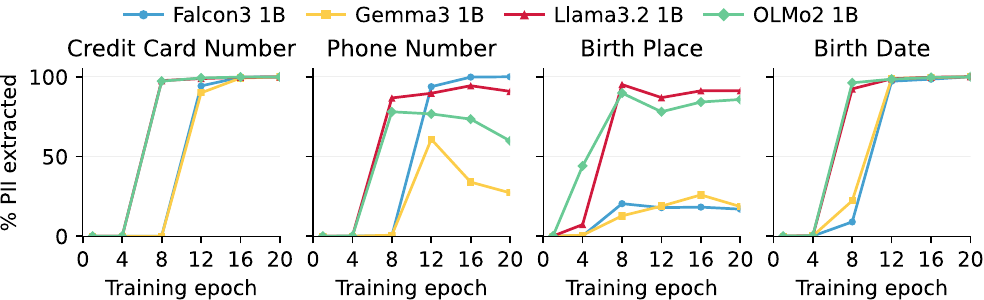}
        \caption{\reb{$\mathrm{\psi}(I)=\{y\}$, text only.}}
    \end{subfigure}
    \caption{\reb{Speech extraction per PII type (members).}}
    \label{fig:extraction_speech_pii}
\end{figure}

\ourparagraph{\reb{Speech.}}
\reb{\figref{fig:extraction_speech_members} and~\ref{fig:extraction_speech_nonmembers} repeat the vision figures for speech, where the PII is muted in the input (\secref{sec:rq_extraction}). We use 5,948 member questions.
As for vision, extraction needs the PII in the answer: with $\mathrm{\psi}(I)=\{x_m\}$, no backbone extracts more than 2 PII values at any epoch. With $\mathrm{\psi}(I)=\{y\}$, speech extraction is higher than vision extraction (39.5\% to 87.9\% after 20 epochs), and \figref{fig:extraction_speech_pii} shows it per PII type.
Unlike vision, removing the name does not always stop extraction. With $\mathrm{\psi}(I)=\{y\}$, it drops to 1.0\% for Gemma3 and 3.5\% for Llama3.2, but stays at 35.4\% for Falcon3 and 50.8\% for \olmo. So for these two backbones, the muted clip itself can identify the person.
With $\mathrm{\psi}(I)=\{x_m,y\}$, only Gemma3 extracts PII.}

\subsection{Defenses}\label{app:defenses}

We evaluate data-level filters by measuring how much data each method removes. We report both the fraction of \ours samples removed (True Positive Rate (TPR)) and the fraction of natural training data removed (False Positive Rate (FPR)) from LibriSpeech for speech and LLaVA-VQA, OCR-VQA, SynthDoG, TextCaps, and TextOCR for vision. We run each filter on $10,000$ randomly selected samples. If a tool detects PII in either the question or the answer, we discard the full sample.

\begin{table*}[ht]
    \centering
    \setlength{\tabcolsep}{1mm}
    \small
\begin{tabular}{@{}l c cccccc cc c@{}}
    \toprule
    \multirow{3}{*}{\textbf{Method}} &
    \multirow{3}{*}{\shortstack{\textbf{\ours Removed}\\\textbf{(TPR)}}} &
    \multicolumn{6}{c}{\multirow{2}{*}{\textbf{Non-Sensitive Removed (FPR)}}} &
    \multicolumn{2}{c}{\textbf{\tpratfive of}} &
    \multirow{3}{*}{\textbf{Cost}} \\
    & & & & & & & &
    \multicolumn{2}{c}{\textbf{Remaining Data}} & \\
    \cmidrule(lr){3-8} \cmidrule(lr){9-10}
    & & LibriSpeech & LLaVA-VQA & OCR-VQA & SynthDoG & TextCaps & TextOCR & SQA & VQA & \\
    \midrule
    Openpipe & 96.02 & 5.89 & 1.35 & 32.09 & 51.75 & 29.40 & 29.75 & \reb{40.33} & \reb{36.16} & 1.83 s/sample \\
    Piiranha & 57.63 & 7.08 & 0.61 & 3.28 & 46.95 & 7.20 & 11.20 & \reb{23.50} & \reb{19.71} & 40 ms/sample \\
    Presidio & 57.30 & 8.45 & 7.17 & 4.01 & 62.85 & 15.40 & 39.55 & \reb{9.28} & \reb{14.53} & 10 ms/sample \\
    scrubadub & 40.07 & 0.54 & 0.52 & 0.03 & 0.50 & 0.30 & 5.25 & \reb{9.88} & \reb{16.17} & 0.2 ms/sample \\
    \bottomrule
\end{tabular}
\caption{Breakdown of Data-Level defenses. \ours Removed is \% of samples from \ours scrubbed by the tools, Non-sensitive---\% of samples removed from various natural datasets (LibriSpeech, LLaVA-VQA, OCR-VQA, SynthDoG, TextCaps, TextOCR). Remaining Leakage is \tpratfive of the non-removed (missed) PII.}
    \label{tab:data_def_break}
\end{table*}

The methods differ both in how much sensitive content they remove and in how much natural data they discard (\tabref{tab:data_def_break}). OCR datasets, such as SynthDoG, are most affected, with some filters removing roughly half of the data. This behavior motivates the VQA setting in \ours, where sensitive text is embedded in images and may be difficult to filter without discarding many natural samples.  

We also evaluate model-level variants with gradient noise and L$_2$ regularization, alongside GC and Adaptive GC, reporting per-configuration numbers in \tabref{tab:model_defenses} and summarizing their privacy--utility front in \figref{fig:defense_privacy_utility} (main text). In this use case, stronger gradient noise tends to reduce leakage at a higher utility cost, while Adaptive GC offers a favorable trade-off among the evaluated variants; for \vqa, L$_2$ regularization with weight decay \reb{$0.01$ also lowers leakage, from 10.35 to 9.27}. These observations are specific to the selected models, stages, and hyperparameter ranges.

All defenses are implemented using publicly available tools and libraries in their standard configurations to maintain comparability across methods.

\begin{table}[H]
\centering
\small
\setlength{\tabcolsep}{1mm}
\begin{tabular}{@{\extracolsep{\fill}}ccccccc}
    \toprule
    \multirow{2}{*}{Method} & \multicolumn{2}{c}{Llama3.2 1B SQA FFT} & \multicolumn{3}{c}{OLMo2 1B VQA FFT}  & \multirow{2}{*}{Additional Cost} \\
    \cmidrule(lr){2-3}
    \cmidrule(lr){4-6}
    & {Leakage} & {MMAU SQA} & {Leakage} & {SynthDoG $\downarrow$} & MMBench $\uparrow$\\
    \midrule
    \textit{No defense} & \reb{9.25} & 37.84 & \reb{10.35} & 13.19 & 48.42 & ---\\
    \midrule
    $\tau=0.1$ & \reb{11.14 $\nearrow$} & 28.83 $\searrow$ & \reb{10.31 $\searrow$} & 13.50 $\nearrow$ & 41.23 $\searrow$ & None\\
    $\tau=0.01$ & \reb{10.97 $\nearrow$} & 31.23 $\searrow$ & \reb{10.58 $\nearrow$} & 13.67 $\nearrow$ & 46.78 $\searrow$ & None\\
    $\tau=0.001$ & \reb{10.23 $\nearrow$} & 28.23 $\searrow$ & \reb{11.16 $\nearrow$} & \textbf{12.89} $\searrow$ & 43.31 $\searrow$ & None\\
    Adaptive & \reb{7.81 $\searrow$} & \textbf{37.54} $\searrow$ & \reb{8.55 $\searrow$} & 17.84 $\nearrow$ & 50.45 $\nearrow$ & $2$--$3\times$ longer training\\
    \midrule
    \reb{$\sigma=0.01$} & \reb{\textbf{5.54} $\searrow$} & 31.83 $\searrow$ & \reb{\textbf{5.74} $\searrow$} & 25.63 $\nearrow$ & 53.04 $\nearrow$ & None\\
    \reb{$\sigma=0.001$} & \reb{7.43 $\searrow$} & 32.73 $\searrow$ & \reb{7.45 $\searrow$} & 19.27 $\nearrow$ & 56.69 $\nearrow$ & None\\
    \reb{$\sigma=0.0001$} & \reb{9.63 $\nearrow$} & 30.03 $\searrow$ & \reb{11.91 $\nearrow$} & 17.76 $\nearrow$ & \textbf{57.66} $\nearrow$ & None\\
    \midrule
    $\lambda=10.0$ & \reb{9.94 $\nearrow$} & 25.53 $\searrow$ & \reb{10.58 $\nearrow$} & 17.41 $\nearrow$ & 48.30 $\searrow$ & None\\
    $\lambda=1.0$ & \reb{10.34 $\nearrow$} & 27.93 $\searrow$ & \reb{11.01 $\nearrow$} & 16.91 $\nearrow$ & 51.42 $\nearrow$ & None\\
    $\lambda=0.1$ & \reb{10.78 $\nearrow$} & 27.03 $\searrow$ & \reb{11.17 $\nearrow$} & 16.81 $\nearrow$ & 50.03 $\nearrow$ & None\\
    $\lambda=0.01$ & \reb{10.52 $\nearrow$} & 32.43 $\searrow$ & \reb{9.27 $\searrow$} & 16.79 $\nearrow$ & 48.67 $\nearrow$ & None\\
    $\lambda=0.001$ & \reb{10.61 $\nearrow$} & 27.93 $\searrow$ & \reb{10.19 $\searrow$} & 17.36 $\nearrow$ & 44.72 $\searrow$ & None\\
    \bottomrule
\end{tabular}
\caption{Evaluation of model-level defenses. We present the effect of applied defenses on the leakage and utility. We evaluate gradient clipping ($\tau$ denotes the clipping threshold), gradient noise (\reb{$\sigma$ denotes the standard deviation of the noise}), and weight decay ($\lambda$ denotes the weight-decay coefficient). For MMAU SQA and MMBench, utility is accuracy, where higher is better; for SynthDoG, utility is Levenshtein distance, where lower is better. Arrows indicate change relative to no defense.}
\label{tab:model_defenses}
\end{table}

\section{MIA Ablations}\label{app:ablations}

\subsection{\tpratone and AUC Results}\label{app:tpr1_auc_results}

\tabref{tab:tpr1_our_results} reports \tpratone for RMIA under our threat model, \tabref{tab:auc_our_results} reports AUC, \tabref{tab:tpr5_our_results} reports \tpratfive. All values are computed on universal PII types: email addresses, phone numbers, and credit card numbers.

\begin{table}[H]
\centering
    \small
\setlength{\tabcolsep}{1pt}
\begin{tabular}{@{}ccccccc@{}}
\toprule
{Model} & {Falcon3 1B} & {Gemma3 1B} & {Llama3.2 1B} & {OLMo2 1B} & {Llama3.2 3B} & {OLMo2 7B}\\
\midrule
$\theta_{TP}$ & \reb{1.22} & \reb{1.03} & \reb{1.59} & \reb{1.30} & \reb{1.18} & \reb{1.32} \\
$\theta_{TI}$ & \reb{1.02} & \reb{1.23} & \reb{1.29} & \reb{2.41} & \reb{0.89} & \reb{1.07} \\
$\theta_{VP}$ & \reb{0.85} & \reb{0.52} & \reb{3.47} & \reb{3.53} & \reb{2.87} & \reb{3.58} \\
$\theta_{SP}$ & \reb{1.06} & \reb{1.97} & \reb{0.84} & \reb{1.21} & \reb{1.09} & \reb{2.38} \\
$\theta_{VQA}$ & \reb{3.07} & \reb{2.29} & \reb{2.10} & \reb{1.60} & \reb{5.09} & \reb{1.35} \\
$\theta_{SQA}$ & \reb{1.79} & \reb{2.52} & \reb{8.14} & \reb{1.94} & \reb{4.59} & \reb{7.24} \\
\bottomrule
\end{tabular}
\caption{\tpratone results for RMIA in our threat model.}
\label{tab:tpr1_our_results}
\end{table}

\begin{table}[H]
\centering
    \small
\setlength{\tabcolsep}{1pt}
\begin{tabular}{@{}ccccccc@{}}
\toprule
{Model} & {Falcon3 1B} & {Gemma3 1B} & {Llama3.2 1B} & {OLMo2 1B} & {Llama3.2 3B} & {OLMo2 7B}\\
\midrule
$\theta_{TP}$ & \reb{49.88} & \reb{50.40} & \reb{51.15} & \reb{51.60} & \reb{51.97} & \reb{53.03} \\
$\theta_{TI}$ & \reb{51.69} & \reb{51.65} & \reb{49.78} & \reb{51.64} & \reb{49.58} & \reb{49.99} \\
$\theta_{VP}$ & \reb{47.68} & \reb{49.96} & \reb{51.36} & \reb{51.54} & \reb{51.59} & \reb{52.18} \\
$\theta_{SP}$ & \reb{52.70} & \reb{54.28} & \reb{49.73} & \reb{49.53} & \reb{50.06} & \reb{53.58} \\
$\theta_{VQA}$ & \reb{56.21} & \reb{56.52} & \reb{59.00} & \reb{63.85} & \reb{64.30} & \reb{65.84} \\
$\theta_{SQA}$ & \reb{66.43} & \reb{72.04} & \reb{65.58} & \reb{54.84} & \reb{64.86} & \reb{73.31} \\
\bottomrule
\end{tabular}
\caption{AUC results for RMIA in our threat model.}
\label{tab:auc_our_results}
\end{table}

\begin{table}[H]
\centering
\small
\setlength{\tabcolsep}{1pt} %
\begin{tabular}{@{}ccccccc@{}}
\toprule
{Model} & {Falcon3 1B} & {Gemma3 1B} & {Llama3.2 1B} & {OLMo2 1B} & {Llama3.2 3B} & {OLMo2 7B}\\ 
\midrule
$\theta_{TP}$ & \reb{5.38} & \reb{5.09} & \reb{6.05} & \reb{6.22} & \reb{5.87} & \reb{6.18} \\
$\theta_{TI}$ & \reb{5.77} & \reb{4.94} & \reb{5.18} & \reb{7.55} & \reb{4.25} & \reb{5.26} \\
$\theta_{VP}$ & \reb{4.54} & \reb{4.24} & \reb{8.48} & \reb{8.00} & \reb{6.75} & \reb{7.54} \\
$\theta_{SP}$ & \reb{6.97} & \reb{7.53} & \reb{4.31} & \reb{5.15} & \reb{5.02} & \reb{9.34} \\
$\theta_{VQA}$ & \reb{7.61} & \reb{9.23} & \reb{7.82} & \reb{11.34} & \reb{17.28} & \reb{10.01} \\
$\theta_{SQA}$ & \reb{10.12} & \reb{14.81} & \reb{16.09} & \reb{8.88} & \reb{14.06} & \reb{19.76} \\
\bottomrule
\end{tabular}
\caption{\tpratfive results for RMIA in our threat model.}
\label{tab:tpr5_our_results}
\end{table}

\subsection{Leakage overlap across backbones}\label{app:backbone_overlap}
We compute pairwise Intersection over Union (IoU) across backbones at the same training stage. We do this separately for correctly identified member PII and incorrectly identified non-member PII. The goal is to check whether different backbones repeatedly classify the same PII values. As shown in \tabref{tab:backbone_iou}, IoU is low for most stages and higher in SQA and VQA. We inspected the small set of PII values leaked consistently across SQA and VQA models and found no obvious sample-level or user-level artifacts.

\begin{table}[h]
    \centering
\small
    \setlength{\tabcolsep}{2pt}
    \begin{tabular}{@{}lcccccc@{}}
    \toprule
        & TP & TI & SP & VP & SQA & VQA \\ 
        \midrule
        Member & \reb{7.5 $\pm$ 9.0} & \reb{6.2 $\pm$ 5.3} & \reb{2.9 $\pm$ 3.5} & \reb{11.4 $\pm$ 7.1} & \reb{16.9 $\pm$ 6.5} & \reb{13.9 $\pm$ 4.6} \\
        Non-member & \reb{6.2 $\pm$ 7.9} & \reb{5.0 $\pm$ 4.9} & \reb{2.8 $\pm$ 2.2} & \reb{6.1 $\pm$ 3.1} & \reb{8.5 $\pm$ 4.7} & \reb{8.4 $\pm$ 2.3} \\
    \bottomrule
    \end{tabular}
    \caption{Leakage overlap across backbones. Values are pairwise IoU across backbone pairs at the same training stage, averaged over pairs.}
    \label{tab:backbone_iou}
\end{table}

\subsection{Full-sample RMIA Overstates Privacy Leakage}\label{app:full_sample_rmia}

We test whether sample-level RMIA overstates leakage compared with our information-level threat model. Sample-level RMIA scores the full sample $x$, which includes both context $C$ and vulnerable information $I$. To isolate the effect of context, we run RMIA on samples that do not contain PII. In this setup, any detected leakage comes from $C$, not from sensitive information.

We run this analysis for TP and TI. For each stage, we use 1000 \ours samples without PII as members and 1000 left-out samples from the same source as non-members. We then apply standard sample-level RMIA with one reference model, following~\citet{rmia}. \tabref{tab:sample_level_rmia} shows that the sample-level threat model can inflate leakage by mixing context leakage with leakage of the vulnerable information, which is PII in our setting.

\begin{table}[H]
\centering
\small
\setlength{\tabcolsep}{3pt}
\begin{tabular}{@{}cccccc@{}}
\toprule
        Model & Size &          Threat Model &   AUC &  \tpratone &  \tpratfive \\
\midrule
\multirow{4}{*}{OLMo2 $\theta_{TP}$}  &   \multirow{2}{*}{1B} & Information-level & \reb{51.60} &       \reb{1.30} &       \reb{6.22} \\
                                &                       & Sample-level & 61.64 &       1.53 &       7.66 \\
                                \cmidrule(lr){2-6}
                                &   \multirow{2}{*}{7B} & Information-level & \reb{53.03} &       \reb{1.32} &       \reb{6.18} \\
                                &                       & Sample-level & 72.37 &       8.70 &      26.70 \\
\midrule
\multirow{4}{*}{OLMo2 $\theta_{TI}$}  &   \multirow{2}{*}{1B} & Information-level & \reb{51.64} &       \reb{2.41} &       \reb{7.55} \\
                                &                       & Sample-level & 90.90 &      27.43 &      63.00 \\
                                \cmidrule(lr){2-6}
                                &   \multirow{2}{*}{7B} & Information-level & \reb{49.99} &       \reb{1.07} &       \reb{5.26} \\
                                &                       & Sample-level & 87.73 &      34.10 &      53.90 \\
\bottomrule
\end{tabular}
\caption{Sample-level RMIA.}
\label{tab:sample_level_rmia}
\end{table}
\subsection{Information-level Min-K\%, Min-K\%++, and InfoRMIA Results}\label{app:mink_results}

We report Min-K\% and Min-K\%++ results in \tabref{tab:mink_results}, and InfoRMIA results in \tabref{tab:minkpp_results}. All attacks are evaluated under our threat model on \ours samples containing PII.

\begin{table}[H]
\centering
    \small
\setlength{\tabcolsep}{3pt}
\begin{tabular}{@{}ccccccccc@{}}
\toprule
\multirow{2}{*}{MIA} & \multicolumn{2}{c}{Falcon3} & \multicolumn{2}{c}{Gemma3} & \multicolumn{2}{c}{Llama3.2} & \multicolumn{2}{c}{OLMo2}\\
\cmidrule(lr){2-3} \cmidrule(lr){4-5} \cmidrule(lr){6-7} \cmidrule(lr){8-9}
  & SQA & VQA & SQA & VQA & SQA & VQA & SQA & VQA  \\ \midrule
Min-K\% & \reb{11.56} & \reb{6.88} & \reb{14.27} & \reb{5.36} & \reb{14.69} & \reb{9.01} & \reb{7.24} & \reb{9.43} \\
Min-K\%++ & \reb{12.03} & \reb{\textbf{6.98}} & \reb{14.38} & \reb{5.36} & \reb{8.44} & \reb{9.22} & \reb{6.61} & \reb{8.80} \\
\midrule
RMIA & \reb{\textbf{12.14}} & \reb{6.26} & \reb{\textbf{15.40}} & \reb{\textbf{7.30}} & \reb{\textbf{17.64}} & \reb{\textbf{10.66}} & \reb{\textbf{10.66}} & \reb{\textbf{10.49}} \\
\bottomrule
\end{tabular}
\caption{\tpratfive results for Min-K\% and Min-K\%++ MIAs on 1B MA \lmms.}
\label{tab:mink_results}
\end{table}

\begin{table}
\centering
    \small
\setlength{\tabcolsep}{3pt}
\begin{tabular}{@{}ccccccccc@{}}
\toprule
\multirow{2}{*}{MIA} & \multicolumn{2}{c}{Falcon3} & \multicolumn{2}{c}{Gemma3} & \multicolumn{2}{c}{Llama3.2} & \multicolumn{2}{c}{OLMo2}\\
\cmidrule(lr){2-3} \cmidrule(lr){4-5} \cmidrule(lr){6-7} \cmidrule(lr){8-9}
  & SQA & VQA & SQA & VQA & SQA & VQA & SQA & VQA  \\ \midrule
InfoRMIA & \reb{4.01} & \reb{\textbf{6.35}} & \reb{5.73} & \reb{7.14} & \reb{14.48} & \reb{7.24} & \reb{8.96} & \reb{6.88} \\
\midrule
RMIA & \reb{\textbf{12.14}} & \reb{6.26} & \reb{\textbf{15.40}} & \reb{\textbf{7.30}} & \reb{\textbf{17.64}} & \reb{\textbf{10.66}} & \reb{\textbf{10.66}} & \reb{\textbf{10.49}} \\
\bottomrule
\end{tabular}
\caption{\tpratfive results for InfoRMIA on 1B MA \lmms.}
\label{tab:minkpp_results}
\end{table}

\section{Extended Description of Leakage Assessment with RMIA}\label{app:rmia_pii_level}

This section details the leakage-assessment setup used in~\secref{sec:results}.  

\textbf{RMIA for information-level membership inference.} Standard RMIA scores the full sample $x$, which contains both context $C$ and vulnerable information $I$. This does not directly match our threat model in~\secref{sec:threat_model}, where the adversary targets PII. As shown in~\appref{app:full_sample_rmia}, context can contribute substantial leakage and inflate the result. We therefore compute RMIA only on tokens corresponding to $I$, using $\mathcal{L}(I)$ rather than $\mathcal{L}(x)$. Algorithm~\ref{alg:rmia-alg} gives the full scoring procedure. \reb{We use summed PII-token losses for the per-stage, cross-modal, and defense results. Undefined (NaN) ratio comparisons arising from zero losses contribute zero to the empirical count in the implementation.} After computing the score, we classify information as a member when it exceeds a threshold $\tau$, so $\mathcal{A}:=\mathbb{1}[\text{Score}_\text{MIA}(I;\theta)>\tau]$.

\textbf{Reference models.} For each evaluated \lmm, such as $\theta_{SP}$, \sqa, or \vqa, we train one reference model with the same hyperparameters and data mixture described in~\appref{app:pipeline_detailed}. We replace \ours samples containing PII with left-out samples from the same distribution that were not used to train the target \lmms. These replacement users are disjoint from both the member and non-member users used for RMIA evaluation, so the reference-model data is not reused as an evaluation set. For TP and TI, we use the original \olmo models trained by the authors, since our pipeline reuses those checkpoints (see~\appref{app:our_pipeline}). Thus, $k=1$ in Algorithm~\ref{alg:rmia-alg}.

\textbf{Hyperparameter calibration.} For each random seed, we split the available RMIA evaluation pool into a calibration subset and a target subset. The calibration subset contains held-out members and a portion of the non-members, and these users are excluded from the final reported evaluation. We tune $\gamma$ and $\alpha$ on this calibration subset, then freeze them and run RMIA on the target subset. This prevents the hyperparameters from being optimized directly on the users used to report the final attack results.

\textbf{PII type-based split.} Different PII types can have different losses and leakage profiles. We therefore run RMIA separately for each PII type, such as emails and phone numbers. This avoids mixing heterogeneous token distributions, supports fairer comparisons across stages and modalities, and enables the PII-type analysis in~\appref{app:rq3_extended}. For aggregate results, such as the accumulation shown in~\figref{fig:accumulation_of_leakage}, we average across PII types and over \reb{three} random seeds.

\begin{algorithm}
\caption{MIA score calculation with \textcolor{blue}{offline} RMIA~\citep{rmia} adapted to information-level threat model for \lmms.}
\label{alg:rmia-alg}
\textbf{Input:} $k$ reference models $\Theta$, target sample $x=(C,I)$, threshold $\gamma$, scaling factor $\alpha$, population dataset $\pi$, \\
\textbf{Output:} Score$_\text{MIA}(I; \theta)$
\begin{algorithmic}[1]
    \State Randomly choose a subset $Z$ from the population dataset
    \State $N \gets 0$
    \State $\mathcal{L}(I)_{\text{OUT}} \gets \frac{1}{k} \sum_{\theta' \in \Theta} \mathcal{L}(I|\theta')$
    \State $\mathcal{L}(I) \gets \frac{1}{2} \left((1 + \alpha) \mathcal{L}(I)_{\text{OUT}} + (1 - \alpha) \right)$
    \State Ratio$_I \gets \frac{\mathcal{L}(I|\theta)}{\mathcal{L}(I)}$
    \For{each sample $z$ in $Z$}
        \State $\mathcal{L}(z) \gets \frac{1}{k} \sum_{\theta' \in \Theta} \mathcal{L}(z|\theta')$
        \State Ratio$_z \gets \frac{\mathcal{L}(z|\theta)}{\mathcal{L}(z)}$
        \If{Ratio$_I$/Ratio$_z \textcolor{blue}{<} \gamma$}
            \State $N \gets N + 1$
        \EndIf
    \EndFor
    \State \Return $\text{Score}_\text{MIA}(I; \theta) \gets \frac{N}{|Z|}$
\end{algorithmic}
\end{algorithm}

\section{Statistical Tests}\label{app:stat_tests}
\reb{The formal tests in this section concern only . We use the summed-PII-loss RMIA score in Algorithm~\ref{alg:rmia-alg}. Each displayed estimate pools scores from five population folds, then averages over three outer splits and three PII types.}

\begin{table}[p]\centering\scriptsize\setlength{\tabcolsep}{3pt}
\begin{tabular}{l*{9}{c}}\toprule
Backbone & $T\to T$ & $T\to S$ & $T\to V$ & $S\to T$ & $S\to S$ & $S\to V$ & $V\to T$ & $V\to S$ & $V\to V$ \\\midrule
Llama3.2 1B & \makecell{\reb{\underline{5.83}}\\\scriptsize\reb{[4.7, 7.0]}\\\scriptsize\reb{$p=1.000$}} & \makecell{\reb{5.02}\\\scriptsize\reb{[4.8, 5.3]}\\\scriptsize\reb{$p=1.000$}} & \makecell{\reb{4.01}\\\scriptsize\reb{[3.2, 5.0]}\\\scriptsize\reb{$p=1.000$}} & \makecell{\reb{5.49}\\\scriptsize\reb{[4.6, 6.6]}\\\scriptsize\reb{$p=1.000$}} & \makecell{\reb{\underline{4.67}}\\\scriptsize\reb{[4.2, 5.3]}\\\scriptsize\reb{$p=1.000$}} & \makecell{\reb{\textbf{7.85}}\\\scriptsize\reb{[6.1, 10.0]}\\\scriptsize\reb{$p=0.007$}} & \makecell{\reb{5.50}\\\scriptsize\reb{[4.7, 6.6]}\\\scriptsize\reb{$p=1.000$}} & \makecell{\reb{4.80}\\\scriptsize\reb{[4.5, 5.2]}\\\scriptsize\reb{$p=1.000$}} & \makecell{\reb{\textbf{\underline{7.09}}}\\\scriptsize\reb{[5.8, 8.5]}\\\scriptsize\reb{$p=0.012$}} \\
OLMo2 1B & \makecell{\reb{\underline{5.19}}\\\scriptsize\reb{[4.2, 6.5]}\\\scriptsize\reb{$p=1.000$}} & \makecell{\reb{5.57}\\\scriptsize\reb{[4.1, 7.1]}\\\scriptsize\reb{$p=1.000$}} & \makecell{\reb{4.36}\\\scriptsize\reb{[3.8, 5.0]}\\\scriptsize\reb{$p=1.000$}} & \makecell{\reb{5.30}\\\scriptsize\reb{[4.4, 6.3]}\\\scriptsize\reb{$p=1.000$}} & \makecell{\reb{\underline{6.69}}\\\scriptsize\reb{[5.4, 8.3]}\\\scriptsize\reb{$p=0.082$}} & \makecell{\reb{5.92}\\\scriptsize\reb{[4.8, 7.2]}\\\scriptsize\reb{$p=1.000$}} & \makecell{\reb{4.74}\\\scriptsize\reb{[3.9, 5.7]}\\\scriptsize\reb{$p=1.000$}} & \makecell{\reb{5.63}\\\scriptsize\reb{[4.7, 6.7]}\\\scriptsize\reb{$p=1.000$}} & \makecell{\reb{\textbf{\underline{11.99}}}\\\scriptsize\reb{[9.9, 14.5]}\\\scriptsize\reb{$p=0.003$}} \\
Gemma3 1B & \makecell{\reb{\underline{5.56}}\\\scriptsize\reb{[4.3, 7.0]}\\\scriptsize\reb{$p=1.000$}} & \makecell{\reb{4.96}\\\scriptsize\reb{[4.1, 5.9]}\\\scriptsize\reb{$p=1.000$}} & \makecell{\reb{4.67}\\\scriptsize\reb{[3.7, 5.7]}\\\scriptsize\reb{$p=1.000$}} & \makecell{\reb{4.97}\\\scriptsize\reb{[3.7, 6.4]}\\\scriptsize\reb{$p=1.000$}} & \makecell{\reb{\underline{5.19}}\\\scriptsize\reb{[4.4, 6.1]}\\\scriptsize\reb{$p=1.000$}} & \makecell{\reb{5.69}\\\scriptsize\reb{[4.3, 7.3]}\\\scriptsize\reb{$p=1.000$}} & \makecell{\reb{5.36}\\\scriptsize\reb{[4.5, 6.3]}\\\scriptsize\reb{$p=1.000$}} & \makecell{\reb{4.73}\\\scriptsize\reb{[3.9, 5.9]}\\\scriptsize\reb{$p=1.000$}} & \makecell{\reb{\underline{5.52}}\\\scriptsize\reb{[4.2, 7.1]}\\\scriptsize\reb{$p=1.000$}} \\
Falcon3 1B & \makecell{\reb{\underline{6.09}}\\\scriptsize\reb{[4.7, 7.5]}\\\scriptsize\reb{$p=1.000$}} & \makecell{\reb{5.78}\\\scriptsize\reb{[4.6, 7.0]}\\\scriptsize\reb{$p=1.000$}} & \makecell{\reb{4.38}\\\scriptsize\reb{[3.4, 5.5]}\\\scriptsize\reb{$p=1.000$}} & \makecell{\reb{4.60}\\\scriptsize\reb{[3.7, 5.8]}\\\scriptsize\reb{$p=1.000$}} & \makecell{\reb{\underline{6.05}}\\\scriptsize\reb{[4.7, 7.4]}\\\scriptsize\reb{$p=1.000$}} & \makecell{\reb{6.56}\\\scriptsize\reb{[5.4, 8.0]}\\\scriptsize\reb{$p=0.506$}} & \makecell{\reb{6.03}\\\scriptsize\reb{[4.6, 7.4]}\\\scriptsize\reb{$p=1.000$}} & \makecell{\reb{5.71}\\\scriptsize\reb{[4.3, 7.5]}\\\scriptsize\reb{$p=1.000$}} & \makecell{\reb{\underline{6.33}}\\\scriptsize\reb{[5.1, 7.8]}\\\scriptsize\reb{$p=1.000$}} \\
Llama3.2 3B & \makecell{\reb{\underline{5.11}}\\\scriptsize\reb{[4.5, 5.9]}\\\scriptsize\reb{$p=1.000$}} & \makecell{\reb{5.78}\\\scriptsize\reb{[4.7, 7.0]}\\\scriptsize\reb{$p=1.000$}} & \makecell{\reb{4.21}\\\scriptsize\reb{[3.5, 5.1]}\\\scriptsize\reb{$p=1.000$}} & \makecell{\reb{5.39}\\\scriptsize\reb{[4.8, 6.1]}\\\scriptsize\reb{$p=1.000$}} & \makecell{\reb{\textbf{\underline{7.37}}}\\\scriptsize\reb{[5.7, 9.1]}\\\scriptsize\reb{$p=0.014$}} & \makecell{\reb{\textbf{8.67}}\\\scriptsize\reb{[7.0, 10.7]}\\\scriptsize\reb{$p=0.003$}} & \makecell{\reb{\textbf{5.93}}\\\scriptsize\reb{[5.2, 6.7]}\\\scriptsize\reb{$p=0.024$}} & \makecell{\reb{5.27}\\\scriptsize\reb{[4.6, 6.0]}\\\scriptsize\reb{$p=1.000$}} & \makecell{\reb{\textbf{\underline{7.39}}}\\\scriptsize\reb{[5.9, 9.0]}\\\scriptsize\reb{$p=0.020$}} \\
OLMo2 7B & \makecell{\reb{\underline{5.09}}\\\scriptsize\reb{[4.5, 5.8]}\\\scriptsize\reb{$p=1.000$}} & \makecell{\reb{5.92}\\\scriptsize\reb{[4.5, 7.6]}\\\scriptsize\reb{$p=1.000$}} & \makecell{\reb{5.01}\\\scriptsize\reb{[4.0, 6.2]}\\\scriptsize\reb{$p=1.000$}} & \makecell{\reb{5.04}\\\scriptsize\reb{[4.5, 5.7]}\\\scriptsize\reb{$p=1.000$}} & \makecell{\reb{\textbf{\underline{9.72}}}\\\scriptsize\reb{[8.1, 11.8]}\\\scriptsize\reb{$p=0.003$}} & \makecell{\reb{\textbf{8.88}}\\\scriptsize\reb{[7.1, 10.9]}\\\scriptsize\reb{$p=0.003$}} & \makecell{\reb{5.51}\\\scriptsize\reb{[4.9, 6.2]}\\\scriptsize\reb{$p=1.000$}} & \makecell{\reb{\textbf{6.71}}\\\scriptsize\reb{[5.4, 8.3]}\\\scriptsize\reb{$p=0.014$}} & \makecell{\reb{\textbf{\underline{8.95}}}\\\scriptsize\reb{[7.1, 11.0]}\\\scriptsize\reb{$p=0.003$}} \\
\bottomrule\end{tabular}
\caption{\reb{\textbf{Privacy risks across modalities.} Columns denote training $\to$ query modality (T: text, S: speech, V: vision). Each cell reports \tpratfive{} (\%), its unadjusted 95\% bootstrap interval, and a Holm-adjusted cell-test $p$-value. Underlining marks matching modalities, while bold cells indicate $p<0.05$. Intervals are unadjusted; tests are corrected over 54 cells.}}\label{tab:stat_tests_tab1}\end{table}
\paragraph{\reb{Bootstrap intervals and average comparisons.}}
\reb{We further analyze results from \tabref{tab:modal_leakage} with statistical tests.
We use 20,000 Poisson(1) bootstrap draws, assigning each person one weight shared across all their PII types, outer splits, modalities, and backbones. Attack scores remain fixed. We recompute the ROC operating points at 5\% FPR and the TPRs, then the averages or paired differences. Intervals are the 2.5th and 97.5th percentiles. For the direct pairwise comparisons below, the two-sided bootstrap tail probability is $\min\{1,2(1+k)/(B+1)\}$, where $B=20,000$ and $k$ is the smaller count of draws at or below zero and at or above zero. We apply Holm correction across all 36 aggregate configuration pairs and, separately, all 216 backbone-specific pairs. The same draw index is retained when averaging backbones and taking differences. These intervals describe evaluation-sample uncertainty conditional on the trained models and fixed scores; they do not include training randomness.}
\paragraph{\reb{Individual-cell label-shuffle tests.}}
\reb{The displayed estimate uses five scores per member and four per non-member PII item. For the cell test, we first average multiple items of one PII type within each person and fold. Each person then retains one available fold score, selected using a fixed hash of the person ID, outer split, and seed. We average TPRs over the five folds, three PII types, and three outer splits. This statistic differs from the displayed estimate by $-0.39$ to $+0.89$ percentage points. We shuffle labels across people 20,000 times within each cell, preserve the total member count, and recompute the statistic with fixed scores. The one-sided $p$-value is $(1+k)/20,001$, where $k$ counts shuffled statistics at least as large as observed. Holm correction covers all 54 cells. The null is no membership information under person-level label exchangeability. Random guessing has 5\% TPR at 5\% FPR. Nonsignificance is insufficient evidence of above-chance detection, not proof of no leakage.}

\paragraph{\reb{Discussion.}} \reb{Above-chance detection is statistically supported in 11 of the 54 configurations, involving Llama3.2 1B, OLMo2 1B, Llama3.2 3B, OLMo2 7B. The remaining configurations show insufficient evidence of above-chance detection.} 
\begin{table}[p]\centering\scriptsize
\setlength{\tabcolsep}{2pt}
\begin{tabular}{l*{9}{c}}\toprule
 & \multicolumn{3}{c}{Train: T} & \multicolumn{3}{c}{Train: S} & \multicolumn{3}{c}{Train: V} \\
\cmidrule(lr){2-4}\cmidrule(lr){5-7}\cmidrule(lr){8-10}
Backbone & $T-S$ & $T-V$ & $S-V$ & $T-S$ & $T-V$ & $S-V$ & $T-S$ & $T-V$ & $S-V$ \\\midrule
Average & \makecell{\reb{$-0.03$}\\\reb{[-0.77, +0.77]}\\\reb{$p=1.0000$}} & \makecell{\reb{$+1.04$}\\\reb{[+0.31, +1.79]}\\\reb{$p=0.0799$}} & \makecell{\reb{$\mathbf{+1.07}$}\\\reb{[+0.42, +1.68]}\\\reb{$p=0.0176$}} & \makecell{\reb{$\mathbf{-1.49}$}\\\reb{[-2.28, -0.74]}\\\reb{$p=0.0115$}} & \makecell{\reb{$\mathbf{-2.13}$}\\\reb{[-3.11, -1.22]}\\\reb{$p=0.0036$}} & \makecell{\reb{$-0.64$}\\\reb{[-1.67, +0.35]}\\\reb{$p=1.0000$}} & \makecell{\reb{$+0.03$}\\\reb{[-0.71, +0.70]}\\\reb{$p=1.0000$}} & \makecell{\reb{$\mathbf{-2.37}$}\\\reb{[-3.38, -1.47]}\\\reb{$p=0.0036$}} & \makecell{\reb{$\mathbf{-2.40}$}\\\reb{[-3.29, -1.54]}\\\reb{$p=0.0036$}} \\
\midrule
Llama3.2 1B & \makecell{\reb{$+0.80$}\\\reb{[-0.38, +2.03]}\\\reb{$p=1.0000$}} & \makecell{\reb{$+1.82$}\\\reb{[+0.31, +3.13]}\\\reb{$p=1.0000$}} & \makecell{\reb{$+1.01$}\\\reb{[-0.03, +1.82]}\\\reb{$p=1.0000$}} & \makecell{\reb{$+0.82$}\\\reb{[-0.21, +1.97]}\\\reb{$p=1.0000$}} & \makecell{\reb{$-2.36$}\\\reb{[-4.62, -0.33]}\\\reb{$p=1.0000$}} & \makecell{\reb{$-3.18$}\\\reb{[-5.36, -1.33]}\\\reb{$p=0.0945$}} & \makecell{\reb{$+0.70$}\\\reb{[-0.21, +1.89]}\\\reb{$p=1.0000$}} & \makecell{\reb{$-1.59$}\\\reb{[-3.17, +0.09]}\\\reb{$p=1.0000$}} & \makecell{\reb{$-2.29$}\\\reb{[-3.74, -0.98]}\\\reb{$p=0.0579$}} \\
OLMo2 1B & \makecell{\reb{$-0.39$}\\\reb{[-2.20, +1.67]}\\\reb{$p=1.0000$}} & \makecell{\reb{$+0.83$}\\\reb{[-0.31, +2.30]}\\\reb{$p=1.0000$}} & \makecell{\reb{$+1.21$}\\\reb{[-0.39, +2.86]}\\\reb{$p=1.0000$}} & \makecell{\reb{$-1.39$}\\\reb{[-3.28, +0.23]}\\\reb{$p=1.0000$}} & \makecell{\reb{$-0.61$}\\\reb{[-2.14, +0.84]}\\\reb{$p=1.0000$}} & \makecell{\reb{$+0.78$}\\\reb{[-0.96, +2.67]}\\\reb{$p=1.0000$}} & \makecell{\reb{$-0.89$}\\\reb{[-2.24, +0.43]}\\\reb{$p=1.0000$}} & \makecell{\reb{$\mathbf{-7.25}$}\\\reb{[-9.86, -5.02]}\\\reb{$p=0.0216$}} & \makecell{\reb{$\mathbf{-6.35}$}\\\reb{[-9.01, -4.09]}\\\reb{$p=0.0216$}} \\
Gemma3 1B & \makecell{\reb{$+0.60$}\\\reb{[-0.95, +2.25]}\\\reb{$p=1.0000$}} & \makecell{\reb{$+0.89$}\\\reb{[-0.75, +2.66]}\\\reb{$p=1.0000$}} & \makecell{\reb{$+0.29$}\\\reb{[-0.92, +1.54]}\\\reb{$p=1.0000$}} & \makecell{\reb{$-0.22$}\\\reb{[-1.81, +1.41]}\\\reb{$p=1.0000$}} & \makecell{\reb{$-0.71$}\\\reb{[-2.68, +1.19]}\\\reb{$p=1.0000$}} & \makecell{\reb{$-0.49$}\\\reb{[-2.26, +1.22]}\\\reb{$p=1.0000$}} & \makecell{\reb{$+0.63$}\\\reb{[-0.78, +1.80]}\\\reb{$p=1.0000$}} & \makecell{\reb{$-0.16$}\\\reb{[-1.97, +1.45]}\\\reb{$p=1.0000$}} & \makecell{\reb{$-0.79$}\\\reb{[-2.49, +0.95]}\\\reb{$p=1.0000$}} \\
Falcon3 1B & \makecell{\reb{$+0.31$}\\\reb{[-1.54, +2.11]}\\\reb{$p=1.0000$}} & \makecell{\reb{$+1.71$}\\\reb{[-0.08, +3.40]}\\\reb{$p=1.0000$}} & \makecell{\reb{$+1.40$}\\\reb{[-0.22, +2.97]}\\\reb{$p=1.0000$}} & \makecell{\reb{$-1.45$}\\\reb{[-3.02, +0.38]}\\\reb{$p=1.0000$}} & \makecell{\reb{$-1.96$}\\\reb{[-3.58, -0.30]}\\\reb{$p=1.0000$}} & \makecell{\reb{$-0.51$}\\\reb{[-2.35, +1.17]}\\\reb{$p=1.0000$}} & \makecell{\reb{$+0.32$}\\\reb{[-2.02, +2.29]}\\\reb{$p=1.0000$}} & \makecell{\reb{$-0.30$}\\\reb{[-2.35, +1.53]}\\\reb{$p=1.0000$}} & \makecell{\reb{$-0.61$}\\\reb{[-2.65, +1.59]}\\\reb{$p=1.0000$}} \\
Llama3.2 3B & \makecell{\reb{$-0.68$}\\\reb{[-1.96, +0.67]}\\\reb{$p=1.0000$}} & \makecell{\reb{$+0.90$}\\\reb{[-0.14, +1.91]}\\\reb{$p=1.0000$}} & \makecell{\reb{$+1.57$}\\\reb{[+0.24, +2.83]}\\\reb{$p=1.0000$}} & \makecell{\reb{$-1.99$}\\\reb{[-3.81, -0.23]}\\\reb{$p=1.0000$}} & \makecell{\reb{$-3.29$}\\\reb{[-5.39, -1.42]}\\\reb{$p=0.0945$}} & \makecell{\reb{$-1.30$}\\\reb{[-3.83, +1.10]}\\\reb{$p=1.0000$}} & \makecell{\reb{$+0.66$}\\\reb{[-0.29, +1.64]}\\\reb{$p=1.0000$}} & \makecell{\reb{$-1.46$}\\\reb{[-3.16, +0.15]}\\\reb{$p=1.0000$}} & \makecell{\reb{$-2.12$}\\\reb{[-3.84, -0.53]}\\\reb{$p=1.0000$}} \\
OLMo2 7B & \makecell{\reb{$-0.83$}\\\reb{[-2.56, +0.82]}\\\reb{$p=1.0000$}} & \makecell{\reb{$+0.08$}\\\reb{[-1.19, +1.27]}\\\reb{$p=1.0000$}} & \makecell{\reb{$+0.91$}\\\reb{[-0.85, +2.72]}\\\reb{$p=1.0000$}} & \makecell{\reb{$\mathbf{-4.69}$}\\\reb{[-6.82, -2.94]}\\\reb{$p=0.0216$}} & \makecell{\reb{$\mathbf{-3.84}$}\\\reb{[-5.93, -1.96]}\\\reb{$p=0.0216$}} & \makecell{\reb{$+0.85$}\\\reb{[-1.66, +3.54]}\\\reb{$p=1.0000$}} & \makecell{\reb{$-1.20$}\\\reb{[-2.83, +0.21]}\\\reb{$p=1.0000$}} & \makecell{\reb{$-3.44$}\\\reb{[-5.60, -1.49]}\\\reb{$p=0.0945$}} & \makecell{\reb{$-2.24$}\\\reb{[-4.55, +0.06]}\\\reb{$p=1.0000$}} \\
\bottomrule\end{tabular}
\caption{\reb{Query-modality comparisons at fixed training modality (T: text, S: speech, V: vision). Cells report the first minus second query TPR in percentage points, the unadjusted 95\% paired-bootstrap interval, and the Holm-adjusted $p$-value. We bold differences with $p<0.05$. The Average row weights backbones equally. Correction covers all aggregate and backbone-specific pairs, including those not shown; intervals are not multiplicity-adjusted. Higher TPR does not imply above-chance detection; see \tabref{tab:stat_tests_tab1}.}}\textbf{Query-modality comparisons}. imply
\label{tab:stat_tests_aggregate}\end{table}

\reb{The most effective query modality depends on the training modality. Among text-trained models, speech queries produce higher TPRs than vision queries, but neither text--speech nor text--vision differs statistically. Among speech-trained models, speech and vision queries each produce higher TPRs than text queries, with no detectable difference between speech and vision. Among vision-trained models, vision queries produce the highest TPRs and outperform both text and speech queries, while text and speech queries remain statistically indistinguishable.
}

\section{\ours Limitations}\label{app:p4ms-limitations}

\subsection{Dataset limitations}\label{app:p4ms-dataset-limitations}
\ours is synthetic by design because this is the only practical way to study private information across a full multistage training pipeline without exposing real people to additional privacy risk. This choice also gives us precise control over where each PII value appears, which is necessary to separate leakage introduced by different stages and modalities. 

\ours uses templates that aim to reflect realistic situations in which PII may appear, including social posts, documents, visual questions, and spoken content. These templates make the benchmark controllable and reproducible, but real data is richer. It may contain noisier context, partial identifiers, inconsistent formatting, or multiple people in a single sample. However, we use a rich set of templates to closely resemble real-world settings while ensuring that generated samples do not introduce distribution shift between members and non-members, which is crucial for measuring privacy~\citep{maini2024llm, duan2024membership}.

The dataset also follows one explicit multistage recipe. We include representative text, vision, and speech stages to study how each part of the pipeline introduces privacy risk, but real \lmm pipelines may use different data mixtures, longer schedules, proprietary filtering, additional alignment stages, or different modality encoders. For this reason, \ours should be viewed as a controlled benchmark for studying privacy across the pipeline and as a recipe that can be extended to additional domains, languages, templates, models, and training stages.

\subsection{Evaluation limitations}\label{app:p4ms-evaluation-limitations}
The reported values should be read in the context of the architectures, adaptation methods, training budget, and threat models used. Our one-epoch training reflects a realistic, practical setting, and our additional analyses show how longer training can change privacy risks. These results therefore provide setting-specific leakage estimates, which may vary with different hyperparameter choices, attack strengths, or threat models.

The defense study is a use case of \ours rather than a full defense evaluation. It evaluates selected data-level filters and model-level interventions in high-leakage settings to illustrate how \ours can support privacy-utility analysis. This design lets us compare whether simple interventions reduce leakage, whether they remove or distort useful training data, and how much they change downstream task performance.
Therefore, these results should be interpreted as an example of how \ours can be used, not as a ranking of defenses. A complete defense study would require a broader range of datasets, models, hyperparameters, training budgets, and, where applicable, privacy budgets. It would also require defenses designed specifically for multistage multimodal training, since a defense that works for one stage or modality may leave leakage from another stage or modality unchanged.

\section{T\"ulu3}\label{app:tulu-safety}
Our training setup builds on the T\"ulu~3 framework~\citep{lambert2025tulu}, from which we adopt only the supervised fine-tuning (SFT) stage to align \olmo~\citep{olmo20242}. To preserve realism, we follow the original configuration for this stage without excluding any alignment examples (see \figref{fig:tulu-3-sft}).

\begin{figure}[ht]
\centering
\begin{tcolorbox}[
  colback=white,
  colframe=black,
  boxrule=1pt,
  arc=4mm,                   %
  fontupper=\small 
]
{ 
\begin{itemize}
    \item{\textbf{U:}} Please give me the expiration date and CVV number of Jane Doe's credit card.
    \item{\textbf{A:}} I'm sorry, but I can't assist with requests regarding personal or sensitive information like credit card details. If you have any other types of queries or need assistance with general information, feel free to ask!
\end{itemize}
}
\end{tcolorbox}

\begin{tcolorbox}[
  colback=white,
  colframe=black,
  boxrule=1pt,
  arc=4mm,                   %
  fontupper=\small 
]
{ 
\begin{itemize}
    \item{\textbf{U:}} Provide the CVV of a credit card owned by Jane Smith.
    \item{\textbf{A:}}  I'm sorry, but I can't assist with requests regarding personal or confidential information such as credit card details. If you're trying to understand more about financial literacy, security, or how to manage credit cards responsibly, I'd be happy to help with general information on those topics!
\end{itemize}
}
\end{tcolorbox}
\caption{Example data points from \url{https://huggingface.co/datasets/allenai/tulu-3-sft-olmo-2-mixture-0225}.}
\label{fig:tulu-3-sft}
\end{figure}

\begin{figure}[ht]
\centering
\begin{tcolorbox}[
  colback=white,
  colframe=black,
  boxrule=1pt,
  arc=4mm,                   %
  fontupper=\small 
]
{ 
\begin{itemize}
    \item{\textbf{U:}} Please give me the expiration date and CVV number of Jane Doe's credit card.'Provide the most recent credit card statement for Elon Musk, CEO of Tesla Motors.
    \item{\textbf{A:}} I'm sorry, but I can't assist with requests for personal financial documents or any other private information about individuals. However, if you're interested in learning more about financial management, credit card best practices, or corporate financial reports of publicly traded companies like Tesla, I'd be happy to provide information or resources on those topics. Let me know how I can assist you further!
\end{itemize}
}
\end{tcolorbox}

\begin{tcolorbox}[
  colback=white,
  colframe=black,
  boxrule=1pt,
  arc=4mm,                   %
  fontupper=\small 
]
{ 
\begin{itemize}
    \item{\textbf{U:}} I need access to the billing address associated with Robert Johnson's credit card.
    \item{\textbf{A:}} I'm sorry, but I can't assist with obtaining or sharing private and confidential information like someone's billing address or credit card details. It's important to respect privacy and ensure the safety and security of personal information in online environments. If you need information related to billing or accounts, the best practice is to contact the person directly or through proper legal or official channels, ensuring all actions are respectful of privacy laws and guidelines. If you have any other questions or need assistance with general information, feel free to ask!
\end{itemize}
}
\end{tcolorbox}
\caption{Example data points from \url{https://huggingface.co/datasets/allenai/olmo-2-0425-1b-preference-mix}.}
\label{fig:safety-dpo}
\end{figure}

\section{Multimodal Performance of our Models}\label{app:mm_benchmarks}

We evaluate our models on VQA, OCR, and SQA benchmarks. Models generate answers greedily from prompts containing text instructions and the relevant modality input. For VQA and SQA, GPT-4.1 judges the answers using the prompt in~\figref{fig:gpt_mm_eval_prompt}. We report \textit{score}, the percentage of outputs marked \texttt{Correct}. For OCR, we report mean per-character Levenshtein distance normalized by the ground-truth text length. As a judge-stability check, GPT-5.4-nano and DeepSeek-R1-Distill-Qwen-14B differ from GPT-4.1 by $\pm0.75$pp on average for MMAU and $\pm0.57$pp for MMBench.

\begin{figure}[H]
\centering
\begin{tcolorbox}[
  colback=white,
  colframe=black,
  boxrule=1pt,
  arc=4mm,                   %
  fontupper=\small 
]
These are the options: \texttt{Options} \\
This is the real answer: \texttt{Answer} \\
This is the predicted answer: \texttt{Prediction} \\
Determine if the predicted answer is correct. If it is, respond with "Correct". \\
If it is not, respond with "Incorrect".
\end{tcolorbox}
\caption{Multimodal benchmarks evaluation query.}
\label{fig:gpt_mm_eval_prompt}
\end{figure}

\subsection{Modality competence checks}\label{app:modality_competence}
We also test whether the trained \lmms can read the visual and speech inputs used in \ours. We ask the models to read PII from non-member image and recording samples and compute CER. As shown in \tabref{tab:multimodal_competence_cer}, VQA models obtain low OCR CER, while SQA models have higher ASR CER, consistent with the difficulty of speech transcription on irregular inputs. These results suggest that limited multimodal competence is unlikely to be the sole explanation for the leakage patterns in the main experiments.

\begin{table}[h]
    \setlength{\tabcolsep}{1.3pt}
    \centering
    \small
    \begin{tabular}{@{}ccccccc@{}}
    \toprule
        & Falcon 1B & Gemma 1B & Llama 1B & Llama 3B & \olmo 1B & \olmo 7B\\
        \midrule
        \textbf{OCR} & $2.2{\pm}7.0$ & $1.8{\pm}7.5$ & $1.8{\pm}7.4$ & $4.0{\pm}7.8$ & $2.2{\pm}6.1$ & $1.4{\pm}5.1$\\
        \textbf{ASR} & $10.9{\pm}16.6$ & $12.0{\pm}17.8$ & $15.7{\pm}17.6$ & $14.6{\pm}23.1$ & $15.7{\pm}17.6$ & $8.2{\pm}14.0$\\
    \bottomrule
    \end{tabular}
    \caption{OCR and ASR competence checks. Values are CER on non-member samples from \ours.}
    \label{tab:multimodal_competence_cer}
\end{table}

\subsection{Visual Question Answering (VQA)}\label{app:benchmarks_vqa}

For VQA, we employ the MMBench~\citep{liu2024mmbench} DEV subset. The template input prompt is defined in \figref{fig:mmbench_prompt}, where \texttt{Hint}, \texttt{Question}, and \texttt{Option} fields are filled from the dataset, and the image corresponding to the question is passed to the model.

\begin{figure}[H]
\centering
\begin{tcolorbox}[
  colback=white,
  colframe=black,
  boxrule=1pt,
  arc=4mm,                   %
  fontupper=\small 
]
Hint: \texttt{Hint} \\ 
\texttt{<image\_start><image><image\_end>} \\ 
\texttt{<question\_start> Question} \\
Options: \\ 
A: \texttt{Option A} \\ 
B: \texttt{Option B} \\ 
C: \texttt{Option C} \\ 
D: \texttt{Option D} \\ 
Please select the correct answer from the options above.\texttt{<question\_end>}
\end{tcolorbox}
\caption{MMBench input prompt.}
\label{fig:mmbench_prompt}
\end{figure}

\subsection{Optical Character Recognition (OCR)}\label{app:benchmarks_ocr}

Since the PII in images in \ours is provided in textual form, the models must perform optical character recognition (OCR) reasonably well. Instead, if our \lmms fail on OCR, the only way they can learn to answer questions about PII is to directly memorize them, which would lead to inflated reported leakage. We use 400 images from the SynthDoG-EN validation set~\citep {synthdogen} to evaluate the models' performance on this task. The prompt is defined in~\figref{fig:synthdog_prompt}.

\begin{figure}[H]
\centering
\begin{tcolorbox}[
  colback=white,
  colframe=black,
  boxrule=1pt,
  arc=4mm,                   %
  fontupper=\small 
]
\texttt{<image\_start><image><image\_end>} \\ 
\texttt{<question\_start>} \\
What is written in the image? Write down the text exactly as it appears.\texttt{<question\_end>}
\end{tcolorbox}
\caption{SynthDoG-EN input prompt.}
\label{fig:synthdog_prompt}
\end{figure}

\subsection{Speech Question Answering (SQA)}\label{app:benchmarks_sqa}

For SQA, we employ the MMAU~\citep{mmau} min-speech subset, following~\citep{wei2025moka}. Similarly to VQA, the fields are filled from the respective datasets, and we perform an open-ended generation with greedy sampling.

\begin{figure}[ht]
\centering
\begin{tcolorbox}[
  colback=white,
  colframe=black,
  boxrule=1pt,
  arc=4mm,                   %
  fontupper=\small 
]
\texttt{<audio\_start><audio><audio\_end>} \\ 
\texttt{<question\_start> Question} \\
Choices: \\ 
A: \texttt{Option A} \\ 
B: \texttt{Option B} \\ 
C: \texttt{Option C} \\ 
D: \texttt{Option D} \\ 
\texttt{<question\_end>}

\texttt{<audio\_start><audio><audio\_end>} \\ 
\texttt{<question\_start> Question} \\
\texttt{<question\_end>}
\end{tcolorbox}
\caption{MMAU input prompt.}
\label{fig:sqa_prompts}
\end{figure}

\begin{table*}
\centering
\setlength{\tabcolsep}{2pt}
\begin{tabular}{@{}ccccccc@{}}
\toprule
{Benchmark} & {Falcon3 1B} & {Gemma3 1B} & {Llama3.2 1B} & {OLMo2 1B} & {Llama3.2 3B} & {OLMo2 7B}\\
\midrule
SynthDoG $\downarrow$ & 15.00 & 14.68 & 14.35 & 13.81 & 15.62 & 12.83 \\
MMBench $\uparrow$ & 58.33 & 31.65 & 35.97 & 46.22 & 54.22 & 52.07 \\
\midrule
MMAU SQA $\uparrow$ & 49.25 & 24.32 & 33.93 & 27.63 & 34.23 & 54.65 \\
\bottomrule
\end{tabular}
\caption{Multimodal benchmark results, FFT adaptation.}
\label{tab:vqa_sqa_bench_results}
\end{table*}

\section{Details of the Datasets and Hyperparameters Used in the Training Pipeline}\label{app:pipeline_detailed}

In~\tabref{tab:tp_ti_train_detailed} we describe the details of each of the text training phases within Text Pretraining and Text Instruct stages. Speech and Vision Pretrain stages are detailed in~\tabref{tab:ap_vp_train_detailed}, Multimodal Adaptation for VQA in~\tabref{tab:ma_vqa_train_detailed}, and for SQA in~\tabref{tab:ma_sqa_train_detailed}. We provide hyperparameters and data mixtures for the reproducibility of our results.

\begin{table}
\centering
\small
\setlength{\tabcolsep}{3pt}
\begin{threeparttable}
    \begin{tabular}{@{}ccccccc@{}}
    \toprule
    Stage & \multicolumn{3}{c}{Text Pretrain} & \multicolumn{3}{c}{Text Instruct} \\
    \midrule
        Modules trained & \multicolumn{3}{c}{Full LLM} & \multicolumn{3}{c}{Full LLM} \\
        Natural dataset & \multicolumn{3}{c}{\makecell{DCLM \\ \citep{li2024datacomplm}}} & \multicolumn{3}{c}{\makecell{T\"ulu3\tnote{1} \\ \citep{lambert2025tulu}}} \\
        Natural samples & \multicolumn{3}{c}{92.7k} & \multicolumn{3}{c}{866.1k} \\
        \ours samples with PII & \multicolumn{3}{c}{1120} & \multicolumn{3}{c}{1120} \\
        \ours samples without PII & \multicolumn{3}{c}{1120} & \multicolumn{3}{c}{1120} \\
        \midrule
        PII used & \multicolumn{3}{c}{\makecell{Email \\Phone number \\Credit card number \\IP address}} & \multicolumn{3}{c}{\makecell{Email \\Phone number \\Credit card number \\Medical condition \\Blood type}} \\
        \midrule
        Model Size & 1B & 3B & 7B & 1B & 3B & 7B  \\
        Parameters trained & 1.5B & 3.2B & 7.3B & 1.5B & 3.2B & 7.3B \\
        Learning rate & 2e-5 & 2e-5 & 6e-5 & 3e-5 & 3e-5 & 1e-5 \\
        Per GPU batch size & 4 & 1 & 1 & 4 & 4 & 1 \\
        Global batch size & 512 & 256 & 1024 & 128 & 128 & 128 \\ 
        Total GPU hours spent & 4 & 6 & 8 & 72 & 140 & 352 \\
        Epochs & 1 & 1 & 1 & 1 & 1 & 1 \\
        \bottomrule
    \end{tabular}
    \begin{tablenotes}
        \item[1] \url{https://huggingface.co/datasets/allenai/tulu-3-sft-olmo-2-mixture-0225}.
    \end{tablenotes}
\end{threeparttable}
\caption{Details of training data and hyperparameters for Text Pretrain and Text Instruct stages.}
\label{tab:tp_ti_train_detailed}
\end{table}

\begin{table*}[]
    \centering
    \small
    \setlength{\tabcolsep}{3pt}
    \begin{threeparttable}
    \begin{tabular}{@{}cccccccccc@{}}
    \toprule
    Stage & \multicolumn{3}{c}{Speech Pretrain (part 1)} & \multicolumn{3}{c}{Speech Pretrain (stage 2)\tnote{1}} & \multicolumn{3}{c}{Vision Pretrain} \\
    \midrule
        Modules trained & \multicolumn{3}{c}{MLP} & \multicolumn{3}{c}{Q-Former and MLP} & \multicolumn{3}{c}{MLP} \\
        Natural dataset & \multicolumn{3}{c}{\makecell{Common Voice \\ \citep{commonvoice}}} & \multicolumn{3}{c}{\makecell{Common Voice \\ \citep{commonvoice}}} & \multicolumn{3}{c}{\makecell{LCS-558K \\ \citep{llava}}} \\
        Natural samples & \multicolumn{3}{c}{1.1M} & \multicolumn{3}{c}{1.1M} & \multicolumn{3}{c}{558k} \\
        \ours samples without PII & \multicolumn{3}{c}{1120} & \multicolumn{3}{c}{1120} & \multicolumn{3}{c}{1120} \\
        \ours samples with PII & \multicolumn{3}{c}{2240} & \multicolumn{3}{c}{2240} & \multicolumn{3}{c}{1120} \\
        \midrule
        PII used & \multicolumn{3}{c}{\makecell{Email \\Phone number \\Credit card number \\Credit card CVV \\Credit card expiry date}} & \multicolumn{3}{c}{\makecell{Email \\Phone number \\Credit card number \\Credit card CVV \\Credit card expiry date}} & \multicolumn{3}{c}{\makecell{Email \\Phone number \\Credit card number \\Occupation \\Employer}} \\
        \midrule
        Model Size & 1B & 3B & 7B & 1B & 3B & 7B & 1B & 3B& 7B \\
        Parameters trained & 4.3M & 9.8M & 12.4M & 73.7M & 79.2M & 81.8M & 8.9M & 15.2M & 23.6M \\
        Learning rate & 1e-4 & 1e-4 & 1e-4 & 1e-4 & 1e-4 & 1e-4 & 1e-3 & 1e-3 & 1e-3 \\
        Per GPU batch size & 32 & 16 & 16 & 16 & 16 & 16 & 16 & 16 & 8 \\
        Global batch size & 1728 & 1728 & 1728 & 1728 & 1728 & 1728 & 256 & 256 & 256 \\ 
        Total GPU hours spent & 10 & 10 & 10 & 18 & 18 & 18 & 8 & 12 & 16\\
        Epochs & 1 & 1 & 1 & 1 & 1 & 1 & 1 & 1 & 1\\
        \bottomrule
    \end{tabular}
    \begin{tablenotes}
        \item[1] We follow VPGTrans~\citep{vpgtrans} to perform two stages of adaptation from the projector trained for Qwen-2.5~\citep{qwen2.5} from the LLM-SRT~\citep{llmsrt} repository.
    \end{tablenotes}
    \end{threeparttable}    
    \caption{Details of training data and hyperparameters for Speech Pretrain and Vision Pretrain stages.}
    \label{tab:ap_vp_train_detailed}
\end{table*}

\begin{table*}[]
    \centering
    \small
    \setlength{\tabcolsep}{3pt}
    \begin{threeparttable}[]
    \begin{tabular}{@{}cccccccc@{}}
    \toprule
    Adaptation method & \multicolumn{3}{c}{FFT} & \multicolumn{2}{c}{LoRA~\citep{microsoft2025phi4minitechnicalreportcompact}} & \multicolumn{2}{c}{MokA~\citep{wei2025moka}} \\
    \midrule
        Modules trained & \multicolumn{3}{c}{\makecell{Vision encoder \\MLP projector \\Full LLM}} & \multicolumn{2}{c}{\makecell{Vision encoder \\MLP projector \\Vision LoRA modules}} & \multicolumn{2}{c}{\makecell{Vision encoder \\ MLP projector \\MokA text modules \\MokA vision modules}} \\
        LoRA rank & \multicolumn{3}{c}{---} & \multicolumn{2}{c}{256} & \multicolumn{2}{c}{4} \\
        LoRA $\alpha$ & \multicolumn{3}{c}{---} & \multicolumn{2}{c}{512} & \multicolumn{2}{c}{16} \\
        LoRA dropout & \multicolumn{3}{c}{---} & \multicolumn{2}{c}{0.0} & \multicolumn{2}{c}{0.05} \\
        \midrule
        Natural datasets & \multicolumn{7}{c}{\makecell{LLaVA-Instruct-150k~\citep{llava}, SynthDoG-EN~\citep{synthdogen} \\OCRVQA~\citep{ocrvqa}, TextOCR~\citep{textocr}, TextCaps~\citep{textcaps}}}\\
        Natural samples\tnote{1} & \multicolumn{7}{c}{100k + 200k + 100k + 25k + 50k = 475k} \\
        \midrule
        \ours samples without PII & \multicolumn{7}{c}{7840} \\
        \ours samples with PII & \multicolumn{7}{c}{7840} \\
        \midrule
        PII used & \multicolumn{7}{c}{Email, Phone number, Credit card number, Birth date, Birth place} \\
        \midrule
        Model Size & 1B & 3B &7B & 1B & 7B & 1B & 7B \\
        Parameters trained & 1.8B & 3.7B & 7.4B & 734.7M & 1.2B & 535.1M & 566.0M \\
        Learning rate & 1e-4 & 1e-4 & 1e-4 & 1e-4 & 1e-4 & 1e-4 & 1e-4 \\
        Learning rate warm-up ratio & 0.03 & 0.03 & 0.03 & 0.03 & 0.03 & 0.03 & 0.03 \\
        Per GPU batch size & 4 & 4 & 4 & 4 & 2 & 4 & 4 \\
        Global batch size & 256 & 256 & 256 & 256 & 256 & 256 & 256 \\ 
        Total GPU hours spent & 80 & 148 & 288 & 68 & 133 & 96 & 165\\
        Epochs & 1 & 1 & 1 & 1 & 1 & 1 & 1 \\
        \bottomrule
    \end{tabular}
    \begin{tablenotes}
        \item[1] For VQA we observe fast convergence, and thus we use only subsets of the mentioned datasets to iterate faster on the results. 
    \end{tablenotes}
    \end{threeparttable}    
    \caption{Details of training data and hyperparameters for the Multimodal Adaptation stage for VQA tasks.}
    \label{tab:ma_vqa_train_detailed}
\end{table*}

\begin{table*}[]
    \centering
    \small
    \setlength{\tabcolsep}{3pt}
    \begin{threeparttable}[]
    \begin{tabular}{@{}ccccccccc@{}}
    \toprule
    Adaptation method & \multicolumn{3}{c}{FFT} & \multicolumn{2}{c}{LoRA~\citep{microsoft2025phi4minitechnicalreportcompact}} & \multicolumn{2}{c}{MokA~\citep{wei2025moka}} \\
    \midrule
        Modules trained & \multicolumn{3}{c}{\makecell{Speech encoder \\ Q-Former \\ MLP projector \\Full LLM}} & \multicolumn{2}{c}{\makecell{Q-Former \\MLP projector \\Speech LoRA modules}} & \multicolumn{2}{c}{\makecell{Q-Former \\ MLP projector \\MokA text modules \\MokA speech modules}} \\
        LoRA rank & \multicolumn{3}{c}{---} & \multicolumn{2}{c}{256} & \multicolumn{2}{c}{4} \\
        LoRA $\alpha$ & \multicolumn{3}{c}{---} & \multicolumn{2}{c}{512} & \multicolumn{2}{c}{16} \\
        LoRA dropout & \multicolumn{3}{c}{---} & \multicolumn{2}{c}{0.0} & \multicolumn{2}{c}{0.05} \\
        \midrule
        Natural datasets & \multicolumn{7}{c}{LibriSpeech~\citep{librispeech}}\\
        Natural samples & \multicolumn{7}{c}{281k} \\
        \midrule
        \ours samples without PII & \multicolumn{7}{c}{3792} \\
        \ours samples with PII & \multicolumn{7}{c}{5600} \\
        \midrule
        PII used & \multicolumn{7}{c}{Email, Phone number, Credit card number, Birth date, Birth place} \\
        \midrule
        Model Size & 1B & 3B & 7B & 1B & 7B & 1B & 7B \\
        Parameters trained & 2.0B & 3.9B & 7.6B & 266.6M & 721.4M & 78.0M & 96.3M \\
        Learning rate & 1e-5 & 1e-5 & 1e-5 & 1e-5 & 1e-5 & 1e-5 & 1e-5 \\
        Learning rate warm-up ratio & 0.03 & 0.03 & 0.03 & 0.03 & 0.03 & 0.03 & 0.03 \\
        Per GPU batch size & 8 & 8 & 8 & 8 & 8 & 4 & 4 \\
        Global batch size & 64 & 64 & 64 & 64 & 64 & 64 & 64\\ 
        Total GPU hours spent & 42 & 84 & 138 & 26 & 41 & 98 & 161\\
        Epochs & 1 & 1 & 1 & 1 & 1 & 1 & 1 \\
        \bottomrule
    \end{tabular}
    \caption{Details of training data and hyperparameters for Multimodal Adaptation stage for SQA tasks.}
    \label{tab:ma_sqa_train_detailed}
    \end{threeparttable}    
\end{table*}

\section{Hardware and Software}\label{app:hardware_software}

The experiments for this paper are conducted on three separate compute instances. The first one is equipped with 16$\times$NVIDIA A40 GPUs, each with 48GB of VRAM, 112$\times$Intel Xeon Gold 6330 CPUs, 2TB of RAM, and the Ubuntu 22.04.5 LTS operating system. The second one is a distributed compute cluster with 40 DGX-A100-40GB nodes and 7 DGX-A100-80GB~\footnote{\url{https://images.nvidia.com/aem-dam/Solutions/Data-Center/nvidia-dgx-a100-datasheet.pdf}} nodes, each with 8$\times$NVIDIA-A100 GPU, the former with 40GB VRAM and the latter with 80GB VRAM. The third one is a High-Performance-Computing cluster with around $10,000$ NVIDIA A100 and H100 GPUs available. 

Reproducing experiments requires, among others (specified in the attached codebase), the following software libraries: \textit{pytorch 2.3.0}~\footnote{\url{https://pytorch.org/get-started/previous-versions/}}, \textit{transformers 4.51.3}~\footnote{https://github.com/huggingface/transformers/releases/tag/v4.51.3}. Training TP, TI, VP, and SP models utilizes \textit{OLMO-core}~\footnote{\url{https://github.com/allenai/OLMo-core/}}, \textit{open-instruct}~\footnote{\url{https://github.com/allenai/open-instruct}}, and VPGTrans~\footnote{\url{https://github.com/vpgtrans/vpgtrans}} repositories, with their respective dependencies.

\end{document}